\pdfoutput=1
\PassOptionsToPackage{expansion=false}{microtype}
\documentclass[]{bytedance}
\usepackage[toc,page,header]{appendix}

\usepackage{amsfonts}
\usepackage{amssymb}
\usepackage{tabularx}
\usepackage{listings}
\usepackage{xcolor}
\usepackage{cancel}

\usepackage{tabulary,multirow,xspace}
\usepackage{fixmath,mathtools,nicefrac,mmstyle}
\usepackage{caption}
\usepackage{float}
\usepackage{wrapfig}
\usepackage[misc]{ifsym}
\usepackage{multicol}
\usepackage[most]{tcolorbox}
\usepackage{pifont}
\usepackage{enumitem}
\usepackage{tikz}
\usetikzlibrary{arrows.meta,positioning,fit,calc}

\definecolor{apxink}{HTML}{1A1A1A}
\definecolor{apxblue}{HTML}{1F5FBF}
\definecolor{apxbluefill}{HTML}{E4EEFA}
\definecolor{apxmuted}{HTML}{9A9A9A}
\definecolor{apxrule}{HTML}{D4D4D4}
\definecolor{apxfill}{HTML}{F4F4F4}

\DeclareTextFontCommand{\textbf}{\bfseries}
\DeclareCaptionFormat{custom}{{\textbf{#1 #2}} #3}
\titleformat{\paragraph}[runin]{\normalfont\normalsize\bfseries}{}{0pt}{}
\titlespacing*{\paragraph}{0pt}{1.0ex plus 0.3ex minus 0.2ex}{0.5em}

\newtcblisting{promptbox}[1]{%
  enhanced, breakable, listing only,
  title={#1},
  fonttitle=\bfseries\footnotesize, coltitle=black,
  colback=black!3, colbacktitle=black!10, colframe=black!45,
  boxrule=0.5pt, arc=2pt,
  left=4pt, right=4pt, top=2pt, bottom=2pt,
  listing options={
    basicstyle=\ttfamily\scriptsize,
    breaklines=true, breakindent=0pt,
    columns=fullflexible, keepspaces=true,
    numbers=none,
    literate={-}{-}1,
  },
}

\definecolor{codegreen}{rgb}{0,0.6,0}
\definecolor{codegray}{rgb}{0.5,0.5,0.5}
\definecolor{codepurple}{rgb}{0.58,0,0.82}
\definecolor{backcolour}{rgb}{0.95,0.95,0.92}
\definecolor{reportink}{HTML}{332F2B}
\definecolor{reportaccent}{HTML}{896348}
\definecolor{reportmuted}{HTML}{82786D}
\definecolor{reportrule}{HTML}{DED6CA}
\definecolor{reporttablehead}{HTML}{F5EDE0}
\definecolor{reporttablerow}{HTML}{FFFFFF}
\definecolor{reporttokenbg}{HTML}{FAF6EF}
\colorlet{boxblue}{reportaccent}
\colorlet{boxbluebg}{reporttokenbg}

\lstdefinestyle{mystyle}{
    backgroundcolor=\color{backcolour},
    commentstyle=\color{codegreen},
    keywordstyle=\color{magenta},
    numberstyle=\tiny\color{codegray},
    stringstyle=\color{codepurple},
    basicstyle=\ttfamily\footnotesize,
    breakatwhitespace=false,
    breaklines=true,
    captionpos=b,
    keepspaces=true,
    numbers=none,
    numbersep=5pt,
    showspaces=false,
    showstringspaces=false,
    showtabs=false,
    tabsize=2
}
\definecolor{mygray1}{gray}{.95}
\definecolor{mygray2}{gray}{.9}
\definecolor{mygray3}{gray}{.95}

\newlength\savewidth
\newcolumntype{x}[1]{>{\centering\arraybackslash}p{#1pt}}

\newcommand{\app}{\raise.17ex\hbox{$\scriptstyle\sim$}}

\title{SAMTok-v2: A Flexible-Prompt Object Tokenizer with Dense Grounded Data at Scale}
{
\small
\author[]{SAMTok Team: ByteDance, UC Merced, PKU, WHU}
}

\fancypagestyle{firststyle}{%
  \fancyhead[R]{}%
  \fancyhead[L]{%
    \IfFileExists{seed/bytedance_tiktok_seed_logo.pdf}{%
      \raisebox{-28pt}[0pt][0pt]{\includegraphics[height=6mm]{seed/bytedance_tiktok_seed_logo.pdf}}%
    }{%
      {\sffamily\bfseries\fontsize{16pt}{16pt}\selectfont\color[HTML]{2E5AA8}ByteDance}%
    }%
  }%
}
\makeatletter
\renewcommand{\@toptitlebar}{\seedblue{\hrule height 0.5pt}\vskip 3.5mm}
\renewcommand{\@bottomtitlebar}{\vskip 3.5mm\seedblue{\hrule height 0.5pt}}
\renewcommand{\abstractinfont}{\fontsize{9}{11.5}\selectfont}
\renewcommand{\mymaketitle}{%
  \tcbset{enhanced, left=6mm, right=6mm, top=3.5mm, bottom=3.5mm, colback=white, colframe=seedbg, boxrule=0.5pt, before skip=0pt, grow to left by=1.5pt, grow to right by=1.5pt, arc=2.5mm}%
  {\setlength{\parskip}{0mm}\centering\nohyphens
    {\@toptitlebar \titlelist\par \@bottomtitlebar}
    \vskip 3.5mm
    \authorlist\par
  }
  \vskip 4mm
  \begin{tcolorbox}
    \setlength{\parindent}{0cm}
    \setlength{\parskip}{0cm}
    \begin{center}
      \beginabstract
      \vskip 1.5mm
    \end{center}
    \abstractlist\par
    \vskip 2mm
    {\setlength{\parskip}{0cm}\ifdefempty{\checkdatalist}{\vspace*{0.2cm}}{\checkdatalist\par}}
  \end{tcolorbox}
  \tcbset{reset}
  \FloatBarrier
  \thispagestyle{firststyle}
}
\renewcommand{\maketitle}{\mymaketitle\vskip 2.5mm}
\makeatother

\abstract{
Pixel-level abilities let a multimodal large language model (MLLM) perceive and refer to image regions.
SAMTok shows that two discrete tokens can represent an object, enabling an unchanged MLLM to learn region understanding and mask generation through next-token prediction. However, its tokenizer requires mask inputs, its training data provide limited dense grounded descriptions, and balancing region understanding with mask generation remains challenging. 
We present SAMTok-v2 with four significant improvements:
(1) A flexible-prompt object tokenizer maps point, box, and mask prompts to a shared two-token representation.
(2) DenseWorld-v2 annotates 11.2M SA-1B images with object masks and dense captions linked through phrase-to-object associations. We use these interleaved text and object tokens for mid-training with general VQA replay.
(3) Post-training constructs experts for segmentation, region captioning, dense grounded captioning, and VQA. Cold-start SFT on expert-generated responses and multi-teacher on-policy distillation (MOPD) integrate their capabilities, with balanced loss contributions across expert routes.
(4) Re-Refer repairs referring expressions for segmentation evaluation, giving the Re-RES benchmark, while a DGC benchmark separately measures caption content and phrase-to-mask grounding.
SAMTok-v2 4B achieves 79.5 gIoU on GRES, 65.5 grounded recall on DGC, and 68.6 on REGC. Its average across six VQA benchmarks is 79.1, 0.5 points below its backbone. We also provide various model sizes from 0.8B to 27B.
}

\date{December 2026}
\checkdata[Project Page]{\url{https://samtok-v2.harboryuan.workers.dev}}
\begin{document}
\newgeometry{top=2.0cm, bottom=1.8cm, left=2.5cm, right=2.5cm}
\maketitle

\begin{center}
\includegraphics[width=0.95\textwidth]{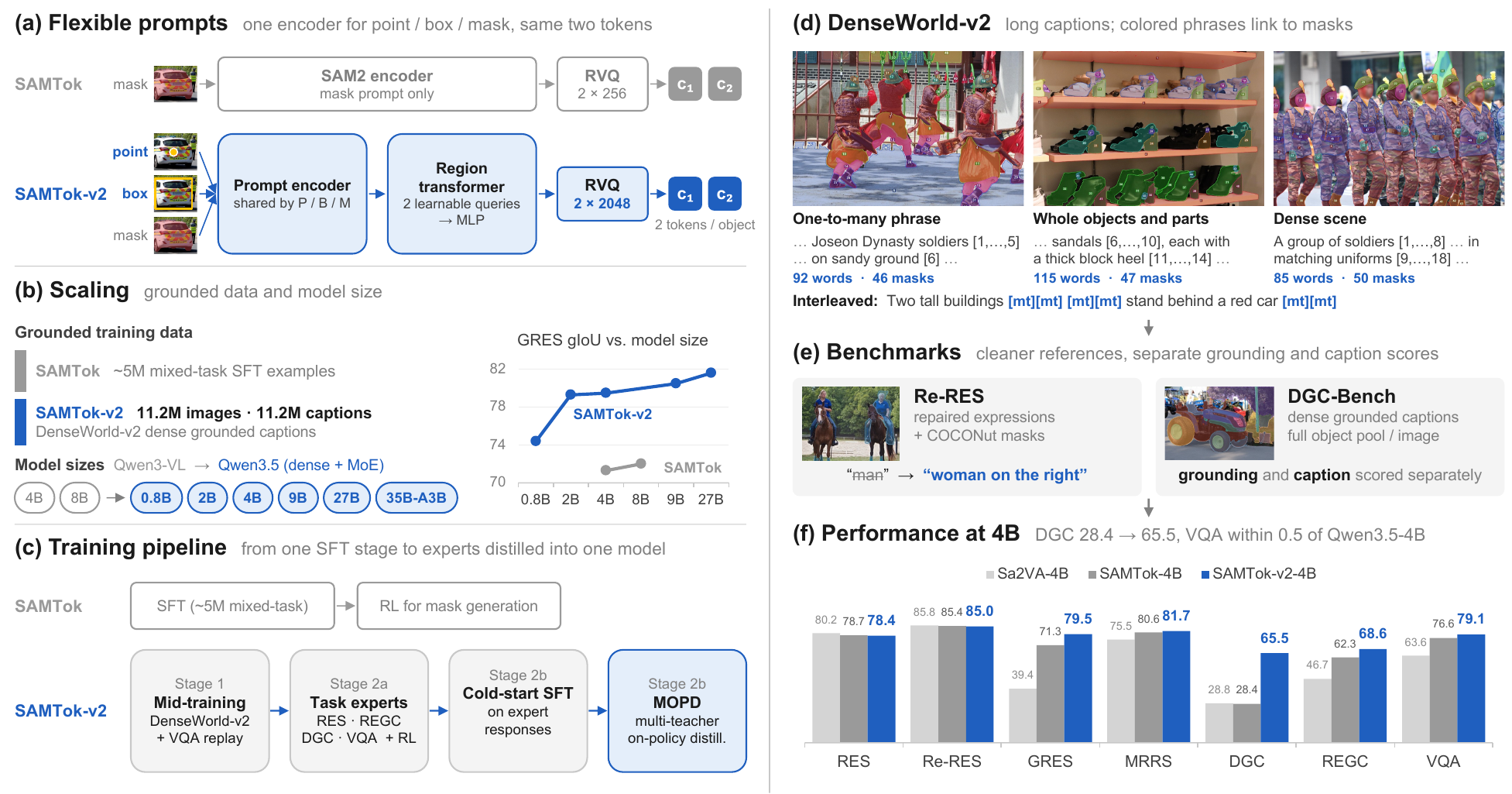}
\vspace{-1.5mm}
\captionsetup{hypcap=false}
\captionof{figure}{\textbf{Overview of SAMTok-v2.}
(a) Compared to SAMTok, SAMTok-v2 supports flexible visual prompts (point, box, and mask) using a unified encoder and discrete tokenizer.
(b) SAMTok-v2 scales up in both grounded data and model size, yielding significant improvements on understanding-heavy tasks.
(c) SAMTok-v2 integrates RL and Multi-Teacher On-Policy Distillation (MOPD) into a unified final model.
(d) DenseWorld-v2 provides large-scale, dense annotations covering one-to-many phrases and part-whole hierarchies.
(e) Re-RES and DGC-Bench for reliable and decoupled evaluation.
(f) Our 4B model achieves strong performance across tasks.
}
\label{fig:teaser}
\end{center}

\clearpage
\newgeometry{top=2.5cm, bottom=2.3cm, left=2.5cm, right=2.5cm, headheight=12pt, headsep=10pt, footskip=24pt}
\begingroup
\setcounter{tocdepth}{2}
\setlength{\cftparskip}{0pt}
\setlength{\cftbeforesecskip}{2.5pt}
\setlength{\cftbeforesubsecskip}{0pt}
\setlength{\cftbeforetoctitleskip}{0pt}
\setlength{\cftaftertoctitleskip}{8pt}
\tableofcontents
\endgroup
\clearpage

\section{Introduction}
\label{sec:intro}

Multimodal large language models (MLLMs) need to describe user-specified regions and segment objects referred to in language. LISA~\cite{lai2024lisa}, GLaMM~\cite{rasheed2024glamm}, and Sa2VA~\cite{yuan2025sa2va} connect MLLMs to segmentation decoders, while Qwen3-VL-Seg~\cite{qwen3vlseg_2026} uses a box-guided decoder. These methods learn mask prediction with segmentation supervision.

SAMTok~\cite{samtok} represents each region with two discrete tokens and reconstructs its mask through a separate tokenizer. The MLLM reads and generates these tokens using its existing architecture. Three gaps remain. Its tokenizer requires masks, limiting point- and box-based interaction. Its training data largely repurposes detection and segmentation annotations, with limited coverage of detailed grounded descriptions. Its variants trade off segmentation and region understanding (Tab.~\ref{tab:delivered_models}).

We present SAMTok-v2, which retains the two-token representation and extends the spatial interface, training data, and post-training procedure (Fig.~\ref{fig:teaser}). One model reads user-specified regions and generates grounded descriptions and masks through this interface.

The flexible-prompt tokenizer maps points, boxes, masks, and their combinations to a shared code vocabulary. A common encoder and residual quantizer let these inputs use the same two-token budget, while prompt dropout trains the tokenizer to handle missing prompt types. It achieves reconstruction IoU of 62.6 from a point and 67.7 from a box. With matched box-and-mask inputs, it reaches 71.8, compared with 71.2 for SAMTok~\cite{samtok}. Thus, the tokenizer accepts sparse spatial prompts while preserving reconstruction quality under matched inputs.

DenseWorld-v2 extends the DenseWorld-1M~\cite{li2025denseworld} data engine to 11.2M SA-1B~\cite{kirillov2023segment} images, pairing them with 11.2M dense grounded captions along with region descriptions and phrase-to-object associations. These associations support phrases referring to multiple objects and distinguish whole objects from their parts. We interleave each phrase with the token pairs of its associated objects and mid-train the MLLM through next-token prediction. We replay general VQA examples to retain visual understanding.

Post-training addresses the difficulty of combining region understanding and mask generation. We construct four experts for segmentation, region captioning, dense grounded captioning, and VQA. Segmentation reinforcement learning~\cite{liu2025understanding} improves localization and no-target rejection, while cycle-consistency rewards~\cite{zhang2026actor} train region descriptions. Expert-generated responses provide Cold-start SFT, followed by MOPD~\cite{mopd_2026}. We average losses over tokens within each route, then weight routes equally to balance supervision across response lengths.

We also address expression errors and incomplete references in segmentation and grounded caption evaluation. Re-Refer uses images and target masks to repair incorrect or ambiguous expressions, with two verification models approving each edit. We report results under both the official protocol and Re-RES, the repaired benchmark that pairs these expressions with COCONut~\cite{coconut_2024} masks. Our DGC benchmark separately measures caption content and phrase-to-mask grounding and retains a full object pool to evaluate valid predictions beyond the reference caption. We also test multi-round segmentation~\cite{segllm_2024} and VQA.
We develop a family of SAMTok-v2 models from 0.8B to 27B, with the 4B model reaching 79.5 gIoU on GRES, 65.5 grounded recall on DGC, and 68.6 on REGC. Its VQA average of 79.1 is 0.5 points below its backbone (Tab.~\ref{tab:delivered_models}). Our codebase, model checkpoints (0.8B--27B), DenseWorld-v2 dataset, and Re-RES and DGC-Bench benchmarks are publicly available on the project page.
Our contributions are:
\begin{itemize}
\item \textbf{Flexible-prompt tokenizer.} A shared encoder and quantizer map point, box, and mask prompts to two tokens per object while preserving mask reconstruction quality.
\item \textbf{A new DenseWorld-v2 dataset.} We build 11.2M image--caption pairs on SA-1B with dense phrase-to-mask links, providing interleaved text and region tokens for mid-training.
\item \textbf{Expert post-training with MOPD.} Cold-start SFT and task-routed MOPD integrate four experts, with equal weights for the token-normalized expert losses.
\item \textbf{New evaluation benchmarks.} Re-Refer repairs referring expressions and adopts refined masks, giving the Re-RES benchmark. Our DGC benchmark separately evaluates caption content and phrase-to-mask grounding.
\end{itemize}

\setcounter{dbltopnumber}{1}

\section{Flexible-Prompt Object Tokenizer}
\label{sec:tokenizer}

\subsection{Unified Region Interface}
\label{sec:interface}

The object tokenizer gives the MLLM a shared representation for reading user-specified regions and generating response masks.
Given an image $\mathcal{I}$ and a spatial prompt $\mathcal{P}$, the encoder produces a region embedding $\mathbf{z}=f_{\mathrm{enc}}(\mathcal{I},\mathcal{P})$. The quantizer maps it to $D$ codebook indices $c_{1:D}=Q(\mathbf{z})$. The image-conditioned decoder reconstructs the mask as $\hat{\mathcal{M}}=f_{\mathrm{dec}}(\mathcal{I},c_{1:D})$.
We register the codebook indices as tokens in the MLLM vocabulary. 
One encoder handles points, boxes, masks, and their combinations. All prompt types share a single quantizer and a code vocabulary. 

\subsection{Prompt-Agnostic Encoding}
\label{sec:encoding}
Following SAMTok~\cite{samtok}, we build the region encoder from the SAM2~\cite{ravi2024sam2} image encoder, prompt encoder, and two-way transformer. Given image features $\mathbf{F}$, the prompt encoder downsamples a mask prompt into a dense embedding $\mathbf{m}$ and adds it spatially to $\mathbf{F}$. Points and box corners instead become sparse tokens $\mathbf{s}$ with learned type embeddings that distinguish their roles. Learned placeholders handle absent prompt types. We concatenate $T$ learnable region queries $\mathbf{q}_{1:T}$ with the sparse prompt tokens and pass them, together with $\mathbf{F}+\mathbf{m}$, through the two-way transformer. The region queries aggregate image information conditioned on the supplied prompts. Their output features $\mathbf{r}_{1:T}$ are concatenated and projected by an MLP into one region embedding, $\mathbf{z}=g([\mathbf{r}_1;\dots;\mathbf{r}_T])$, which is passed to the shared quantizer. All prompt combinations for the same target are supervised by the same mask.

\subsection{Residual Quantization and Token Budget}
\label{sec:rq}

We use residual vector quantization (RVQ)~\cite{zeghidour2021soundstream,lee2022autoregressive} with $D$ codebooks of $K$ entries each. Starting from $\mathbf{u}_0=\mathbf{z}$, level $d$ selects the entry $\mathbf{e}^{(d)}_{c_d}$ nearest to $\mathbf{u}_{d-1}$ and updates the residual as $\mathbf{u}_d=\mathbf{u}_{d-1}-\mathbf{e}^{(d)}_{c_d}$. The decoder sums the entries as $\hat{\mathbf{z}}=\sum_{d=1}^{D}\mathbf{e}^{(d)}_{c_d}$ and uses this embedding with the image features to predict the mask. The $D K$ vocabulary entries allow $K^D$ code sequences.

We denote a configuration by \texttt{t}$T$\texttt{d}$D$\texttt{k}$K$, where $T$ is the number of region queries, $D$ is the number of code tokens per object, and $K$ is the number of entries per codebook. Our default, \texttt{t2d2k2048}, uses two code tokens per object and 4,096 object code entries. With matched box-and-mask inputs, its IoU is comparable to SAMTok~\cite{samtok} (Tab.~\ref{tab:tok_reconstruction}).

\subsection{Tokenizer Training}
\label{sec:tok_train}

We train the tokenizer on SA-1B~\cite{kirillov2023segment}, which contains about 11M images. Each object provides a target mask $\mathcal{M}$, an annotated box, and a point at the mask centroid.
We enable all prompt types in the first epoch. In subsequent epochs, we drop each prompt type independently with probability $0.3$ while retaining at least one. Every prompt combination for an object uses the same target mask.
We jointly optimize mask reconstruction and RVQ commitment:
\begin{equation}
\mathcal{L}_{\mathrm{tok}}
= \lambda_{\mathrm{bce}}\mathcal{L}_{\mathrm{bce}}
+ \lambda_{\mathrm{dice}}\mathcal{L}_{\mathrm{dice}}
+ \lambda_{\mathrm{rq}}\mathcal{L}_{\mathrm{commit}}.
\label{eq:tokenizer_loss}
\end{equation}
Binary cross-entropy and Dice losses compare $\hat{\mathcal{M}}$ with $\mathcal{M}$ at importance-sampled points~\cite{cheng2021masked}. Commitment matches $\mathbf{z}$ to each RVQ level's cumulative quantization.

We freeze the image and prompt encoders and optimize the region transformer, projection MLP, and mask decoder. We update the RVQ codebooks with exponential moving averages. After training, we freeze the tokenizer and precompute the object codes for MLLM training.

\section{DenseWorld-v2 Data Engine}
\label{sec:data}

\begin{figure}[ht]
\centering
\includegraphics[width=1.0\linewidth]{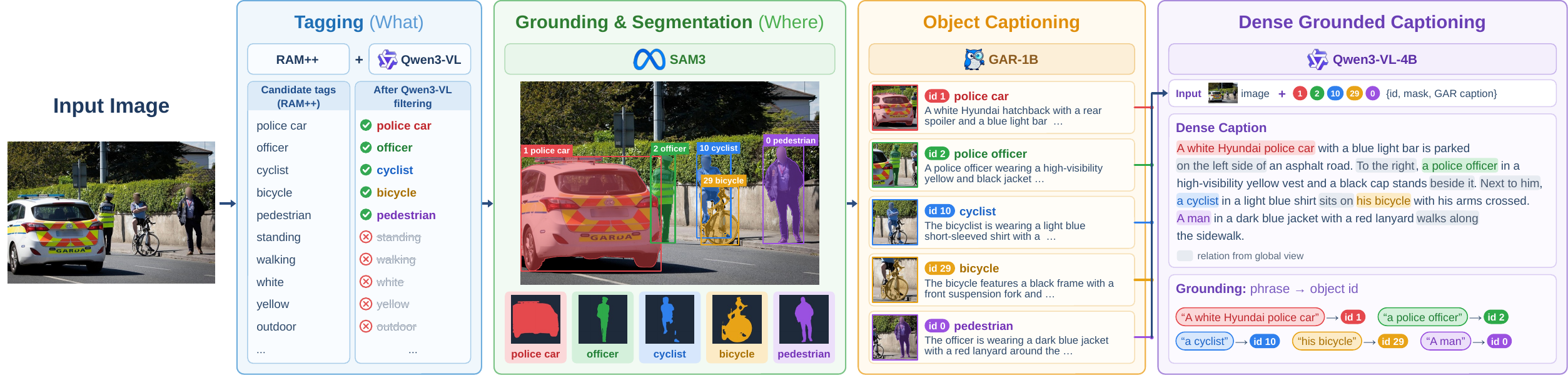}
\caption{\textbf{Overview of the DenseWorld-v2 data engine.} The pipeline progresses from open-vocabulary tagging (RAM++~\cite{ramplus_2023} and Qwen3-VL~\cite{qwen3_vl_2025}) and instance segmentation (SAM3~\cite{sam3_2026}) to region-level object captioning (GAR-1B~\cite{gar_2026}) and dense grounded captioning (Qwen3-VL-4B~\cite{qwen3_vl_2025} distilled from Gemini 3.1 Pro~\cite{gemini31pro_2026}).}
\label{fig:data_engine_pipeline}
\end{figure}

\noindent
\textbf{Motivation.} Learning to read and generate discrete region tokens requires large-scale supervision that densely links language to pixel-accurate masks. Extending DenseWorld-1M~\cite{li2025denseworld}, we build DenseWorld-v2, an automated five-stage data engine (Fig.~\ref{fig:data_engine_pipeline}) that pairs 11.2M SA-1B~\cite{kirillov2023segment} images with 11.2M image-level dense grounded captions (DGCs), local object descriptions, and linked object masks. Unlike datasets that provide only isolated region expressions or sparse image captions, DenseWorld-v2 synthesizes fine-grained local object attributes into coherent scene descriptions with dense phrase-to-mask grounding.

\noindent\textbf{Stage 1: Category Tagging.}
To identify candidate categories in each image, we first run RAM++~\cite{ramplus_2023} on the full image. Because global taggers often miss small or peripheral instances in cluttered scenes, we complement RAM++~\cite{ramplus_2023} with Qwen3-VL~\cite{qwen3_vl_2025}, which captions five views (the full image and four $1.5\times$-upscaled corner crops) and extracts up to 20 foreground object nouns per view. Qwen3-VL~\cite{qwen3_vl_2025} then filters the RAM++~\cite{ramplus_2023} candidates to discard abstract concepts, attributes, and actions (e.g., \textit{standing}, \textit{white}, \textit{outdoor}), merging the remaining tags with the caption-extracted nouns into a unified category list.

\noindent\textbf{Stage 2: Grounding and Segmentation.}
We prompt SAM3~\cite{sam3_2026} with each merged tag independently to localize matching instances with bounding boxes, binary masks, and confidence scores. Because open-vocabulary tags often include near-synonyms or overlapping concepts (e.g., \textit{cyclist} and \textit{person}), we retain detections with confidence at least 0.5 and apply box-based NMS at IoU $>0.8$, merging tags from suppressed boxes into the retained instance so multi-tag evidence is consolidated under one object ID.

\noindent\textbf{Stage 3: Object Captioning.}
Category labels alone lack the fine-grained attributes needed for grounded captioning. We feed the image together with each instance's binary mask into GAR-1B~\cite{gar_2026} to generate a mask-conditioned local description. Combining global context with RoI-aligned region features, GAR-1B produces a structured record with category, appearance, material, and state per instance.

\noindent\textbf{Stage 4: Phrase-to-Object Association.}
Given the image and object records, we prompt Gemini 3.1 Pro~\cite{gemini31pro_2026} to jointly write a scene-level caption and map each referring noun phrase (an exact substring) to one or more object IDs, supporting both single-instance and group grounding. From 176K teacher outputs, we retain 169K samples after filtering for caption length (between 200 and 2,000 characters), object count ($\ge 5$), and associations ($\ge 3$).

\noindent\textbf{Stage 5: Full-Corpus Grounded Recaptioning.}
To scale annotation to 11.2M images, we fine-tune Qwen3-VL-4B-Instruct with rank-16 LoRA for 12 epochs on 168K filtered teacher samples (reserving 1K disjoint images for evaluation). Running this distilled recaptioner across SA-1B~\cite{kirillov2023segment} yields nonempty grounded captions for 99.94\% of images.

\begin{figure}[t]
\centering
\includegraphics[width=\linewidth]{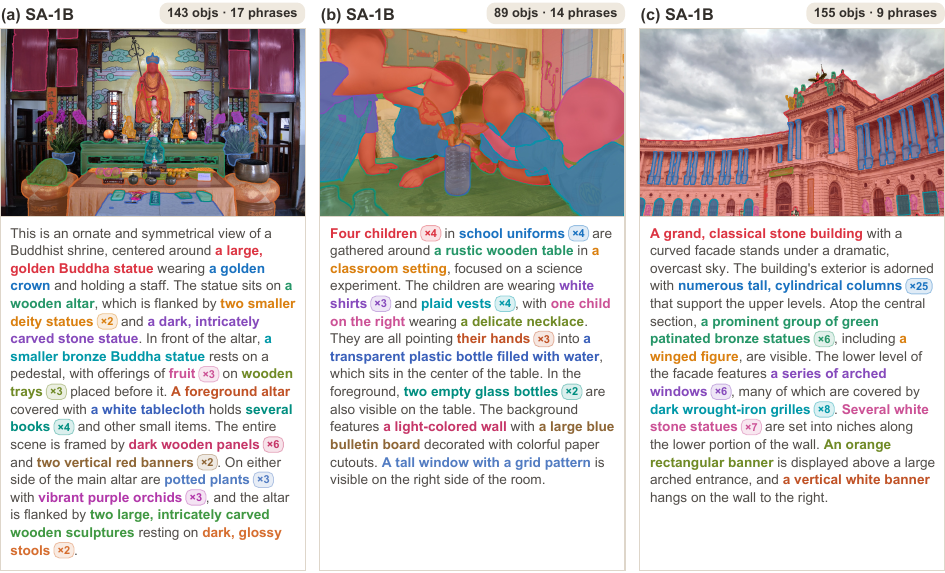}
\caption{\textbf{DenseWorld-v2 annotations.} Each phrase and its objects share one color; inline badges ($\times N$) denote phrases linked to multiple objects.}
\label{fig:supp_denseworld}
\end{figure}

\noindent\textbf{Dataset Statistics and Quality.}
DenseWorld-v2 comprises 11.2M SA-1B~\cite{kirillov2023segment} images paired with 11.2M dense grounded captions (99.94\% nonempty), complemented by 106K COCO~\cite{lin2014coco} grounded captions. Each caption averages 111.3 words and 12.5 grounded phrases, with 24.8\% referring to multiple objects (6.2 instances on average). Figure~\ref{fig:supp_denseworld} illustrates representative annotations covering one-to-many phrases and part-whole hierarchies. On the 1K held-out set with identical object lists, the 4B recaptioner matches the Gemini 3.1 Pro~\cite{gemini31pro_2026} teacher in object coverage (62.6\% vs.\ 62.7\%) and phrase density (12.3 vs.\ 12.7). A blinded Claude Opus 5.5~\cite{opus55_2026} audit on 199 stratified images reports 93.9\% grounding precision for the recaptioner (vs.\ 93.5\% for the teacher) and a 2.4\% phrase hallucination rate (vs.\ 1.1\%). See Appendix~\ref{sec:suppl_denseworld_generation} for details.

\section{Model Training and Evaluation}
\label{sec:training}

\begin{figure}[ht]
\centering
\includegraphics[width=1.0\linewidth]{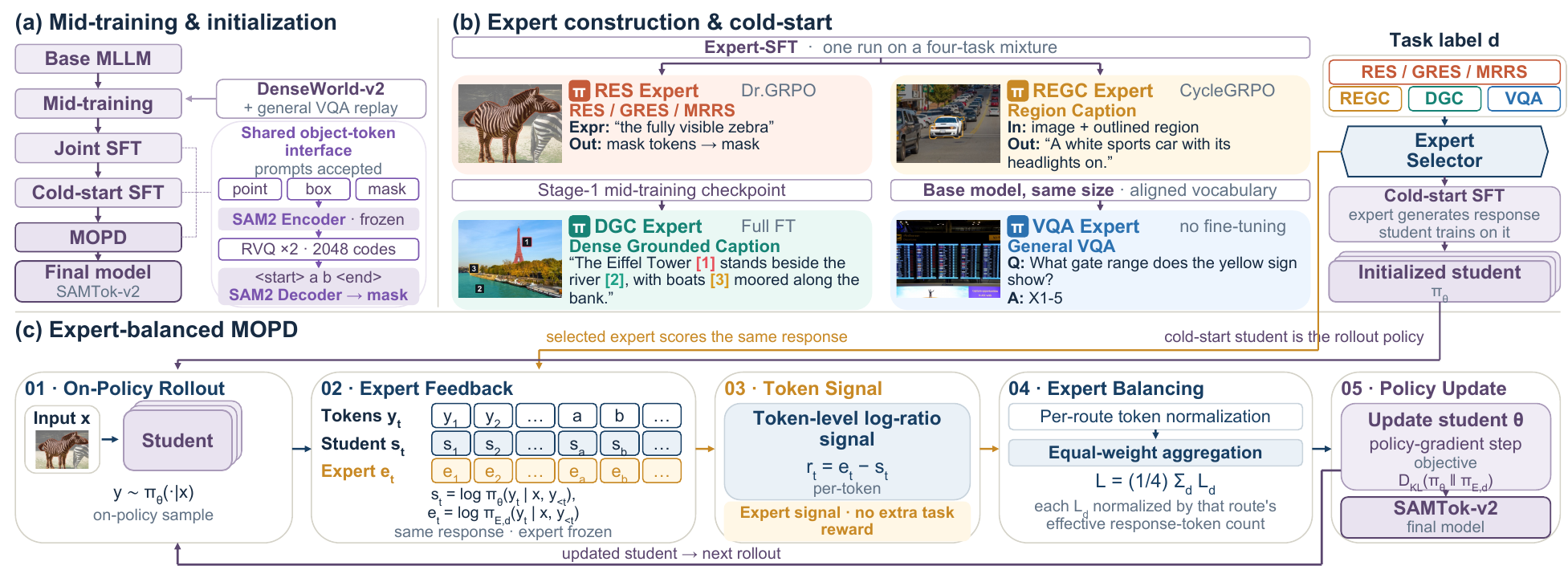}
\caption{\textbf{Training pipeline of SAMTok-v2.}
(a) Representation and SFT: discrete region tokens connect the MLLM to masks, and the MLLM proceeds from Stage 1 mid-training on dense grounded captions with VQA replay to Stage 2.
(b) Expert policies to one student: Stage 2a builds four task experts, and a task label selects one expert per prompt, whose responses initialize the unified student by Cold-start SFT.
(c) Multi-teacher on-policy distillation updates the student using token-level reverse-KL signals from task-selected experts.}
\label{fig:training_pipeline}
\end{figure}

\noindent
\textbf{Overview.} Our goal is a single deployable model that supports RES, GRES, MRRS, region captioning, dense grounded captioning, and general VQA through a shared object-token interface.
We train the model in two stages (Fig.~\ref{fig:training_pipeline}), using the frozen tokenizer described in Section~\ref{sec:tokenizer}. Stage~1 mid-trains the MLLM on DenseWorld-v2 with general VQA replay, establishing dense grounded generation and providing checkpoints for subsequent adaptation.
Stage~2 begins with Joint SFT, a single run on the full task mixture from the Stage~1 checkpoint; it is the initialization of Stage~2b and the baseline in Table~\ref{tab:mopd_stages}.
Stage~2a constructs four task experts. Expert-SFT, a separate task-focused run used only as the reinforcement learning initialization, followed by segmentation RL produces the RES Expert for RES, GRES, and MRRS, while CycleGRPO~\cite{zhang2026actor} trains the REGC Expert. The DGC Expert provides dense, grounded generation supervision, and the VQA Expert provides general multimodal question-answering supervision.
Stage~2b integrates these experts into one student. We call the supervised distillation of expert-generated responses that initializes the student Cold-start SFT, and then apply multi-teacher on-policy distillation (MOPD) with balanced expert contributions.
We apply the full training framework to the 0.8B--27B dense models, and additionally mid-train a 35B-A3B mixture-of-experts (MoE) model with about 3B active parameters.

\subsection{Stage 1: Mid-Training}
\label{sec:train_mid}

Stage~1 teaches the MLLM to read and write object tokens at scale: it learns how object tokens relate to language, and how to organize many objects and their correspondences within one description.
The resulting model initializes the grounded experts in Stage~2.

We extend the vocabulary with the $D \cdot K$ object tokens and two delimiters, \texttt{<|mt\_start|>} and \texttt{<|mt\_end|>}, adding 4,098 vocabulary entries. We initialize the new input embedding and output rows to match the norm of the original rows.
In the input embedding and output matrices of dense models, we update the newly added vocabulary rows and freeze the original rows.
Each grounded phrase is wrapped as \texttt{<p>}\,phrase\,\texttt{</p>} and followed by one token group per referred object, \texttt{<|mt\_start|>}\,$c_1\,c_2$\,\texttt{<|mt\_end|>}.
We freeze the tokenizer and precompute all object codes offline, so MLLM training never needs to run the tokenizer.

The grounded corpus comprises approximately 11.2M SA-1B DGCs from DenseWorld-v2 and 106K DGCs produced by the same engine on COCO~\cite{lin2014coco}, in the interleaved format above.
We further mix in approximately 969K general VQA samples from Honey-Data-1M~\cite{honeydata_2026}, about 8\% of the 12.3M samples, so that mid-training does not erode general multimodal ability.
We exclude all images used by our evaluation benchmarks, including the RefCOCO/+/g validation and test images, from the training data.

For dense models, we fine-tune the language backbone for one epoch with the vision encoder and projector frozen, packing samples into sequences of 5,120 tokens. The MoE variant uses ESFT~\cite{wang2024esft} to update selected experts and shared language model components.
All model sizes share this data mixture and object-token interface.

\subsection{Stage 2a: Task Experts}
\label{sec:train_expert}

Expert-SFT on segmentation, region captioning, DGC, and general VQA initializes the segmentation and region captioning policies. All four experts use the same frozen tokenizer and object-token vocabulary.

\noindent\textbf{RES Expert.} Following Dr.~GRPO~\cite{liu2025understanding}, we jointly optimize RES, GRES, and MRRS. Rewards use decoded-mask IoU for examples with targets and correct rejection for no-target GRES.

\noindent\textbf{REGC Expert.} We train the region captioning policy with CycleGRPO~\cite{zhang2026actor} on full images and region crops. The model localizes its generated description in the same image and receives a reward based on the recovered mask's overlap with the target.

\noindent\textbf{DGC Expert.} The expert generates dense captions with object tokens for each region linked to a phrase.

\noindent\textbf{VQA Expert.} We use the corresponding same-size base model~\cite{qwen35_2026,qwen38_2026} with an aligned vocabulary to supervise general visual question answering.

\subsection{Stage 2b: Multi-Teacher On-Policy Distillation}
\label{sec:train_mopd}

We use multi-teacher on-policy distillation (MOPD)~\cite{mopd_2026} to integrate the four task experts into a single student. Each expert supervises the student's generated responses for its corresponding tasks, transferring segmentation, region captioning, dense grounded captioning, and general VQA capabilities into one model.

\noindent\textbf{Cold-start SFT.} Starting from the Joint SFT model, we first perform supervised distillation using responses generated by the four experts. We sample approximately 20K prompts per expert, covering RES, GRES, MRRS, region captioning, DGC, and general VQA, and ask the corresponding expert to generate each response.
The resulting approximately 80K examples provide the Cold-start SFT initialization for subsequent MOPD. Training uses the expert-generated responses as targets, with loss applied only to the final response and its end token. Earlier conversation turns and reference regions remain part of the input context.

\noindent\textbf{Training prompts and expert routing.} MOPD uses approximately 100K prompts: 15K RES, 24K GRES, 30K MRRS, 16K region captioning, 6K general VQA, and 9K DGC prompts. Region captioning prompts include both full-image and crop-based inputs, while DGC prompts cover both COCO and SA-1B images.
Each prompt carries a task label that selects the corresponding teacher. The RES Expert supervises RES, GRES, and MRRS; the REGC Expert supervises region captioning; the DGC Expert supervises dense grounded captioning; and the VQA Expert supervises general visual question answering. Task labels select teachers during training only.

\noindent\textbf{On-policy expert supervision.} For an input $x$, the student policy $\pi_{\theta}$ samples a response $y$. The selected expert $\pi_{E_d}$ evaluates the same response continuation and provides token-level feedback on the states the student visits. 
All expert parameters remain frozen.
For each sampled token $y_t$, the distillation signal is the difference $r_t=\log\pi_{E_d}(y_t\mid x,y_{<t})-\log\pi_{\theta}(y_t\mid x,y_{<t})$ between the expert's and student's log probabilities.
We use this signal in a policy gradient update targeting the reverse KL divergence from the student to the selected expert. We use no additional task-specific reward during distillation, so textual answers and object token outputs follow the same training procedure.

\noindent\textbf{Expert-balanced optimization.} Response lengths vary substantially across tasks: segmentation often produces short object token sequences, whereas region captioning, DGC, and VQA generate longer textual responses. A global token average would therefore assign greater weight to expert routes with more response tokens.
We group the distillation loss by the four expert routes, with RES, GRES, and MRRS sharing the segmentation route. We normalize each route-specific loss by the corresponding number of supervised response tokens and combine the four normalized losses with equal weights. This balances expert contributions regardless of prompt count or response length.

\subsection{Benchmarks: Re-RES and DGC-Bench}
\label{sec:benchmarks}

\noindent\textbf{Re-RES.}
Referring segmentation evaluates whether a predicted mask matches the object specified by an expression. 
Incorrect or ambiguous expressions and imprecise reference masks can therefore confound model evaluation. 
We construct Re-RES by revising both annotations on the validation splits of RefCOCO~\cite{yu2016refexp}, RefCOCO+~\cite{yu2016refexp}, and RefCOCOg~\cite{mao2016refcocog}.
Our Re-Refer pipeline checks expressions against the image and target mask, flagging \textit{13.5\%} as incorrect or ambiguous. 
It retains valid expressions and minimally rewrites flagged ones, accepting a rewrite only when both the expression judge and a separate verifier assess it as correct.
We replace the original reference masks with the corresponding COCONut~\cite{coconut_2024} masks and remove samples without a match. The 
resulting benchmark contains 21.7K expressions, including 1.4K accepted rewrites.
All models are evaluated on the same retained samples.
See Appendix~\ref{sec:suppl_eval_segmentation} for construction details.

\noindent\textbf{DGC-Bench.}
Sparse grounded caption references may omit visible objects, causing correct predictions to receive no credit or be counted as false positives. 
Following GCG~\cite{rasheed2024glamm}, we evaluate on the same 300 SA-1B~\cite{kirillov2023segment} and 300 COCO~\cite{lin2014coco} images. 
Our data engine provides dense captions, object masks, category labels, and phrase-to-object links. 
We retain the full annotated object pool, including objects absent from the reference caption.
Grounding evaluation requires semantically compatible phrases and mask IoU $\geq 0.5$, using union masks for phrases referring to multiple objects.
Grounded recall (GR) measures the fraction of distinct reference object sets recovered. We use GR as the primary metric because it measures how completely a model grounds the reference objects with compatible descriptions.
Grounding precision (P) checks the validity of predicted groundings, including additional objects verified against the full object pool, while mean matched-mask IoU (mIoU) measures localization accuracy.
Independently of mask accuracy, caption coverage (Cov) measures the reference content mentioned in the prediction, and caption correctness (Corr) measures the fraction of generated claims supported by the annotations.
These complementary metrics assess errors that GR alone does not capture. See Appendix~\ref{sec:suppl_eval_dgc} for metric definitions and evaluation details.

\section{Experiments}
\label{sec:results}

\subsection{Evaluation Protocol}

\phantomsection\label{sec:eval_res}%
\noindent\textbf{Referring segmentation.}
We report mean gIoU over eight official splits of RefCOCO~\cite{yu2016refexp}, RefCOCO+~\cite{yu2016refexp}, and RefCOCOg~\cite{mao2016refcocog}. Re-RES uses three validation splits with repaired expressions and COCONut~\cite{coconut_2024} masks, comprising 21,702 expressions after filtering.

\noindent\textbf{Dense grounded captioning.}
We evaluate on 300 images each from SA-1B~\cite{kirillov2023segment} and COCO~\cite{lin2014coco}, and report mean grounded recall across the two subsets, counting each distinct reference object set once. Inputs are capped at 2,048 visual tokens, and masks are resized to a common grid with a longest side of 384 pixels.

\noindent\textbf{Other tasks.}
GRES averages gIoU over three gRefCOCO~\cite{liu2023gres} splits. MRRS averages gIoU over three SegLLM~\cite{segllm_2024} datasets and one to five turns of reference mask history. REGC averages positive and negative question scores on DLC-Bench~\cite{dam_2025}, with the full image and a region crop as input. VQA averages DocVQA~\cite{mathew2021docvqa}, MMBench~\cite{liu2024mmbench}, MME~\cite{fu2023mme}, MMMU~\cite{yue2024mmmu}, RealWorldQA~\cite{xai2024realworldqa}, and SEED-Bench~\cite{li2024seedbench}.

\subsection{Main Results}
\label{sec:exp_models}
\noindent\begin{minipage}[t]{0.49\textwidth}
\vspace{0pt}
\noindent\textbf{Tokenizer reconstruction.}
We evaluate reconstruction on 5,000 masks from five datasets using mask centroids as points and tight bounding boxes (Tab.~\ref{tab:tok_reconstruction}). At the same two-token budget, SAMTok-v2 substantially improves reconstruction from sparse prompts, increasing point-prompt IoU from 5.6 to 62.6. Box and mask inputs also improve, while reconstruction with combined box-and-mask inputs remains comparable to SAMTok~\cite{samtok}.
\end{minipage}\hfill
\begin{minipage}[t]{0.48\textwidth}
\vspace{0pt}
\centering
\footnotesize
\setlength{\tabcolsep}{2pt}
\captionsetup{font=footnotesize,hypcap=false}
\captionof{table}{\textbf{Tokenizer reconstruction.} Mask IoU (\%) with two object tokens. P, B, and M denote point, box, and mask prompts.}
\label{tab:tok_reconstruction}
\begin{tabular*}{\linewidth}{@{\extracolsep{\fill}}lrrrrrr@{}}
\toprule
Tokenizer & P & B & M & P+B & P+M & B+M \\
\midrule
SAMTok~\cite{samtok} & 5.6 & 12.3 & 22.7 & 14.8 & 40.6 & 71.2 \\
SAMTok-v2 & 62.6 & 67.7 & 70.9 & 69.6 & 71.9 & 71.8 \\
\bottomrule
\end{tabular*}
\end{minipage}

\begin{figure}[t]
\centering
\includegraphics[width=\linewidth]{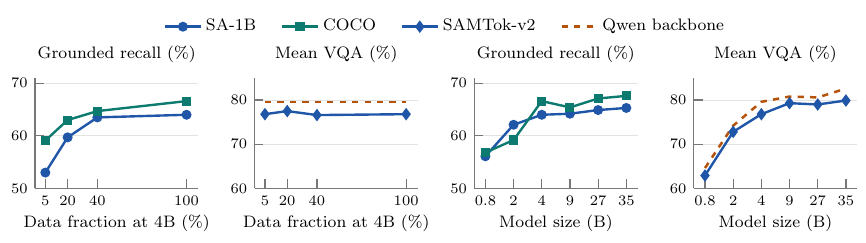}
\caption{\textbf{Mid-training scaling.} Runs use one epoch with fixed mixture proportions. Dashed lines show the corresponding Qwen backbones. The 35B point denotes 35B-A3B, trained with ESFT~\cite{wang2024esft} at $5{\times}10^{-5}$.}
\label{fig:mid_training_scaling}
\end{figure}

\phantomsection\label{sec:exp_midtraining}%
\noindent\textbf{Mid-training scaling.}
Increasing the training data improves grounded recall by 11.0 points on SA-1B~\cite{kirillov2023segment} and 7.5 points on COCO~\cite{lin2014coco}, while mean VQA remains stable (Fig.~\ref{fig:mid_training_scaling}). The gains mainly come from higher coverage and grounding precision, with little change in matched-mask IoU. Scaling the model beyond 4B yields limited further gains in grounded recall, while general VQA improves up to 9B and is flat beyond it.

\begin{table}[t]
\centering
\footnotesize
\setlength{\tabcolsep}{1.5pt}
\caption{\textbf{Comparison with existing methods.} Each task reports the arithmetic mean across its datasets, splits, or settings (0--100).}
\label{tab:delivered_models}
\begin{tabular*}{\columnwidth}{@{\extracolsep{\fill}}llrrrrrrr@{}}
\toprule
& & \multicolumn{7}{c}{\textbf{Average scores}} \\
\cmidrule(l){3-9}
Method & Scale & RES & Re-RES & GRES & MRRS & DGC & REGC & VQA \\
& & gIoU & gIoU & gIoU & gIoU & GR & Score & Score \\
\multicolumn{2}{@{}l}{\textbf{\# datasets}} & \textbf{3} & \textbf{3} & \textbf{1} & \textbf{3} & \textbf{2} & \textbf{1} & \textbf{6} \\
\midrule
SAMTok~\cite{samtok}$^{\rm o}$ & 4B & 78.7 & 85.4 & 71.3 & 80.6 & 28.4 & 62.3 & 76.6 \\
SAMTok~\cite{samtok}$^{\rm u}$ & 4B & 0.0 & 0.0 & 38.3 & 34.6 & 0.0 & 64.7 & 33.8 \\
SAMTok~\cite{samtok}$^{\rm u+g}$ & 4B & 81.5 & 86.9 & 74.1 & 81.8 & 29.3 & 16.4 & 32.4 \\
SAMTok~\cite{samtok}$^{\rm o}$ & 8B & 79.5 & 86.1 & 72.0 & 81.3 & 31.7 & 63.2 & 76.6 \\
Sa2VA~\cite{yuan2025sa2va} & 4B & 80.2 & 85.8 & 39.4 & 75.5 & 28.8 & 46.7 & 63.6 \\
Sa2VA~\cite{yuan2025sa2va} & 8B & 80.9 & 86.6 & 39.0 & 76.5 & 26.5 & 42.6 & 71.9 \\
HiMTok~\cite{himtok_2025} & 8B & 76.5 & 80.2 & 58.9 & 11.7 & -- & 35.3 & 36.4 \\
STAMP~\cite{liu2026STAMP} & 2B & 80.3 & 87.5 & 36.3 & 11.8 & -- & 38.9 & 64.5 \\
Qwen3.5~\cite{qwen35_2026} & 4B & -- & -- & -- & -- & -- & 53.4 & 79.6 \\
Qwen3.5~\cite{qwen35_2026} & 9B & -- & -- & -- & -- & -- & 52.5 & 80.8 \\
\midrule
SAMTok-v2 & 0.8B & 75.2 & 82.2 & 74.4 & 78.2 & 59.7 & 59.2 & 63.9 \\
& 2B & 77.1 & 83.9 & 79.3 & 80.4 & 62.2 & 60.8 & 73.0 \\
& 4B & 78.4 & 85.0 & 79.5 & 81.7 & 65.5 & 68.6 & 79.1 \\
& 9B & 79.2 & 85.8 & 80.5 & 82.3 & 64.8 & 64.9 & 80.7 \\
& 27B & 79.7 & 86.2 & 81.6 & 83.1 & 65.6 & 68.3 & 80.4 \\
\bottomrule
\end{tabular*}
\par\smallskip
{\footnotesize\raggedright o: original; u: understanding; u+g: understanding + generation.\par}
\end{table}

\noindent\textbf{Comparison with existing methods.}
SAMTok-v2 achieves the highest GRES, MRRS, DGC, and REGC scores among the methods in Tab.~\ref{tab:delivered_models}. The largest gain is on DGC-Bench, where SAMTok-v2 4B reaches 65.5 grounded recall, compared with 28.4 for the original SAMTok~\cite{samtok} 4B checkpoint. At the same model size, it also improves GRES by 8.2 points and REGC by 6.3 points, while maintaining comparable performance on official RES and Re-RES. These gains are achieved within a single checkpoint that retains general multimodal ability, with mean VQA scores within 0.5 points of the corresponding Qwen3.5~\cite{qwen35_2026} backbones at both 4B and 9B.

\subsection{Ablation Study}
\label{sec:exp_ablations}

\begin{table}[t]
\centering
\footnotesize
\setlength{\tabcolsep}{6pt}
\caption{\textbf{Tokenizer design ablations with mask inputs.} Bold indicates the default configuration.}
\label{tab:tok_ablation}
\begin{minipage}[t]{0.42\linewidth}
\centering
\renewcommand{\arraystretch}{1.17}
\begin{tabular*}{\linewidth}{@{\extracolsep{\fill}}rrr@{}}
\toprule
\multicolumn{3}{c}{\textbf{(a) Codebook size $K$} ($T{=}2, D{=}2$)} \\
\cmidrule(lr){1-3}
$K$ & IoU $\uparrow$ & Boundary-F $\uparrow$ \\
\midrule
256 & 69.1 & 85.0 \\
512 & 69.8 & 85.6 \\
1024 & 70.5 & 86.4 \\
\textbf{2048} & \textbf{70.9} & \textbf{86.7} \\
4096 & 71.0 & 86.8 \\
\bottomrule
\end{tabular*}
\end{minipage}\hfill
\begin{minipage}[t]{0.54\linewidth}
\centering
\renewcommand{\arraystretch}{1.05}
\begin{tabular*}{\linewidth}{@{\extracolsep{\fill}}lrrr@{}}
\toprule
\multicolumn{4}{c}{\textbf{(b) Region queries $T$ and depth $D$}} \\
\cmidrule(lr){1-4}
Varied parameter & Value & IoU $\uparrow$ & Boundary-F $\uparrow$ \\
\midrule
$T$ ($D{=}2, K{=}512$) & 2 & 69.8 & 85.6 \\
 & 4 & 69.5 & 85.2 \\
 & 8 & 69.8 & 85.8 \\
\midrule
$D$ ($T{=}2, K{=}2048$) & \textbf{2} & \textbf{70.9} & \textbf{86.7} \\
 & 4 & 73.1 & 89.5 \\
\bottomrule
\end{tabular*}
\end{minipage}
\end{table}

\noindent\textbf{Tokenizer design.}
We vary the number of region queries $T$, quantization depth $D$, and codebook size $K$ with mask inputs (Tab.~\ref{tab:tok_ablation}). Increasing the codebook size yields diminishing returns, while adding region queries provides no improvement. Increasing the representation from two to four code tokens improves reconstruction IoU by 2.2 points, at the cost of doubling the sequence length per object. We use two queries, two code tokens, and 2,048 entries per codebook to balance reconstruction quality and sequence length.

\begin{table}[t]
\centering
\footnotesize
\setlength{\tabcolsep}{1.8pt}
\renewcommand{\arraystretch}{0.95}
\caption{\textbf{Task experts before and after RL across model scales.} RES, Re-RES, GRES, and MRRS report mean gIoU; N-acc is no-target accuracy on GRES val; Full and Zoom are DLC-Bench~\cite{dam_2025} full-image and zoom-in average scores. Bold marks the better stage at each scale.}
\label{tab:expert_training}
\begin{tabular*}{\columnwidth}{@{\extracolsep{\fill}}llrrrrrrr@{}}
\toprule
& & \multicolumn{5}{c}{RES Expert (Dr.~GRPO)} & \multicolumn{2}{c}{REGC Expert} \\
\cmidrule(lr){3-7}\cmidrule(l){8-9}
Scale & Stage & RES & Re-RES & GRES & N-acc & MRRS & Full & Zoom \\
\midrule
0.8B & Expert-SFT & 75.3 & 82.2 & 70.1 & 62.3 & 78.3 & 55.3 & 56.4 \\
     & RL  & \textbf{75.7} & \textbf{82.6} & \textbf{78.1} & \textbf{86.5} & \textbf{78.7} & \textbf{56.3} & \textbf{62.3} \\
\addlinespace[2pt]
2B   & Expert-SFT & 77.1 & 84.1 & 73.2 & 69.3 & 79.7 & 63.8 & 64.4 \\
     & RL  & \textbf{77.5} & \textbf{84.3} & \textbf{80.5} & \textbf{93.8} & \textbf{79.9} & \textbf{65.4} & \textbf{67.3} \\
\addlinespace[2pt]
4B   & Expert-SFT & 78.6 & 85.6 & 74.5 & 71.5 & 80.3 & 62.3 & 70.4 \\
     & RL  & \textbf{79.1} & \textbf{85.8} & \textbf{81.3} & \textbf{90.3} & \textbf{81.4} & \textbf{67.0} & \textbf{72.6} \\
\addlinespace[2pt]
9B   & Expert-SFT & 79.2 & 86.0 & 73.8 & 69.0 & 81.6 & 61.2 & 67.6 \\
     & RL  & \textbf{79.6} & \textbf{86.3} & \textbf{80.7} & \textbf{88.2} & \textbf{81.9} & \textbf{63.0} & \textbf{71.5} \\
\addlinespace[2pt]
27B  & Expert-SFT & 79.7 & 86.4 & 72.1 & 63.1 & 83.2 & 62.6 & 70.7 \\
     & RL  & \textbf{80.1} & \textbf{86.6} & \textbf{82.8} & \textbf{92.3} & \textbf{83.4} & \textbf{65.7} & \textbf{72.8} \\
\bottomrule
\end{tabular*}
\end{table}

\phantomsection\label{sec:exp_experts}%
\noindent\textbf{Expert training.}
Joint reinforcement learning (RL) with Dr.~GRPO~\cite{liu2025understanding} consistently improves all segmentation tasks across model scales, with the most pronounced gain on GRES (Tab.~\ref{tab:expert_training}). Rather than altering single-target mask quality, RL primarily teaches the policy when to abstain: validation no-target accuracy rises by 18.8 points at 4B while target-present accuracy remains at 99.6\%, and multi-round localization (MRRS) improves in tandem. For the REGC Expert, optimization with CycleGRPO~\cite{zhang2026actor} improves DLC-Bench~\cite{dam_2025} scores across all scales under both full-image and zoom-in settings. Requiring generated descriptions to re-localize the target region simultaneously rewards distinctive object attributes on positive questions and penalizes unsupported claims on negative questions.

\begin{table}[t]
\centering
\footnotesize
\setlength{\tabcolsep}{1.8pt}
\renewcommand{\arraystretch}{0.95}
\caption{\textbf{Expert distillation across model scales.} We compare Joint SFT with the unified student after Cold-start SFT and MOPD~\cite{mopd_2026}. Bold marks the best stage at each scale.}
\label{tab:mopd_stages}
\begin{tabular*}{\columnwidth}{@{\extracolsep{\fill}}llrrrrrr@{}}
\toprule
Scale & Stage & Re-RES & GRES & MRRS & REGC & DGC & VQA \\
\midrule
0.8B & Joint SFT    & 81.9 & 72.0 & \textbf{78.3} & 56.2 & 59.5 & \textbf{65.3} \\
     & + MOPD       & \textbf{82.2} & \textbf{74.4} & 78.2 & \textbf{59.2} & \textbf{59.7} & 63.9 \\
\addlinespace[2pt]
2B   & Joint SFT    & \textbf{83.9} & 70.2 & 80.1 & 59.7 & \textbf{62.8} & 72.8 \\
     & + MOPD       & \textbf{83.9} & \textbf{79.3} & \textbf{80.4} & \textbf{60.8} & 62.2 & \textbf{73.0} \\
\addlinespace[2pt]
4B   & Joint SFT    & 85.2 & 73.8 & 80.8 & 64.8 & 65.2 & 77.9 \\
     & + Cold-start & \textbf{85.6} & 79.4 & \textbf{81.9} & 64.8 & 62.5 & 78.8 \\
     & + MOPD       & 85.0 & \textbf{79.5} & 81.7 & \textbf{68.6} & \textbf{65.5} & \textbf{79.1} \\
\addlinespace[2pt]
9B   & Joint SFT    & 85.7 & 74.5 & 81.8 & 64.5 & \textbf{66.1} & 80.4 \\
     & + MOPD       & \textbf{85.8} & \textbf{80.5} & \textbf{82.3} & \textbf{64.9} & 64.8 & \textbf{80.7} \\
\addlinespace[2pt]
27B  & Joint SFT    & 86.1 & 77.1 & 83.0 & 61.6 & \textbf{66.8} & 79.8 \\
     & + MOPD       & \textbf{86.2} & \textbf{81.6} & \textbf{83.1} & \textbf{68.3} & 65.6 & \textbf{80.4} \\
\bottomrule
\end{tabular*}
\end{table}

\phantomsection\label{sec:exp_mopd}%
\noindent\textbf{Expert distillation.}
Disentangling the two post-training stages at 4B reveals their complementary roles (Tab.~\ref{tab:mopd_stages}). Offline initialization on expert responses (Cold-start SFT) suffices to transfer short, discrete mask-token predictions, capturing nearly all of the 5.7-point GRES gain, but leaves open-ended region captioning unchanged and slightly degrades DGC grounded recall. Subsequent multi-teacher on-policy distillation (MOPD)~\cite{mopd_2026} with token-normalized gradient balancing resolves this trade-off: supervising the student on its own rollouts improves REGC by 3.8 points and restores DGC while preserving segmentation and VQA performance. Across all five scales, MOPD consistently consolidates the experts' GRES and REGC gains into a single checkpoint without eroding Re-RES or MRRS, while maintaining general VQA from 2B upward; only the 0.8B student shows a slight VQA drop, reflecting the backbone capacity needed to absorb multiple specialists without interference. We further ablate the MOPD prompt data mixture in Appendix~\ref{sec:suppl_posttraining}.

\subsection{Benchmark Validation}
\label{sec:exp_bench_effectiveness}

\noindent\begin{minipage}[t]{0.52\textwidth}
\vspace{0pt}
\noindent\textbf{Re-Refer.}
In a blinded human audit of 300 samples, rewriting reduces the error rate of flagged expressions from 71.6\% to 15.2\% ($p<10^{-8}$), and rejected expressions are erroneous more often than retained ones (41.3\% vs.\ 13.8\%). A blinded review by Claude Opus 5.5~\cite{opus55_2026} on the same samples reaches the same conclusions (52.4\% to 2.2\% after rewriting; 37.2\% vs.\ 0.0\% for rejected and retained expressions). Holding masks fixed, repaired expressions raise gIoU by 9.8--13.8 points for every evaluated model on the rewritten examples (Tab.~\ref{tab:rerefer_effectiveness}). Original and COCONut~\cite{coconut_2024} masks both identify the target, and COCONut masks follow object boundaries more closely (see Appendix~\ref{sec:suppl_benchmark_validation}).
\end{minipage}\hfill
\begin{minipage}[t]{0.45\textwidth}
\vspace{0pt}
\centering
\footnotesize
\setlength{\tabcolsep}{2pt}
\captionsetup{font=footnotesize,hypcap=false}
\captionof{table}{\textbf{Effect of expression repair on the same 1,426 rewritten examples.} Scores are gIoU. Each pair holds the mask source fixed.}
\label{tab:rerefer_effectiveness}
\begin{tabular*}{\linewidth}{@{\extracolsep{\fill}}lrrrr@{}}
\toprule
& \multicolumn{2}{c}{Original masks} & \multicolumn{2}{c}{COCONut~\cite{coconut_2024}} \\
\cmidrule(lr){2-3}\cmidrule(l){4-5}
Model & Orig. & Rep. & Orig. & Rep. \\
\midrule
SAMTok~\cite{samtok} 4B & 71.7 & 82.8 & 73.8 & 85.0 \\
Sa2VA~\cite{yuan2025sa2va} 8B & 74.1 & 84.3 & 75.8 & 85.9 \\
HiMTok~\cite{himtok_2025} 8B & 66.6 & 80.5 & 66.3 & 79.9 \\
STAMP~\cite{liu2026STAMP} 2B & 74.4 & 83.9 & 77.4 & 87.2 \\
4B RES Expert & 70.1 & 83.9 & 72.3 & 86.1 \\
\bottomrule
\end{tabular*}
\end{minipage}

\noindent\textbf{DGC metric sensitivity.}
We apply controlled perturbations to 4B Joint SFT outputs to test whether the metrics detect grounding and caption errors (Tab.~\ref{tab:dgc_effectiveness}). Shuffling masks reduces grounded recall by 47.3 points, while GCG AP$_{50}$~\cite{rasheed2024glamm} remains unchanged. Appending false statements lowers caption correctness while leaving grounded recall unchanged, supporting the use of both metrics to assess grounded captions. In a blinded model review of 160 outputs on 40 images, grounded recall correlates with overall annotation quality (Spearman $\rho=0.66$) (see Appendix~\ref{sec:suppl_benchmark_validation}).

\begin{table}[t]
\centering
\footnotesize
\setlength{\tabcolsep}{3.5pt}
\renewcommand{\arraystretch}{1.12}
\caption{\textbf{DGC metric evaluation.}
(a) Score changes in percentage points under controlled perturbations.
(b) Spearman correlation ($\rho$) and mean within-image Kendall correlation ($\tau$) with blinded model reviews. A dash indicates that correctness was not rescored.}
\label{tab:dgc_effectiveness}
\begin{tabular*}{\linewidth}{@{\extracolsep{\fill}}lrrrrr@{\hspace{20pt}}llrr@{}}
\toprule
\multicolumn{6}{c}{\textbf{(a) DGC versus GCG}} &
\multicolumn{4}{c}{\textbf{(b) Agreement with blinded reviews}} \\
\cmidrule(lr){1-6}
\cmidrule(l){7-10}
\multirow{2}{*}{Perturbation} &
\multicolumn{3}{c}{DGC} &
\multicolumn{2}{c}{GCG} &
\multirow{2}{*}{Metric} &
\multirow{2}{*}{Review} &
\multicolumn{2}{c}{Agreement} \\
\cmidrule(lr){2-4}
\cmidrule(lr){5-6}
\cmidrule(l){9-10}
& GR & P & Corr & AP$_{50}$ & gRec
& & & $\rho$ & $\tau$ \\
\cmidrule(lr){1-6}
\cmidrule(l){7-10}
Delete groundings & $-$18.0 & 0.0 & -- & $-$2.2 & $-$7.3 & GR & Overall & 0.66 & 0.89 \\
Shuffle masks & $-$47.3 & $-$43.9 & -- & 0.0 & $-$9.5 & Cov & Coverage & 0.76 & 0.93 \\
Add valid objects & $+$7.6 & $+$5.8 & -- & $-$3.0 & $+$1.0 & P & Grounding & 0.29 & 0.42 \\
Add false statements & 0.0 & 0.0 & $-$18.5 & 0.0 & 0.0 & Corr & Correctness & 0.41 & 0.40 \\
\bottomrule
\end{tabular*}
\end{table}

\begin{figure}[t!]
\centering
\includegraphics[width=\linewidth]{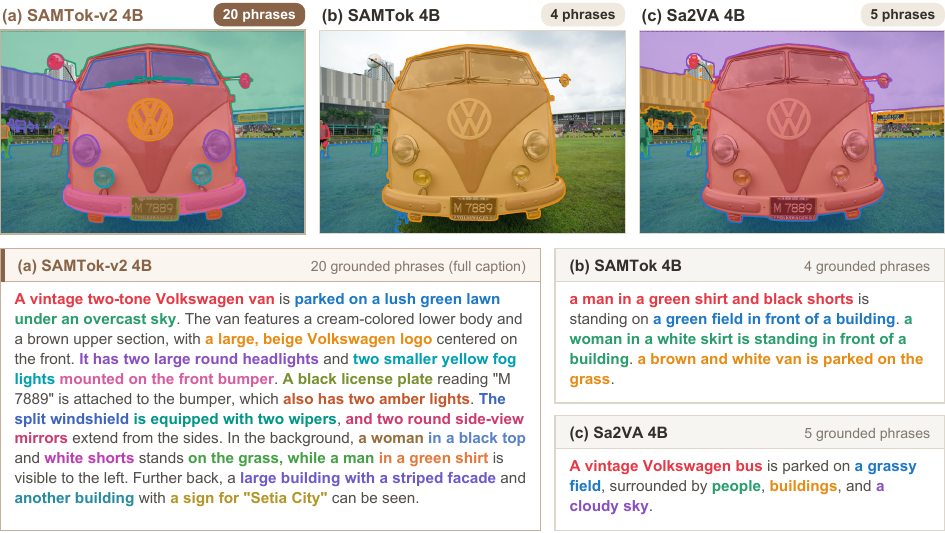}
\vspace{-4pt}
\caption{\textbf{Dense grounded captioning comparison on SA-1B (DGC-Bench).} Top: predicted masks of SAMTok-v2 4B, SAMTok~\cite{samtok} 4B, and Sa2VA~\cite{yuan2025sa2va} 4B on the same image. Bottom: full generated captions, where each phrase shares the color of its predicted mask.}
\label{fig:main_dgc_oneline}
\vspace{-4pt}
\end{figure}

\subsection{Qualitative Results}
\label{sec:exp_qualitative}

Figure~\ref{fig:main_dgc_oneline} illustrates a dense grounded captioning comparison against SAMTok~\cite{samtok} 4B and Sa2VA~\cite{yuan2025sa2va} 4B on DGC-Bench. SAMTok-v2 grounds fine-grained object parts and surrounding elements (such as headlights, fog lights, wipers, mirrors, license plate, background people, and buildings), averaging 12.7 grounded phrases per image across the 300 SA-1B test images versus 4.6 for SAMTok and 5.6 for Sa2VA. Further dense grounded captioning examples, region captioning, MRRS, no-target GRES, Re-Refer repairs, tokenizer reconstructions, and failure cases are provided in Appendix~\ref{sec:supp_visualization}.
\section{Conclusion}
\label{sec:conclusion}

The SAMTok-v2 object tokenizer encodes regions specified by points, boxes, or masks as two object tokens, and the MLLM decodes generated tokens into masks. Mid-training on DenseWorld-v2 expands grounded coverage. Expert distillation improves generalized segmentation and region captioning within one 4B checkpoint while retaining an average VQA score within 0.5 points of the backbone. Re-Refer evaluates referring segmentation with repaired expressions, and our DGC benchmark scores phrase-to-mask grounding and caption correctness separately. The codebase, model weights (0.8B--27B), DenseWorld-v2 dataset, and Re-RES and DGC-Bench benchmarks are available on our project page.

\section*{Contributors}

\noindent\textbf{Model and Infra:} Haobo Yuan, Yueyi Sun, Yujing Wang, Ceyuan Yang, Haodong Duan, Xin Zhang, Ming Zeng, Cheng Chen, Guangcan Mai, Lu Qi, Yunhai Tong, Zhuochen Wang, Bingyue Peng, Ming-Hsuan Yang, Xiangtai Li.

\noindent\textbf{Data and Benchmark:} Tao Zhang, Yikang Zhou, Yuhao Wang, Haochen Wang, Jiacong Wang, Qingyu Shi, Dengxian Gong, Zhengdong Hu, Yuanzheng Wu.

\phantomsection
\addcontentsline{toc}{section}{References}
\bibliographystyle{plainnat}
\bibliography{main}

\clearpage
\beginappendix

\noindent\textbf{Overview.} This appendix is organized as follows:
\begin{itemize}[leftmargin=1.2em, itemsep=2pt, parsep=0pt, topsep=3pt]
  \item \textbf{Section~\ref{sec:suppl_impl}:} Implementation Details.
  \begin{itemize}[leftmargin=1.2em, itemsep=1pt, parsep=0pt, topsep=1pt, label=--]
    \item \textbf{Section~\ref{sec:suppl_tokenizer}:} Object tokenizer training, vocabulary extension, and the interleaved phrase--mask sequence format.
    \item \textbf{Section~\ref{sec:suppl_midtrain}:} Backbones, the Stage~1 mid-training mixture, dense and MoE (ESFT) adaptation, and ablation configurations.
    \item \textbf{Section~\ref{sec:suppl_stage2}:} Stage~2 overview: the Joint SFT recipe, Expert-SFT, and the sources of the four task experts (Figure~\ref{fig:suppl_stage2}).
    \item \textbf{Section~\ref{sec:suppl_experts}:} Stage~2a task experts: the Expert-SFT mixture, the DGC and VQA Experts, and RL training of the RES and REGC Experts.
    \item \textbf{Section~\ref{sec:suppl_mopd}:} Stage~2b MOPD: Cold-start SFT, prompt routing and mixture, rollout, and the route-normalized objective.
  \end{itemize}
  \item \textbf{Section~\ref{sec:auxiliary_models}:} Auxiliary Models and Selection Rationale: roles, release dates, and access modes of all auxiliary models (Table~\ref{tab:auxiliary_models}).
  \begin{itemize}[leftmargin=1.2em, itemsep=1pt, parsep=0pt, topsep=1pt, label=--]
    \item \textbf{Section~\ref{sec:suppl_denseworld_generation}:} DenseWorld-v2 teacher prompting, filtering, recaptioner distillation, and blinded quality audit (Table~\ref{tab:data_quality}).
    \item \textbf{Section~\ref{sec:suppl_engine_prompts}:} Prompts of the data engine stages and of Re-Refer.
  \end{itemize}
  \item \textbf{Section~\ref{sec:suppl_eval}:} Evaluation Details.
  \begin{itemize}[leftmargin=1.2em, itemsep=1pt, parsep=0pt, topsep=1pt, label=--]
    \item \textbf{Section~\ref{sec:suppl_eval_tokenizer}:} Tokenizer reconstruction data, spatial prompts, and metrics (Table~\ref{tab:tokenizer_eval_data}).
    \item \textbf{Section~\ref{sec:suppl_eval_segmentation}:} RES, Re-RES, GRES, and MRRS protocols and metrics (Table~\ref{tab:rerefer_eval_samples}).
    \item \textbf{Section~\ref{sec:suppl_eval_regc}:} Region captioning on DLC-Bench, question-based scoring, and the setting of the reported REGC scores.
    \item \textbf{Section~\ref{sec:suppl_eval_dgc}:} DGC-Bench parsing, reference deduplication, matching, judge prompts, and comparison with GCG.
    \item \textbf{Section~\ref{sec:suppl_eval_vqa}:} The six general VQA benchmarks and the VQA average (Table~\ref{tab:vqa_eval_protocol}).
    \item \textbf{Section~\ref{sec:suppl_eval_baselines}:} Released checkpoints of the compared methods.
  \end{itemize}
  \item \textbf{Section~\ref{sec:suppl_results}:} Additional Experimental Results.
  \begin{itemize}[leftmargin=1.2em, itemsep=1pt, parsep=0pt, topsep=1pt, label=--]
    \item \textbf{Section~\ref{sec:suppl_results_tokenizer}:} Reconstruction by prompt type, dataset, object size, and configuration, and comparison with SAMTok (Tables~\ref{tab:tok_prompt_breakdown}--\ref{tab:tok_config_breakdown}).
    \item \textbf{Section~\ref{sec:suppl_results_midtraining}:} Mid-training data and model scale, evaluation resolution, training trajectories, configurations, and seed stability (Tables~\ref{tab:mid_dgc}--\ref{tab:mid_stability}).
    \item \textbf{Section~\ref{sec:suppl_posttraining}:} Post-training across five model sizes and the MOPD prompt mixture ablation (Tables~\ref{tab:suppl_mopd_scales} and~\ref{tab:suppl_mopd_mixture}).
    \item \textbf{Section~\ref{sec:suppl_benchmark_validation}:} Re-Refer human audit, reference mask audit, DGC metric perturbations, and agreement with blinded review (Table~\ref{tab:rerefer_human}).
  \end{itemize}
  \item \textbf{Section~\ref{sec:related_work}:} Related Work and distinction from SAMTok.
  \item \textbf{Section~\ref{sec:supp_visualization}:} Visualization Results: dense grounded captioning compared with SAMTok and Sa2VA, Re-Refer repairs, region captioning, MRRS, and GRES examples, tokenizer reconstructions, and failure cases (Figures~\ref{fig:supp_dgc_examples}--\ref{fig:supp_failures}).
  \item \textbf{Section~\ref{sec:suppl_limitations}:} Limitations.
\end{itemize}
\vspace{-2pt}
\noindent\rule{\linewidth}{0.4pt}
\clearpage

\section{Implementation Details}
\label{sec:suppl_impl}

\subsection{Object Tokenizer and Sequence Format}
\label{sec:suppl_tokenizer}

\paragraph{Object tokenizer.}
We initialize the object tokenizer from SAM2~\cite{ravi2024sam2} and freeze its image and prompt encoders. We optimize the region transformer, projection MLP, and mask decoder using the objective in Eq.~\eqref{eq:tokenizer_loss}. The default configuration, \texttt{t2d2k2048}, uses two internal region queries and two residual codebooks with 2,048 entries each. The query outputs are concatenated and projected into a single latent vector, which is quantized into two discrete codes.
The commitment loss averages, over the $D$ quantization levels, the mean squared error between the latent vector $\mathbf{z}$ and the stop-gradient of its cumulative quantization up to that level, $\frac{1}{D}\sum_{d=1}^{D}\mathrm{MSE}\big(\mathbf{z},\,\mathrm{sg}(\sum_{j\le d}\mathbf{e}^{(j)}_{c_j})\big)$, where $\mathrm{sg}(\cdot)$ denotes stop-gradient. Gradients reach the encoder through the straight-through estimator. The codebooks receive no gradients. Each codebook is updated with exponential moving averages (decay 0.99) of its assignment counts and of the sums of its assigned residuals, aggregated across GPUs and smoothed with $\epsilon=10^{-5}$. Entries whose moving-average count falls below one are reset to residuals $\mathbf{u}_{d-1}$ randomly selected from the current batch.
We train for six epochs with a learning rate of $8\times10^{-5}$ and a global batch size of 1,024 images, sampling up to eight objects per image. All prompt types are enabled during the first epoch; afterward, each type is independently dropped with probability 0.3 while retaining at least one. When every type is dropped, one type is re-enabled at random, so the realized drop rate of each type is slightly below 0.3.
The reconstruction target remains unchanged across prompt combinations. Following Mask2Former~\cite{cheng2021masked}, we compute the binary cross-entropy and Dice losses on 12,544 points per mask, selected by importance sampling with an oversampling ratio of 3 and an importance sample ratio of 0.75. The binary cross-entropy, Dice, and RVQ commitment losses have weights of 2.0, 0.5, and 0.25, respectively. After training, the tokenizer is frozen, and object codes are precomputed offline for MLLM training.

\paragraph{Vocabulary and sequence format.}
We extend the MLLM vocabulary with 4,096 object tokens and two delimiters, \texttt{<|mt\_start|>} and \texttt{<|mt\_end|>}. Each residual quantization level has its own group of 2,048 tokens.
We initialize the newly added input embedding and output rows to match the norm of the original rows. Their parameter update settings follow the training configurations described below.
Each grounded phrase is wrapped in \texttt{<p>} and \texttt{</p>} and followed by one \texttt{<|mt\_start|>}\,$c_1\,c_2$\,\texttt{<|mt\_end|>} group per associated object. A phrase referring to multiple objects is followed by multiple consecutive groups. The two-token representation counts the object codes only; each serialized object group additionally includes two delimiters.

\subsection{Stage 1: Mid-training}
\label{sec:suppl_midtrain}

\paragraph{Backbones.}
The 0.8B, 2B, 4B, and 9B models are built on Qwen3.5~\cite{qwen35_2026}, and the 27B model is built on Qwen3.8~\cite{qwen38_2026}. The 35B-A3B model is built on the Qwen3.5~\cite{qwen35_2026} mixture-of-experts model, which has about 3B active parameters.
For each model size, we use the most recent model of that size available at the time of our experiments.
The 9B, 27B, and 35B-A3B backbones share a 27-layer vision encoder with hidden dimension 1,152. The 0.8B, 2B, and 4B backbones use vision encoders with 12, 24, and 24 layers and hidden dimensions of 768, 1,024, and 1,024, respectively.
All sizes use the same frozen object tokenizer, vocabulary extension, and sequence format (Appendix~\ref{sec:suppl_tokenizer}), and the same-size backbone serves as the VQA Expert (Appendix~\ref{sec:suppl_experts}).

\paragraph{Training mixture.}
The default training mixture contains approximately 11.2M SA-1B DGCs, 106K COCO DGCs, and 969K general VQA samples from Honey-Data-1M~\cite{honeydata_2026}. Each source is used once without oversampling. SA-1B captions are rendered in the interleaved grounded format. For general VQA data, reasoning blocks are removed while the final textual answers are retained. To reduce padding and improve training throughput, we pack samples into sequences of 5,120 tokens.

\paragraph{Dense model adaptation.}
Dense models fine-tune the language backbone while freezing the vision encoder and multimodal projector. The object tokenizer remains frozen, and annotated regions are encoded offline. All dense configurations update only the newly added input embedding and output rows while freezing the original vocabulary rows.
We use AdamW with a cosine learning rate schedule and 500 warmup steps. Dense models use a global batch size of 256 packed sequences and train for approximately 23K steps, corresponding to one pass over the mixture and approximately 30B packed token positions. The default learning rate is $1\times10^{-5}$; the learning rate comparison additionally evaluates $5\times10^{-5}$.

\begin{table*}[t]
\centering
\footnotesize
\setlength{\tabcolsep}{5pt}
\renewcommand{\arraystretch}{1.12}
\caption{\textbf{Auxiliary models, release dates, and usage.} Top and bottom groups list open-weight and proprietary models, respectively. The release date for the distilled recaptioner refers to its Qwen3-VL-4B-Instruct base checkpoint.}
\label{tab:auxiliary_models}
\begin{tabularx}{\linewidth}{@{}llXll@{}}
\toprule
Component & Model & Role & Release date & Access / use \\
\midrule
DenseWorld-v2 (Stage 1) & RAM++~\cite{ramplus_2023} & Candidate category tagging & 2023-10-30 & Open weights \\
DenseWorld-v2 (Stage 1) & Qwen3-VL~\cite{qwen3_vl_2025} & Multi-view noun extraction and tag filtering & 2025-10-15 & Open weights \\
DenseWorld-v2 (Stage 2) & SAM3~\cite{sam3_2026} & Open-vocabulary instance segmentation & 2025-11-19 & Open weights \\
DenseWorld-v2 (Stage 3) & GAR-1B~\cite{gar_2026} & Mask-conditioned object captioning & 2025-10-21 & Open weights \\
DenseWorld-v2 (Stage 5) & Qwen3-VL-4B-Instruct~\cite{qwen3_vl_2025} & Distilled full-corpus recaptioner & 2025-10-15 & Fine-tuned weights \\
Re-Refer analysis & SAM2.1 Hiera-Large~\cite{ravi2024sam2} & Prompt-based alternative mask generation & 2024-09-29 & Open weights \\
DGC-Bench evaluation & Mistral Medium 3.5~\cite{mistralmedium35_2026} & Phrase matching, coverage, and correctness & 2026-04-29 & Hosted API \\
REGC evaluation & Llama-3.1-8B-Instruct~\cite{llama3_2024} & Question-based region caption scoring & 2024-07-23 & Hosted API \\
\midrule
DenseWorld-v2 (Stage 4) & Gemini 3.1 Pro~\cite{gemini31pro_2026} & Grounded caption teacher & 2026-02-19 & Gateway API \\
DenseWorld-v2 and benchmark audits & Claude Opus 5.5~\cite{opus55_2026} & Blinded annotation and benchmark audits & 2026-09-22 & Gateway API \\
Re-Refer construction & Gemini 3.5 Flash~\cite{gemini35_2026} & Expression screening and verification & 2026-05-19 & Gateway API \\
Re-Refer construction & GPT-5.2~\cite{gpt52_2025} & Minimal expression rewriting & 2025-12-11 & Gateway API \\
Re-Refer construction & Gemini 3.1 Pro~\cite{gemini31pro_2026} & Cross-model repair verification & 2026-02-19 & Gateway API \\
VQA evaluation & GPT-4o-mini~\cite{gpt4omini_2024} & Multiple-choice answer matching & 2024-07-18 & Hosted API \\
\bottomrule
\end{tabularx}
\end{table*}

\paragraph{MoE adaptation.}
The 35B-A3B model uses expert-specialized fine-tuning (ESFT)~\cite{wang2024esft}. We update selected routed experts, shared experts, attention and gated-delta modules, and newly added vocabulary rows. The routers and unselected routed experts remain frozen. This configuration uses a learning rate of $5\times10^{-5}$ and a global batch size of 512 packed sequences for approximately 11K steps, with a packed token budget comparable to that of the dense runs.

\paragraph{Ablation configurations.}
For the data scale comparison, we subsample all sources proportionally to preserve the training mixture. The 5\%, 20\%, and 40\% configurations use approximately 1.1K, 4.6K, and 9.1K optimization steps, with 50, 100, and 200 warmup steps, respectively.
Each configuration runs one pass over its subset with its own cosine schedule, without early stopping.
For the increased VQA configuration, we double the VQA sampling count to approximately 1.9M while retaining the DGC sources. This raises the VQA proportion from approximately 8\% to 15\%. We increase the training budget to approximately 25K steps to maintain one pass over the expanded mixture.

\subsection{Stage 2: Overview}
\label{sec:suppl_stage2}

\begin{figure*}[t]
\centering
\resizebox{\linewidth}{!}{%
\begin{tikzpicture}[
  font=\footnotesize,
  >={Stealth[length=4pt]},
  box/.style={draw=apxrule, line width=0.5pt, rounded corners=2pt, fill=white, align=center, inner sep=3pt, minimum height=8.5mm, text width=27mm},
  stage/.style={box, fill=apxfill},
  final/.style={box, draw=apxblue, fill=apxbluefill},
  sec/.style={font=\scriptsize\color{apxmuted}},
  flow/.style={->, draw=apxink, line width=0.5pt},
  sup/.style={->, draw=apxblue, line width=0.5pt, dashed},
]
\node[stage] (s1) {Stage~1 checkpoint\\[-1pt]{\scriptsize\color{apxmuted}App.~\ref{sec:suppl_midtrain}}};
\node[box, right=7mm of s1, yshift=11mm] (jsft) {Joint SFT\\[-1pt]{\scriptsize\color{apxmuted}App.~\ref{sec:suppl_stage2}}};
\node[box, right=7mm of jsft] (cs) {Cold-start SFT\\[-1pt]{\scriptsize 80K expert responses}};
\node[box, right=7mm of cs] (mopd) {MOPD\\[-1pt]{\scriptsize 100K prompts}};
\node[final, right=7mm of mopd] (final) {\textbf{SAMTok-v2}};
\node[box, right=7mm of s1, yshift=-11mm] (esft) {Expert-SFT\\[-1pt]{\scriptsize\color{apxmuted}App.~\ref{sec:suppl_experts}}};
\node[box, right=7mm of esft, yshift=5.5mm, text width=24mm, minimum height=7mm] (res) {RES Expert\\[-1pt]{\scriptsize Dr.~GRPO}};
\node[box, below=1.5mm of res, text width=24mm, minimum height=7mm] (regc) {REGC Expert\\[-1pt]{\scriptsize CycleGRPO}};
\node[box, below=1.5mm of regc, text width=24mm, minimum height=7mm] (dgc) {DGC Expert\\[-1pt]{\scriptsize Stage~1 checkpoint}};
\node[box, below=1.5mm of dgc, text width=24mm, minimum height=7mm] (vqa) {VQA Expert\\[-1pt]{\scriptsize same-size base model}};
\node[draw=apxrule, dashed, rounded corners=3pt, inner sep=3pt, fit=(res)(regc)(dgc)(vqa)] (experts) {};
\node[sec, below=0pt of experts.south, anchor=north] {Stage~2a: task experts (App.~\ref{sec:suppl_experts})};
\node[sec, above=0pt of $(cs.north)!0.5!(mopd.north)$, anchor=south] {Stage~2b: App.~\ref{sec:suppl_mopd}};
\draw[flow] (s1.east) -- ++(4mm,0) |- (jsft.west);
\draw[flow] (s1.east) -- ++(4mm,0) |- (esft.west);
\draw[flow] (jsft) -- (cs);
\draw[flow] (cs) -- (mopd);
\draw[flow] (mopd) -- (final);
\draw[flow] (esft.east) -- ++(3mm,0) |- (res.west);
\draw[sup] (experts.north) -- node[right, sec] {responses} (experts.north |- cs.south);
\draw[sup] (experts.east) -| node[pos=0.75, right, sec] {token-level scores} (mopd.south);
\end{tikzpicture}%
}
\caption{\textbf{Stage~2 training pipeline.} Gray labels give the appendix section that details each step.}
\label{fig:suppl_stage2}
\end{figure*}
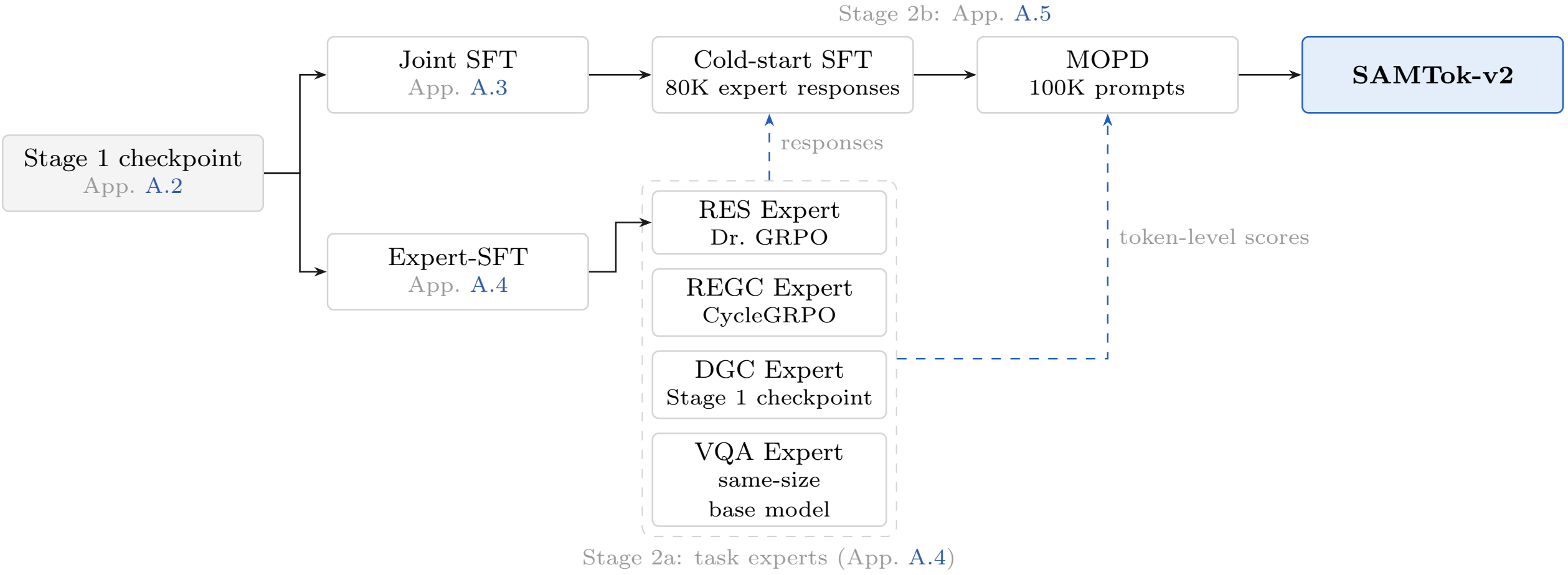

Figure~\ref{fig:suppl_stage2} summarizes Stage~2 and points to the section that details each step. Joint SFT trains a single model on the full task mixture from the Stage~1 checkpoint at each of the five dense model sizes.
It trains for one epoch on approximately 3.4M examples drawn from the same task sources as the Expert-SFT mixture, with the same dense training configuration (Appendix~\ref{sec:suppl_experts}). Its segmentation results follow the Joint SFT protocol in Table~\ref{tab:seg_eval_prompts}. It initializes the student and is the Joint SFT baseline in Section~\ref{sec:results}. Expert-SFT is a separate task-focused run from the same Stage~1 checkpoint that initializes the reinforcement learning of the RES Expert (Appendix~\ref{sec:suppl_experts}).
The Stage~1 checkpoint serves directly as the DGC Expert, and the same-size base model serves as the VQA Expert.
Stage~2b integrates the four experts into the student. Cold-start SFT fine-tunes the Joint SFT checkpoint on approximately 80K expert-generated responses, and MOPD then distills all four experts on the student's own rollouts over approximately 100K prompts (Appendix~\ref{sec:suppl_mopd}). The object tokenizer and the object token vocabulary remain fixed throughout Stage~2.

\subsection{Stage 2a: Task Experts}
\label{sec:suppl_experts}

We construct four task experts: the RES Expert for RES, GRES, and MRRS; the REGC Expert for region captioning; the DGC Expert for dense grounded captioning; and the VQA Expert for general visual question answering. Their construction follows Section~\ref{sec:train_expert}.
The DGC Expert is the Stage~1 checkpoint without further training. The VQA Expert is the same-size base model of the backbone, Qwen3.5~\cite{qwen35_2026} or Qwen3.8~\cite{qwen38_2026}, with an aligned vocabulary. The RES and REGC Experts are trained as described below. All experts use the shared frozen object tokenizer and token vocabulary.

\paragraph{Expert-SFT.}
The Expert-SFT mixture contains approximately 262K RES examples sampled twice, 207K GRES examples sampled four times, 1M MRRS examples, 150K region captioning examples, 411K crop-based region captioning examples, 200K general VQA examples, 106K COCO DGCs, and 200K SA-1B DGCs. The resulting mixture contains approximately 3.4M training examples after sampling.
We set the sampling count of each source by weighing the scale of each task against the size of each dataset. We repeat data only for the smaller RES and GRES sources and otherwise avoid repetition, which preserves data diversity while keeping the tasks balanced.
Dense configurations use LoRA with rank 256 and alpha 512 on the language model's linear layers, together with updates to the newly added vocabulary rows. The vision encoder, multimodal projector, original vocabulary rows, and object tokenizer remain frozen. We train in BF16 with a learning rate of $2\times10^{-5}$, a warmup ratio of 0.05, a global batch size of 64, and samples packed into sequences of approximately 8K tokens.
The 35B-A3B configuration applies LoRA to attention, gated-delta, and shared-expert modules while freezing routed experts and routers. We do not apply reinforcement learning or MOPD to the 35B-A3B model because we have not found an efficient MoE training recipe for these stages.

\paragraph{Evaluation image exclusion.}
All training mixtures exclude the images of our evaluation benchmarks (Section~\ref{sec:train_mid}). The referring-expression and MRRS data drop the 6,549 validation and test images of RefCOCO~\cite{yu2016refexp}, RefCOCO+~\cite{yu2016refexp}, and RefCOCOg~\cite{mao2016refcocog}; this filter also removes every MRRS evaluation image, which the released SegLLM~\cite{segllm_2024} training conversations otherwise contain, so models trained on those conversations as released see the MRRS evaluation images during training. The SA-1B and COCO DGC corpora drop the GranD-f~\cite{rasheed2024glamm} validation and test images, from which DGC-Bench draws its images.

\paragraph{RES Expert.}
Each batch contains 32 prompts: eight RES prompts, six positive-target GRES prompts, six no-target GRES prompts, and twelve MRRS prompts. We sample eight responses per prompt with temperature 1.0, using prompt and response limits of approximately 1K and 256 tokens, respectively.
We initialize the RES Expert from the Expert-SFT checkpoint. Let $u$ denote the IoU between the decoded mask and the reference mask. For RES prompts the task reward is $0.5\cdot\mathbb{1}[u\ge 0.5]+0.5\,u$, which adds a threshold term to the IoU. For positive-target GRES prompts, $u$ is computed between the union of all predicted masks and the union of all reference masks. For MRRS prompts, the RES reward is applied to the final round's mask. Responses that do not decode to exactly one object token group receive a penalty of 0.2, subtracted from the task reward.
For no-target GRES prompts, the reward is 1 when the response is the expected rejection sentence and decodes to no mask, and 0 otherwise. This branch admits no partial credit and no format penalty.
Following Dr.~GRPO~\cite{liu2025understanding}, we compute group-relative advantages without dividing by the within-group reward standard deviation. We update the language model while freezing the vision encoder, multimodal projector, and object tokenizer. The learning rate is $1\times10^{-6}$, weight decay is zero, the gradient clipping threshold is 1.0, and the KL coefficient is 0.005. We use lower and upper clipping parameters of 0.2 and 0.28, respectively, with one policy optimization epoch per rollout batch. We train for 96 rollout steps.

\paragraph{REGC Expert.}
We optimize the REGC Expert with CycleGRPO~\cite{zhang2026actor} using region examples from the COCO-DGC and DAM crop training data. We retain the full-image and crop-specific object codes provided by each example and use the corresponding full-image and zoom-in inputs.
For all dense models, we use six outer caption samples and eight inner localization samples per caption, a global batch size of 128, and a learning rate of $1\times10^{-6}$. The object tokenizer remains frozen throughout training.

\subsection{Stage 2b: Multi-Teacher On-Policy Distillation}
\label{sec:suppl_mopd}

\paragraph{Cold-start SFT.}
Cold-start SFT fine-tunes the Joint SFT checkpoint on approximately 80K expert-generated responses, approximately 20K from each expert.
Cold-start SFT uses LoRA with rank 128 and alpha 256, a learning rate of $1\times10^{-5}$, a cosine schedule with a warmup ratio of 0.05, a global batch size of 64, and a maximum sequence length of approximately 12K tokens. Training lasts one epoch without sequence packing. Only the final assistant response and its end-of-sequence token contribute to the loss. We merge the LoRA updates into the model before MOPD.

\paragraph{Training prompts and expert routing.}
MOPD~\cite{mopd_2026} uses approximately 100K prompts: 15K RES, 24K GRES, 30K MRRS, 16K region captioning, 6K general VQA, and 9K DGC prompts. RES, GRES, and MRRS share the RES Expert, while the other tasks use their corresponding experts.
Because each expert route is normalized by its own token count (see below), the DGC and VQA routes keep full weight with few prompts. We therefore assign more prompts to MRRS and region captioning. At 4B, this region-focused mixture improves REGC by 2.9 points over a mixture with roughly equal prompt counts per task while maintaining VQA and DGC (Table~\ref{tab:suppl_mopd_mixture}).

\paragraph{Rollout and optimization.}
We train for one epoch with a global batch size of 128 and sample one student response per prompt at temperature 1.0 and top-$p$ 1.0. Prompt and response lengths are limited to approximately 4K and 1K tokens, respectively. The learning rate is $1\times10^{-6}$, weight decay is 0.01, and the gradient clipping threshold is 1.0. The vision encoder and multimodal projector remain frozen, and all teacher parameters are fixed.

\paragraph{Expert-balanced objective.}
For a prompt $x$ routed to expert $E_d$, the student $\pi_\theta$ samples a response $y$, and the selected expert scores every token of this continuation. The token-level advantage is $A_t=\mathrm{sg}\big(\log\pi_{E_d}(y_t\mid x,y_{<t})-\log\pi_\theta(y_t\mid x,y_{<t})\big)$, the stop-gradient of the single-sample estimate of the reverse KL divergence at step $t$, taken with the opposite sign. We use no additional task reward, so object tokens and text tokens follow the same update.
We optimize $A_t$ with the clipped policy gradient surrogate of PPO~\cite{schulman2017ppo}. With the importance ratio $\rho_t=\pi_\theta(y_t\mid x,y_{<t})/\pi_{\theta_{\mathrm{old}}}(y_t\mid x,y_{<t})$ and a clipping range of $0.2$, the per-token objective is $\min\big(\rho_t A_t,\ \mathrm{clip}(\rho_t,1-0.2,1+0.2)A_t\big)$. This descends the reverse KL divergence from the student to the selected expert along the student's own trajectories.
Let $\mathcal{B}_d$ denote the sampled responses routed to expert $E_d$ in a batch, and let $N_d$ denote their total number of supervised response tokens. The loss is
\begin{equation}
\mathcal{L}_{\mathrm{MOPD}}=-\frac{1}{4}\sum_{d=1}^{4}\frac{1}{N_d}\sum_{(x,y)\in\mathcal{B}_d}\sum_{t=1}^{|y|}\min\big(\rho_t A_t,\ \mathrm{clip}(\rho_t,1-0.2,1+0.2)A_t\big).
\end{equation}
A single token average over the batch would weight each route by its number of response tokens. Segmentation responses consist of a few object token groups, whereas region captions, DGCs, and VQA answers are much longer textual responses, so the RES Expert route would receive a small share of the gradient. Normalizing within each route and averaging the four routes gives each expert the same weight regardless of its prompt count or response length. For the same reason, the prompt mixture can assign few prompts to the DGC and VQA routes without weakening their supervision.

\section{Auxiliary Models and Selection Rationale}
\label{sec:auxiliary_models}

Table~\ref{tab:auxiliary_models} summarizes the open-weight and proprietary auxiliary models used across the DenseWorld-v2 data engine, the construction and validation of Re-Refer, and evaluation, together with their roles, release dates, and access modes.
The table covers only models that produce annotations, verify them, or score predictions. Components of SAMTok-v2 itself are excluded: the Qwen3.5~\cite{qwen35_2026} and Qwen3.8~\cite{qwen38_2026} backbones, whose same-size base models also serve as VQA Experts (Section~\ref{sec:train_expert}), and SAM2~\cite{ravi2024sam2}, from which the object tokenizer is initialized (Appendix~\ref{sec:suppl_tokenizer}).

\paragraph{Selection principles.}
Our goal is to let both the data engine and benchmark construction scale with automated models rather than with manual annotation, reserving human effort for small-scale audits. Three principles guide the choice of auxiliary models.
First, every stage applied to the full 11.2M-image corpus uses open-weight models that can be run at scale on our own GPUs, and proprietary models are confined to bounded subsets: approximately 176K teacher images in Stage~4 (about 1.6\% of SA-1B~\cite{kirillov2023segment}), the 26,488 validation expressions screened by Re-Refer, and audits of at most a few hundred samples.
Second, a model that generates content is not used to accept or score it. LLM evaluators tend to favor their own generations~\cite{zheng2023judging,panickssery2024llm} and, more generally, text that is familiar to them~\cite{wataoka2024self}, and iterative self-refinement can amplify this bias~\cite{xu2024pride}. We therefore separate generation from verification: Claude Opus 5.5~\cite{opus55_2026} audits the outputs of the Gemini teacher and the Qwen recaptioner, Gemini verifiers accept or reject rewrites produced by GPT-5.2~\cite{gpt52_2025}, and DGC-Bench is judged by Mistral Medium 3.5~\cite{mistralmedium35_2026}, which belongs to none of the model families used in data generation or as SAMTok-v2 backbones.
Third, for established benchmarks we retain the evaluators prescribed by their official protocols, so that our scores remain comparable with published results.

\paragraph{Data engine: open-weight stages.}
DenseWorld-v2 assigns category discovery (what is in the image), spatial localization (where each object is), and region description (what each object looks like) to separate specialized open-weight models, each applied to the full corpus (Section~\ref{sec:data}). We use the street scene in Figure~\ref{fig:data_engine_pipeline} as a running example.
Stage~1 produces a list of object categories for each image. RAM++~\cite{ramplus_2023} first proposes image-level tags from the full image. In the example, its candidates include object categories (\textit{police car}, \textit{officer}, \textit{cyclist}, \textit{bicycle}, and \textit{pedestrian}) together with actions (\textit{standing}, \textit{walking}), attributes (\textit{white}, \textit{yellow}), and scene descriptors (\textit{outdoor}). A global tagger also tends to miss small or peripheral instances in cluttered scenes. Qwen3-VL~\cite{qwen3_vl_2025} addresses both issues. It captions five views (the full image and four $1.5\times$-upscaled corner crops) and extracts up to 20 foreground object nouns per view, recovering objects that appear small in the full image. It also filters the RAM++~\cite{ramplus_2023} candidates, discarding abstract concepts, attributes, and actions; in the example, only the five object categories remain. The filtered tags and the extracted nouns are merged into one category list, which serves as the set of text prompts for Stage~2.
Stage~2 localizes every instance of each category, with the goal of obtaining dense masks. SAM3~\cite{sam3_2026} is prompted with each merged tag independently and returns all matching instances with bounding boxes, binary masks, and confidence scores, so a single tag such as \textit{pedestrian} can yield many instances. Combining Stage~1 with Stage~2 keeps this density meaningful: prompting with filtered object categories, rather than generating class-agnostic masks for every region, ties each mask to a named object and avoids the many semantically uninformative masks (e.g., fragments of background or texture) that category-free segmentation produces. We retain detections with confidence of at least 0.5 and apply box-based NMS at IoU $>0.8$, merging the tags of suppressed boxes into the retained instance; for example, a person detected under both \textit{cyclist} and \textit{person} receives one object ID carrying both tags. In the example, this stage yields instances including the police car (ID~1), the officer (ID~2), the cyclist (ID~10), the bicycle (ID~29), and a pedestrian (ID~0).
Stage~3 attaches a description to each instance. We use GAR-1B~\cite{gar_2026}, a region-level MLLM with strong localized captioning performance: it outperforms the larger DAM-3B~\cite{dam_2025} by 4.5 points on DLC-Bench~\cite{dam_2025}. Given the image and an instance mask, it combines global image context with RoI-aligned region features and produces a structured record of category, appearance, material, and state. In the example, the record for the police car (ID~1) begins with ``A white Hyundai hatchback with a rear spoiler and a blue light bar.''
Each object is thus represented entirely as text: an object ID, its merged category tags, a bounding box, and a local caption. This representation allows a language model without mask-input capability to identify the object that each ID refers to, which Stage~4 relies on.

\paragraph{Data engine: teacher and recaptioner.}
Stage~4 writes one coherent scene caption over many objects while linking each referring phrase to one or more object IDs, distinguishing individual instances from groups and whole objects from their parts. Because this joint task requires reasoning over the image and up to 50 object records at once, we use a frontier proprietary model, Gemini 3.1 Pro~\cite{gemini31pro_2026},\footnote{All Gemini 3.1 Pro requests in this work are served by the gateway deployment \texttt{gemini-3-pro-preview-new}.} as the teacher on a bounded supervision subset. Its model card reports 80.5\% on the multimodal reasoning benchmark MMMU-Pro~\cite{yue2025mmmupro}, and the Gemini API natively represents bounding boxes as $[y_{\min}, x_{\min}, y_{\max}, x_{\max}]$ coordinates normalized to 0--1000~\cite{gemini_spatial}, the format we use for the boxes in each object record.
For each image, the teacher receives the image (resized so that its longest side is 1,280 pixels) and up to 50 object records, each specifying an object ID, merged category tags, a bounding box, and the GAR-1B~\cite{gar_2026} local caption. The system prompt is:
\begin{promptbox}{Stage 4 teacher system prompt (Gemini 3.1 Pro)}
You are an expert image annotator. You will be given an image and a list of detected objects (each with an object_id, category, bounding box, and a region-level caption). Your task:

1. Write a natural, detailed whole-image caption of 5-7 sentences that describes the scene thoroughly. Name as many of the detected objects as possible by referring to them explicitly in the text, with their spatial relationships, materials, colors, and functional roles. Do not summarize at a high level - prefer enumerating concrete objects over abstract description.

2. For each noun phrase in your caption that refers to one or more detected objects, produce an association entry mapping the phrase to the corresponding object_id(s).

Return strict JSON only, with this schema:
```json
{
  "caption": "Your whole-image caption here.",
  "associations": [
    {"phrase": "the red car on the left", "obj_ids": [3]},
    {"phrase": "two tall buildings", "obj_ids": [0, 7]},
    {"phrase": "a wooden house", "obj_ids": [1]},
    {"phrase": "a slanted tiled roof", "obj_ids": [43]},
    {"phrase": "exposed rafters", "obj_ids": [19]}
  ]
}
```

Rules:
- Only reference objects that are visible in the image.
- Each association phrase must be a substring of the caption.
- obj_ids must come from the provided object list.
- Phrases not matching any detected object (e.g. sky, background) should NOT appear in associations.
- Each association phrase must refer to objects at a single granularity - one whole object, or several peer objects of the same kind, but never a whole object bundled together with its parts. A compound phrase that names a container together with its parts (e.g. "a house with a slanted roof and exposed rafters") must be split into separate shorter association entries - one for the container, one for each distinct part - each using its own substring of the caption.
- Return JSON only, no markdown fences.
\end{promptbox}
The prompt targets three goals. For image-supported descriptions, the teacher may reference only objects visible in the image and link phrases only to IDs from the provided list, and phrases without a matching object (e.g., sky or background) are excluded from the associations. For broad coverage of the listed objects, the caption must name as many detected objects as possible and enumerate concrete objects rather than summarize the scene at a high level. For separate associations for whole objects and their parts, each phrase must refer to a single granularity, so a compound phrase such as ``a house with a slanted roof and exposed rafters'' is split into one association for the house and one for each part. Requiring every phrase to be a verbatim substring of the caption makes each association directly convertible into an interleaved phrase--mask sequence. In the example of Figure~\ref{fig:data_engine_pipeline}, the teacher links ``A white Hyundai police car'' to ID~1, ``a cyclist'' to ID~10, and ``his bicycle'' to ID~29.
Of approximately 176K teacher outputs, we retain 169K after discarding empty responses and requiring a caption length of 200--2,000 characters, at least five objects, and at least three grounded associations.
Stage~5 distills the teacher into Qwen3-VL-4B-Instruct~\cite{qwen3_vl_2025}, fine-tuned with rank-16 LoRA for 12 epochs on 168K samples. The remaining 1K images are held out for evaluation and are disjoint from the 300 SA-1B images of DGC-Bench. The distilled recaptioner annotates all 11.2M images and produces nonempty grounded captions for 99.94\% of them, so no proprietary model is queried at corpus scale. Its release date in Table~\ref{tab:auxiliary_models} refers to the base checkpoint.
Distillation keeps the proprietary cost bounded. Each teacher request contains roughly 5K input tokens (the image, the system prompt, and up to 50 object records) and roughly 1K output tokens, including about 0.5K thinking tokens. At the public list prices of USD~2 and USD~12 per million input and output tokens~\cite{gemini_pricing}, the 176K teacher requests cost roughly USD~4K, whereas annotating all 11.2M images with the teacher would cost roughly USD~0.24M, about 64 times more.

\paragraph{Blinded audits.}
We use Claude Opus 5.5~\cite{opus55_2026} as the auditor for two reasons. First, it is fully independent of data construction: it comes from a different developer than every model that generates or verifies our annotations (the Gemini teacher and verifiers, the GPT rewriter, and the Qwen recaptioner), so it has no self-preference toward any of their outputs. Second, it is recent: released in September 2026, it is among the latest frontier multimodal models and postdates every model used in data construction.
Its role is restricted to validation. It does not generate training data, construct benchmarks, or produce any reported benchmark score.
With model identities hidden, it reviews 199 held-out images stratified by object count and rates the grounding precision of single-object and multi-object phrases together with the phrase-level hallucination rate, comparing the teacher and the recaptioner on identical inputs (Table~\ref{tab:data_quality} and Appendix~\ref{sec:suppl_denseworld_generation}).
The same model provides a second blinded review for both benchmarks. For Re-Refer, it labels the 300 samples of the human audit and reproduces the human findings that rewriting reduces errors among flagged expressions and that rejected expressions are erroneous more often than retained ones (Table~\ref{tab:rerefer_human}). For DGC-Bench, it reviews 160 outputs from four models on 40 images, and these reviews serve only to test whether the DGC metrics agree with judged annotation quality (Table~\ref{tab:dgc_effectiveness}(b) and Appendix~\ref{sec:suppl_benchmark_validation}).
The human audits in Appendix~\ref{sec:suppl_benchmark_validation}, namely the 300-sample Re-Refer audit and the 150-mask reference mask review, are conducted by a fully independent human annotator who did not take part in constructing either benchmark.

\paragraph{Re-Refer construction.}
Re-Refer screens all 26,488 expressions in the validation splits of RefCOCO~\cite{yu2016refexp}, RefCOCO+~\cite{yu2016refexp}, and RefCOCOg~\cite{mao2016refcocog} with Gemini 3.5 Flash~\cite{gemini35_2026} (\texttt{gemini-3.5-flash}). For each expression, the screener receives the original image and a rendering with the target mask highlighted. It checks whether the expression identifies the masked object, whether it also fits another object, and whether the mask covers the referred extent, while accepting attributes that describe the whole instance and visible-only masks for occluded targets. It flags 13.5\% of the expressions (3,564) as incorrect or ambiguous.
GPT-5.2~\cite{gpt52_2025} (\texttt{gpt-5.2-2025-12-11}) minimally rewrites each flagged expression, changing as few words as possible. A rewrite is accepted only when both Gemini 3.5 Flash~\cite{gemini35_2026} and a second verifier, Gemini 3.1 Pro~\cite{gemini31pro_2026}, judge it correct; otherwise the expression is rejected. Because the rewriter comes from a different model family than both verifiers, no model approves its own edits. This step accepts 1,689 rewrites and rejects 1,875 expressions (Table~\ref{tab:rerefer_eval_samples}).
Re-RES then replaces the original reference masks with COCONut~\cite{coconut_2024} masks and excludes 2,911 retained expressions without a matching mask, leaving 21,702 expressions that include 1,426 accepted rewrites.
SAM2.1 Hiera-Large~\cite{ravi2024sam2} is used only in the reference mask audit and does not affect the benchmark. It generates alternative masks from interior points and tight bounding boxes derived from the original masks, without access to the referring expression. These masks provide a third source for comparison with the original and COCONut~\cite{coconut_2024} masks and identify samples whose original boundaries are uncertain (IoU $<0.8$ with the alternative mask; Appendix~\ref{sec:suppl_benchmark_validation}).

\paragraph{DGC-Bench evaluation.}
DGC-Bench references come from our data engine, which relies on Gemini and Qwen models, and SAMTok-v2 builds on Qwen backbones. To avoid favoring outputs that resemble either family, DGC-Bench uses Mistral Medium 3.5~\cite{mistralmedium35_2026} as an independent text judge (Section~\ref{sec:benchmarks}).
The judge sees text only. Mask IoUs are computed directly from predicted and reference masks, and the judge decides only textual questions in three places. For phrase matching, it handles phrase pairs that fail a lexical check and decides whether the two phrases can refer to the same object, accepting synonyms and hypernym--hyponym pairs while rejecting sibling categories and part--whole pairs; decisions are cached by phrase pair and shared across models. For caption coverage, it receives the generated caption and the indexed reference phrases and returns the phrases whose content the caption mentions. For caption correctness, it decomposes the generated caption into atomic claims and counts those supported by the reference caption and the image's object categories (Appendix~\ref{sec:suppl_eval_dgc}).

\paragraph{Established benchmark evaluators.}
For region captioning, we use the default evaluation configuration of DLC-Bench~\cite{dam_2025}. The evaluator, Llama-3.1-8B-Instruct~\cite{llama3_2024}, receives only the generated description, a benchmark question, and its answer choices, and selects one answer at temperature zero. Each selected choice receives the weight defined by DLC-Bench~\cite{dam_2025}, and positive and negative questions are averaged separately (Appendix~\ref{sec:suppl_eval_regc}).
For the six VQA benchmarks, we use the default answer-matching configuration of VLMEvalKit~\cite{duan2024vlmevalkit}. Multiple-choice and yes/no answers are first extracted by exact matching of option letters, option text, or yes/no responses, and GPT-4o-mini~\cite{gpt4omini_2024}, the toolkit's default judge for these question types, is called only for answers that this deterministic step cannot resolve. Free-form answers retain each benchmark's native scoring, such as ANLS for DocVQA~\cite{mathew2021docvqa} (Appendix~\ref{sec:suppl_eval_vqa}).

\subsection{DenseWorld-v2 Caption Generation and Quality Audit}
\label{sec:suppl_denseworld_generation}

\begin{table}[t]
\centering
\footnotesize
\setlength{\tabcolsep}{2.5pt}
\renewcommand{\arraystretch}{1.12}
\caption{\textbf{Teacher and recaptioner quality on held-out SA-1B images.} Phrases per caption and object coverage (Cov.) are evaluated on 1K held-out images; grounding precision (Single-object, Multi-object, and Overall) and phrase-level hallucination (Halluc.) are audited by Claude Opus 5.5 on 199 stratified images.}
\label{tab:data_quality}
\begin{tabular*}{\linewidth}{@{\extracolsep{\fill}}lrrrrrr@{}}
\toprule
\multirow{2}{*}{Model} &
\multirow{2}{*}{Phrases} &
\multirow{2}{*}{Cov.} &
\multicolumn{3}{c}{Grounding precision} &
\multirow{2}{*}{Halluc.} \\
\cmidrule(lr){4-6}
& & & Single & Multi & Overall & \\
\midrule
Teacher~\cite{gemini31pro_2026} & 12.7 & 62.7 & 94.4 & 91.0 & 93.5 & 1.1 \\
Recaptioner (4B) & 12.3 & 62.6 & 95.2 & 90.2 & 93.9 & 2.4 \\
\bottomrule
\end{tabular*}
\end{table}

In Stage~4, Gemini 3.1 Pro~\cite{gemini31pro_2026} receives the image and up to 50 object records (each specifying an object ID, merged category tags, a bounding box, and a GAR-1B~\cite{gar_2026} local caption) and generates a dense scene caption together with verbatim phrase-to-object associations. The prompt requires image-supported descriptions, broad coverage of the listed objects, and separate associations for whole objects and their parts. From approximately 176K teacher outputs, we retain 169K after discarding empty responses and requiring a caption length of 200--2,000 characters, at least five objects, and at least three grounded associations. We hold out 1K images (disjoint from both training and the 300-image SA-1B subset of DGC-Bench) and fine-tune Qwen3-VL-4B-Instruct~\cite{qwen3_vl_2025} on the remaining 168K samples with rank-16 LoRA for 12 epochs before annotating all 11.2M SA-1B~\cite{kirillov2023segment} images.

Across the full corpus, Stage~5 produces nonempty grounded captions for 99.94\% of images; a structural check on 20 sampled shards finds that only 0.80\% of images contain a phrase not appearing verbatim in the caption and 0.009\% contain an invalid object ID. Table~\ref{tab:data_quality} compares the 4B recaptioner with the Gemini 3.1 Pro~\cite{gemini31pro_2026} teacher given identical images and object lists (at most 50 objects per image). On the 1K held-out set, the recaptioner closely matches the teacher in object coverage and phrase density; on the 199-image subset stratified by object count and audited blindly by Claude Opus 5.5~\cite{opus55_2026}, it matches overall grounding precision with a slightly higher hallucination rate. Both models exhibit lower precision on multi-object phrases than on single-object phrases, and across three strata of increasing scene object count, coverage declines from 69.6\% to 61.3\% and 57.3\% for the teacher and from 68.9\% to 60.7\% and 58.4\% for the recaptioner, reflecting the difficulty of exhaustive group grounding in cluttered scenes.

\subsection{Data Engine and Re-Refer Prompts}
\label{sec:suppl_engine_prompts}

This subsection lists the prompts of the remaining data engine stages and of Re-Refer. The Stage~4 teacher system prompt appears in Appendix~\ref{sec:auxiliary_models}.

In Stage~1, Qwen3-VL~\cite{qwen3_vl_2025} captions each of the five views with the first prompt below and extracts object nouns from each view caption with the second.
\begin{promptbox}{Stage 1 view captioning prompt (Qwen3-VL)}
Generate a comprehensive and dense caption for this image. Describe every visible object, their colors, textures, positions, and the background environment in extreme detail.
\end{promptbox}
\begin{promptbox}{Stage 1 noun extraction prompt (Qwen3-VL)}
Below is a detailed description of an image:

"{VIEW_CAPTION}"

Task: Based on the description above, extract the main foreground physical object category mentioned, no more than 20. Output the result as a simple comma-separated list. Please ignore nouns with ambiguous meanings and only output nouns with clear object-level meanings. Ignore nouns that cannot be located to specific objects and part-level nouns, such as light, golden, warm, thing, ear, leg, etc.
\end{promptbox}

The RAM++~\cite{ramplus_2023} candidates are filtered with the following prompt, and the filtered tags are merged with the extracted nouns into the category list of Stage~2.
\begin{promptbox}{Stage 1 tag filtering prompt (Qwen3-VL)}
You are a helpful assistant for organizing object categories.

I have a list of candidate categories:
{CANDIDATE_TAGS}

Task: Filter this list based on the following rules:
1. Keep only distinct, physical foreground objects.
2. Remove nouns with ambiguous meanings or abstract concepts (e.g., light, golden, warm, atmosphere, blur).
3. Remove adjectives used as nouns if they don't represent a physical object.
Output: Provide ONLY the filtered list as a simple comma-separated string. Do not include any explanation.
\end{promptbox}

In Stage~3, GAR-1B~\cite{gar_2026} receives the image, the instance mask as a visual prompt, and the fixed instruction ``Describe this masked region in detail.''

The recaptioner is trained with five paraphrases of one instruction, sampled uniformly per example, and annotates the corpus with the first paraphrase, shown below; each line of the object list gives the object ID, its merged category tags, its box normalized to 0--1000, and the GAR-1B~\cite{gar_2026} local caption.
\begin{promptbox}{Stage 5 recaptioner prompt (Qwen3-VL-4B-Instruct, fine-tuned)}
Detected objects (bbox_2d=[xmin, ymin, xmax, ymax] normalized to 0-1000):
  obj_id=1, category="police car", bbox_2d=[x_min, y_min, x_max, y_max], caption="A white Hyundai hatchback with a rear spoiler and a blue light bar."
  ...

Write a detailed whole-image caption (3-5 sentences). Then, for each noun phrase in the caption that refers to one or more detected objects, emit an association entry mapping the phrase (must be a substring of the caption) to the list of obj_ids it refers to. Return strict JSON: {"caption": "...", "associations": [{"phrase": "...", "obj_ids": [...]}, ...]}.
\end{promptbox}

Re-Refer screening and verification share one rubric, sent as the system prompt with two images: the original, and a rendering in which the target is outlined in green and keeps its true colors while everything outside is darkened. The user message is \texttt{Referring expression: "\{EXPRESSION\}". Image 1 = ORIGINAL. Image 2 = MASK (green outline = the annotated region).}
\begin{promptbox}{Re-Refer screening and verification rubric (Gemini 3.5 Flash; verification also Gemini 3.1 Pro)}
You are a strict QA reviewer for referring-expression MASK annotations (RefCOCO/+/g). You receive TWO images of the SAME scene:
  Image 1 = ORIGINAL (unmodified).
  Image 2 = MASK: the same scene with ONE region outlined in bright GREEN; everything outside is darkened; the highlighted region keeps its true colors.
A referring `expr` should point to the highlighted region. Goal: find BAD masks, so both IDENTITY and EXTENT matter. Assign:
- "correct": right object/part, correct extent, and the expression unambiguously singles it out.
- "wrong": ANY of - (a) wrong object/category/attribute/color/relation, or nonsense; (b) INCOMPLETE: the mask misses part of the referred object that is VISIBLE in the image; (c) OVER-EXTENDED: the expr names a specific PART (e.g. 'left arm', 'the lid') but the mask covers the whole instance, OR the mask spills onto extra objects/background beyond the referent; (d) FRAGMENTED across unrelated regions.
- "ambiguous": the expression could equally refer to other object(s).

IMPORTANT EXEMPTIONS (these are NOT errors -> still "correct"):
1. ATTRIBUTE = WHOLE INSTANCE. Color/material/clothing/position phrases ('the pink one', 'yellow shirt', 'woman in black', 'man on left') refer by RefCOCO convention to the WHOLE instance (the whole person/object), NOT just the colored sub-part. A mask covering the whole instance is CORRECT - do NOT call it over-extended.
2. OCCLUSION / TRUNCATION. If the referred object is partly occluded by other objects or cut off by the image border, a mask covering only its VISIBLE parts is CORRECT - do NOT call it incomplete. Use the ORIGINAL image to judge what is actually visible. In particular: if a person is mostly hidden and ONLY THE HEAD (or only a hand, or only a small patch) is visible, a mask on just that visible part STILL correctly refers to that person -> "correct". Never penalize a mask for not covering parts that are hidden or out of frame.

Return STRICT JSON only: {"verdict": "correct|wrong|ambiguous", "confidence": 0.0-1.0, "reason": "<=20 words"}
\end{promptbox}

GPT-5.2~\cite{gpt52_2025} rewrites each flagged expression with the prompt below; the user message carries the current expression, the screener's reason, and the two images. A rewrite the editor marks unfixable is rejected directly; otherwise it is accepted only when both verifiers judge it correct under the rubric above.
\begin{promptbox}{Re-Refer minimal rewriting prompt (GPT-5.2)}
You repair referring-expression annotations. TWO images: Image 1 = ORIGINAL, Image 2 = MASK (the annotated region outlined in bright GREEN, background darkened). The current expression has been judged INCORRECT for the green region. Produce the MINIMAL edit so the expression correctly and UNIQUELY refers to the GREEN-masked region.
Rules:
- Change as few words as possible; preserve the original wording/style.
- Describe the object that is ACTUALLY masked in green. Do NOT switch to a different object category just to make it fit.
- Do NOT introduce a part-name (e.g. 'mast','nose','arm') that was not in the original. If the original named a part but the mask covers the whole instance, RELAX to the whole instance rather than narrowing.
- Add the smallest disambiguator (position/color) only if needed for uniqueness. RefCOCO convention: attribute/clothing phrases = the WHOLE instance.
- If NO text edit can make it correct (mask is fragmented/partial/on extra regions beyond any clean object), set fixable=false and keep edited_expr equal to the original.
Return STRICT JSON only: {"edited_expr": "...", "edit_summary": "<=12 words", "num_words_changed": <int>, "fixable": true|false}
\end{promptbox}

\section{Evaluation Details}
\label{sec:suppl_eval}
\subsection{Object Tokenizer}
\label{sec:suppl_eval_tokenizer}

\begin{table*}[t]
\centering
\small
\setlength{\tabcolsep}{6pt}
\renewcommand{\arraystretch}{1.12}
\caption{\textbf{Datasets for tokenizer evaluation.}
We sample masks from the original validation annotations.}
\label{tab:tokenizer_eval_data}
\begin{tabular}{@{}lllr@{}}
\toprule
Dataset & Validation data & Mask type & Masks \\
\midrule
COCO~\cite{lin2014coco}
& val2017 & Instance & 1,000 \\
LVIS~\cite{gupta2019lvis}
& v1 val, COCO val2017 images & Instance & 1,000 \\
ADE20K~\cite{zhou2017ade20k}
& SceneParse150 val & Semantic region & 1,000 \\
EntitySeg~\cite{qi2023entityseg}
& Low-resolution val & Entity & 1,000 \\
Cityscapes~\cite{cordts2016cityscapes}
& Fine-annotation val & Instance & 1,000 \\
\bottomrule
\end{tabular}
\end{table*}

\paragraph{Evaluation data.}
Table~\ref{tab:tokenizer_eval_data} lists the five datasets used for mask reconstruction. We sample 1,000 masks per dataset, yielding 5,000 evaluation masks. For the first four datasets, we select one mask per sampled image. For Cityscapes~\cite{cordts2016cityscapes}, we sample multiple instances per image. For ADE20K~\cite{zhou2017ade20k}, each mask contains the pixels of one sampled semantic category. We exclude crowd annotations from COCO~\cite{lin2014coco} and EntitySeg~\cite{qi2023entityseg}, together with EntitySeg annotations marked for removal. We fix the sampling seeds and reuse the same masks across tokenizer configurations and prompt settings.

\paragraph{Spatial prompts and reconstruction.}
We derive each spatial prompt from its reference mask. The box is the tight bounding box of the foreground pixels, and the point is their centroid. Mask input uses the reference binary mask. We evaluate SAMTok-v2 with point, box, mask, point--box, point--mask, and box--mask inputs, keeping the tokenizer checkpoint fixed across all six settings.
We resize input images directly to $1024\times1024$ pixels and normalize point and box coordinates by the original image dimensions. We threshold decoder logits at zero and resize the resulting binary masks to the reference resolution using nearest-neighbor interpolation.
SAMTok~\cite{samtok} encodes a region from its mask, optionally together with the tight bounding box of that mask; since the box is derived from the mask, its input is in effect a mask. SAMTok-v2 instead accepts points, boxes, masks, and their combinations, so a region can also be tokenized when only a click or a box is available. The matched comparison with SAMTok~\cite{samtok} uses box--mask inputs for both tokenizers.

\paragraph{Metrics and aggregation.}
We compute mask IoU and Boundary-F at the reference resolution. Boundary-F is the harmonic mean of boundary precision and recall, using a matching tolerance of $\max(1,0.008\sqrt{H^2+W^2})$ pixels for an image of height $H$ and width $W$. We average scores over masks and report both overall and per-dataset results.
For size-based analysis, we rank masks by foreground area separately within each dataset, because the datasets differ in image resolution and object scale. COCO~\cite{lin2014coco} and LVIS~\cite{gupta2019lvis} share COCO images of at most 640 pixels on the longer side, and LVIS adds many small long-tail instances. Cityscapes~\cite{cordts2016cityscapes} contains $2048\times1024$ street scenes with many small, distant instances, ADE20K~\cite{zhou2017ade20k} semantic regions often cover large parts of the scene, and EntitySeg~\cite{qi2023entityseg} masks include both things and stuff. Ranking within each dataset draws every size group from all five datasets. The smallest 25\% form the small group, the next 25\% form the medium group, and the largest 50\% form the large group.

\subsection{RES, GRES, and MRRS}
\label{sec:suppl_eval_segmentation}

\begin{table*}[t]
\centering
\small
\setlength{\tabcolsep}{5pt}
\renewcommand{\arraystretch}{1.12}
\caption{\textbf{Re-RES evaluation samples.}
The Re-Refer pipeline filters expressions before excluding samples without COCONut masks.}
\label{tab:rerefer_eval_samples}
\begin{tabular}{@{}lrrrrrr@{}}
\toprule
Dataset & Original & Unchanged & Rewritten & Rejected & No mask & Final \\
\midrule
RefCOCO~\cite{yu2016refexp}
& 10,834 & 9,621 & 569 & 644 & 1,153 & 9,037 \\
RefCOCO+~\cite{yu2016refexp}
& 10,758 & 9,127 & 840 & 791 & 1,063 & 8,904 \\
RefCOCOg~\cite{mao2016refcocog}
& 4,896 & 4,176 & 280 & 440 & 695 & 3,761 \\
\midrule
Total & 26,488 & 22,924 & 1,689 & 1,875 & 2,911 & 21,702 \\
\bottomrule
\end{tabular}
\end{table*}

\begin{table*}[t]
\centering
\small
\setlength{\tabcolsep}{5pt}
\renewcommand{\arraystretch}{1.12}
\caption{\textbf{Segmentation evaluation protocols.} \texttt{<obj>} denotes an object token group.}
\label{tab:seg_eval_prompts}
\begin{tabular}{@{}l>{\raggedright\arraybackslash}p{0.34\textwidth}>{\raggedright\arraybackslash}p{0.42\textwidth}@{}}
\toprule
Setting & Joint SFT & Expert-SFT, RES Expert, and MOPD \\
\midrule
RES & \texttt{Please segment \{expression\} in this image.} & \texttt{Segment one COCO instance: \{expression\}} \\
GRES & \texttt{Please segment: \{expression\}} & \texttt{Segment all matching COCO instances, or say none: \{expression\}} \\
MRRS first question & Original question & Original question followed by \texttt{Always output a mask.} \\
MRRS earlier answers & Templated SegLLM answer with each mask replaced by \texttt{<obj>} (\eg, \texttt{Sure, <obj>.}) & \texttt{<obj>.} \\
\bottomrule
\end{tabular}
\end{table*}

\paragraph{Official and repaired RES.}
We evaluate official RES on the val, testA, and testB splits of RefCOCO~\cite{yu2016refexp} and RefCOCO+~\cite{yu2016refexp}, and the val and test splits of RefCOCOg~\cite{mao2016refcocog}. Each example contains an image, a referring expression, and a target mask. Official evaluation uses the original expressions and masks.
Re-RES uses the three validation splits with expression filtering and COCONut~\cite{coconut_2024} masks. Table~\ref{tab:rerefer_eval_samples} gives the sample counts. Unchanged and Rewritten denote expressions retained directly or accepted after rewriting; Rejected denotes expressions excluded during text filtering. No mask counts retained expressions without an available COCONut~\cite{coconut_2024} mask. The final evaluation contains 21,702 expressions, and all models use the same retained samples. Of the 1,689 rewritten expressions, 263 have no COCONut mask, so the final set contains 1,426 accepted rewrites.

\paragraph{Input prompts and decoding.}
Table~\ref{tab:seg_eval_prompts} compares the two segmentation evaluation protocols. Joint SFT uses short segmentation instructions for RES and GRES and retains the original SegLLM~\cite{segllm_2024} conversations for MRRS, in which each earlier assistant answer is a short templated reply (\eg, \texttt{Sure, <obj>.}) whose reference mask is replaced by an object token group. Expert-SFT, the RES Expert, and the MOPD students at all five scales use instance-specific instructions. For MRRS, this protocol appends \texttt{Always output a mask.} to the first question and reduces each earlier assistant answer to its object token groups followed by a period.
We parse object tokens from the final answer and decode them with the frozen object tokenizer. Decoder logits are resized to the original image resolution with bilinear interpolation and thresholded at zero. Outputs without a decodable object token group produce an empty mask.

\paragraph{Segmentation metrics.}
Within each evaluated split, let $\widehat{M}_i$ and $M_i$ denote the predicted and reference masks for example $i$. We compute
\begin{equation}
\begin{aligned}
\mathrm{gIoU}
&=
\frac{1}{N}\sum_{i=1}^{N}
\operatorname{IoU}(\widehat{M}_i,M_i),
\qquad
\mathrm{cIoU}
=
\frac{\sum_{i=1}^{N}|\widehat{M}_i\cap M_i|}
     {\sum_{i=1}^{N}|\widehat{M}_i\cup M_i|}.
\end{aligned}
\end{equation}
We compute IoU at the original annotation resolution. An empty prediction on an example with a target has an IoU of zero and adds the full target area to the cumulative union. Each expression contributes once to gIoU, while cIoU accumulates intersections and unions over the split. Scores are reported on a 0--100 scale.

\paragraph{Generalized referring segmentation.}
We follow the GRES~\cite{liu2023gres} evaluation protocol on the val, testA, and testB splits of gRefCOCO. We merge all predicted instance masks into a single union mask and compare it with the union of the reference targets. A no-target example receives an IoU of one when the prediction is empty and zero otherwise. A false-positive mask on a no-target example adds to the cumulative union but not to the intersection, so it lowers cIoU.
N-acc and T-acc measure whether the model correctly decides if the expression refers to any object in the image. N-acc is the fraction of no-target examples with an empty prediction. T-acc is the fraction of target-present examples with a nonempty prediction. Both use mask emptiness rather than an IoU threshold.

\paragraph{Multi-round reasoning segmentation.}
Following SegLLM~\cite{segllm_2024}, we use MR-RefCOCO, MR-RefCOCO+, and MR-RefCOCOg and evaluate target turns with one to five preceding interaction rounds. Each input contains the image, the preceding questions and answers, and the current query. Earlier assistant answers contain reference masks, which we encode with the evaluated model's own frozen object tokenizer. The model must therefore use the masks from earlier rounds to resolve the current query, which tests reasoning over interleaved text and masks.
Table~\ref{tab:seg_eval_prompts} gives the conversation format for each protocol. We evaluate each target turn independently using its reference history and score the predicted target mask. Each history length includes the conversations containing that target turn.

\paragraph{Score aggregation.}
We first compute metrics within each split or dataset--history combination. The official RES summary averages gIoU over eight splits, Re-RES averages over three validation splits, and GRES averages over val, testA, and testB. MRRS averages over the fifteen combinations of three datasets and five history lengths. All component scores receive equal weight. The RES Expert table reports GRES N-acc on the validation split.

\subsection{Region Captioning}
\label{sec:suppl_eval_regc}

\paragraph{Benchmark and region inputs.}
We evaluate region captioning on the 100 annotated objects in DLC-Bench~\cite{dam_2025}. Each example provides an image, a target mask, and positive and negative questions about the target. We generate one detailed description per object.
For SAMTok-v2, full-image evaluation supplies the image and the target mask encoded as object tokens. Zoom-in evaluation additionally supplies a crop of the target region and its mask encoded in crop coordinates.
Zoom-in evaluation crops every target object. The REGC scores in Tables~\ref{tab:delivered_models} and~\ref{tab:mopd_stages} and in Tables~\ref{tab:suppl_mopd_scales} and~\ref{tab:suppl_mopd_mixture} use the zoom-in setting, and Table~\ref{tab:expert_training} reports the full-image and zoom-in settings separately.

\paragraph{Crop construction and generation.}
For zoom-in evaluation, we expand the tight target bounding box by a factor of 1.5 about its center. We pad the shorter side to cap the aspect ratio at 4:1 and enforce a minimum side length of 112 pixels before clamping the crop to the image bounds. Crops with a longest side exceeding 1024 pixels are resized to that length, using Lanczos interpolation for the image and nearest-neighbor interpolation for the mask.
Caption instructions request a detailed description of the encoded region. We select the instruction deterministically from the corresponding full-image or zoom-in template pool using the object identifier. The zoom-in instruction additionally identifies the crop and its region tokens. We use greedy decoding with thinking disabled and a maximum of 512 generated tokens. Before scoring, we remove object token groups and end-of-sequence tokens from the generated description.

\paragraph{Question-based scoring.}
We follow the default DLC-Bench~\cite{dam_2025} evaluation, whose evaluator is Llama-3.1-8B-Instruct~\cite{llama3_2024}, run at temperature zero with a maximum of four output tokens. The same evaluator scores all models. For each benchmark question, the evaluator receives the generated description, the question, and its answer choices. It selects an answer using the description alone.
Each answer choice has a weight supplied by DLC-Bench~\cite{dam_2025}. We assign the selected choice's weight to the question, average over positive and negative questions separately, and multiply each mean by 100. The reported Ave.\ is the unweighted mean of Pos and Neg.

The evaluator uses the following prompt, where the fields in braces are replaced by the description, question, and answer choices:
\begin{promptbox}{DLC-Bench scoring prompt (Llama-3.1-8B-Instruct)}
You will be given a generated description of an image region, and a multiple-choice question about what that description mentions. Pick the single most applicable choice based ONLY on the description text.

Description: {DESCRIPTION}

Question: {QUESTION}
A. {CHOICE_A}
B. {CHOICE_B}
...

Answer with just the letter (A-{LAST_LETTER}).
\end{promptbox}

\subsection{Dense Grounded Captioning}
\label{sec:suppl_eval_dgc}

\paragraph{Evaluation data and generation.}
For DGC-Bench, we evaluate on 300 SA-1B~\cite{kirillov2023segment} images and 300 COCO~\cite{lin2014coco} images. Each image has a dense reference caption, phrase-to-object associations, and an annotated object pool containing masks and category labels.
The backbone encodes images at native resolution in the manner of NaViT~\cite{dehghani2023navit}, so the number of visual tokens grows with image area; after $2\times2$ token merging, each visual token covers a $32\times32$ pixel patch. We cap each image at 2,048 visual tokens, the training budget, which corresponds to at most about 2.1M pixels. SA-1B images, which produce about 3,300 visual tokens at native resolution, are therefore downscaled with their aspect ratio preserved, whereas COCO images, at about 270 visual tokens, fall within the budget and keep their original size (Table~\ref{tab:mid_resolution}).
We use greedy decoding with thinking disabled. The generation instruction is:
\begin{promptbox}{DGC generation instruction}
Describe this image in detail. For each object you mention, output its segmentation mask inline, right after the phrase that refers to it.
\end{promptbox}

\paragraph{Baselines.}
SAMTok~\cite{samtok} and Sa2VA~\cite{yuan2025sa2va} are scored with the same scorer, reference deduplication, and judge as SAMTok-v2, using greedy decoding. Each baseline uses its official grounded-captioning prompt, ``Could you please give me a brief description of the image? Please respond with interleaved segmentation masks for the corresponding parts of the answer.'', and its native output format: SAMTok pairs each marked phrase with the mask tokens that follow it, and Sa2VA assigns each \texttt{[SEG]} token to the preceding \texttt{<p>}\ldots\texttt{</p>} phrase. Using each baseline's native prompt and output format keeps its evaluation consistent with how it was trained.

\paragraph{Prediction parsing and mask alignment.}
We split the generated caption at grounded-phrase boundaries and pair each phrase with the object token groups that immediately follow it. A phrase associated with several objects produces several masks, which we merge into one union mask; reference associations are merged over their object IDs in the same way. Predicted groundings without any decodable mask and reference associations with an empty union are discarded, and images without reference objects are skipped.
We resize predicted and reference masks to a common grid whose longest side is 384 pixels, preserving the reference aspect ratio and using nearest-neighbor interpolation.

\paragraph{Reference deduplication.}
Several reference phrases can link to the same set of objects. We collapse associations with identical object-ID sets into a single reference item whose phrase alternatives include all collapsed phrases, reducing the number of reference items from 2,930 to 2,549 on COCO and from 3,906 to 3,701 on SA-1B. A prediction is phrase-compatible with an item when it is compatible with any of its alternatives.

\paragraph{Spatial and semantic matching.}
We match predictions greedily in their generated order. For each prediction, we rank the unmatched reference items by mask IoU, consider only candidates with IoU of at least 0.5, and assign the prediction to the first candidate that passes the phrase compatibility check. Each prediction and reference item participates in at most one match. A prediction whose mask reaches IoU 0.9 with an already matched prediction cannot be matched, so a repeated mask is credited only once.
For phrase compatibility, we lowercase both phrases, replace non-alphanumeric characters with spaces, remove stopwords and single-character tokens, and strip a trailing ``s'' from tokens longer than three characters. A pair is compatible when the last remaining tokens agree or one token set contains the other; all other pairs are judged by Mistral Medium 3.5~\cite{mistralmedium35_2026} with the phrase-matching prompt below. Judge decisions are cached by phrase pair and shared across models.
Within each image, GR is the number of matched reference items divided by the number of reference items, and mIoU is the mean IoU over matched pairs, set to zero when no pair matches. P is the fraction of predictions with a decodable mask that are validated, either by a match or by reaching IoU 0.5 with an object in the full annotated pool whose category is phrase-compatible under the same check.

\paragraph{Caption assessment.}
Phrase matching, coverage, and correctness are judged by Mistral Medium 3.5~\cite{mistralmedium35_2026} at temperature zero, with output limits of 3, 120, and 60 tokens, respectively. Failed requests are retried for up to four attempts in total. The exact prompts are listed below.

For phrase pairs that fail the lexical check, the evaluator decides whether two phrases can refer to the same object, accepting synonyms and hypernym--hyponym pairs while rejecting sibling categories and part--whole pairs.
\begin{promptbox}{Phrase-matching prompt (Mistral Medium 3.5)}
Could these two phrases refer to the SAME object in an image? Answer YES if they name the same thing, OR if one is a more general or more specific term for the other (hypernym/hyponym, e.g. "skyscraper"/"building", "fire truck"/"vehicle", "rose bush"/"plant", "boy"/"person"). Answer NO only if they are clearly different objects, sibling categories (e.g. "car"/"truck"), or one is just a part of the other. Reply only YES or NO.
A: "{PHRASE_A}"
B: "{PHRASE_B}"
\end{promptbox}

Cov is the fraction of reference phrases (one per reference association, before deduplication) whose content the generated caption mentions. The evaluator receives the caption and the indexed reference phrases in a single request per image and returns the indices of mentioned phrases; a response that cannot be parsed as a list of indices counts as covering no phrases.
\begin{promptbox}{Coverage prompt (Mistral Medium 3.5)}
Caption:
"{GENERATED_CAPTION}"

For each numbered phrase below, is that thing mentioned/described in the caption? Reply with a JSON list of the indices that ARE mentioned, e.g. [0,2,5].
0: {REFERENCE_PHRASE_0}
1: {REFERENCE_PHRASE_1}
...
\end{promptbox}

Corr is the fraction of atomic claims in the generated caption supported by the reference caption and the image's object categories, provided as sorted unique names truncated to 1,500 characters. The judge sees text only. Responses without valid JSON or with zero claims define no fraction and are excluded from the average.
\begin{promptbox}{Correctness prompt (Mistral Medium 3.5)}
You verify a CANDIDATE image caption against REFERENCE ground-truth info about the same image. Decompose the candidate into atomic factual claims. Count how many are SUPPORTED vs CONTRADICTED/UNSUPPORTED by the reference. Reply ONLY as JSON {"supported":N,"total":M}.

REFERENCE caption: "{REFERENCE_CAPTION}"
REFERENCE objects present: {OBJECT_CATEGORIES}

CANDIDATE: "{GENERATED_CAPTION}"
\end{promptbox}

\paragraph{Comparison with GCG.}
For the controlled comparison, we score the same perturbed predictions against the corresponding sparse GCG references from GranD-f~\cite{rasheed2024glamm} using the GLaMM~\cite{rasheed2024glamm} evaluation implementation. We merge masks associated with each phrase and align them to the reference resolution. Table~\ref{tab:dgc_effectiveness}(a) reports the two protocols in separate columns for the same perturbations.
AP$_{50}$ uses class-agnostic mask matching at IoU 0.5, with confidence 1.0 for every predicted phrase mask. Grounding recall in this protocol, denoted gRec to distinguish it from our GR, uses greedy one-to-one matching with both mask IoU and phrase similarity thresholds of 0.5. Phrase similarity is the cosine similarity between mean-pooled final-layer embeddings from BERT~\cite{devlin2019bert}, using the \texttt{bert-base-uncased} checkpoint.
These metrics are less reliable for current MLLMs, which produce long captions that mention far more objects than the few phrases annotated in a sparse GCG reference. Correct groundings of unannotated objects then count as false positives: adding valid objects lowers AP$_{50}$ by 3.0 points in Table~\ref{tab:dgc_effectiveness}(a). Because every mask receives the same confidence and matching is class-agnostic, AP$_{50}$ also ignores which phrase a mask is attached to, so shuffling masks among phrases leaves it unchanged. The BERT similarity threshold compares sentence embeddings rather than referents, so it can reject synonyms and hypernyms and accept different objects described in similar words.

\paragraph{Aggregation.}
We compute GR, P, mIoU, Cov, and Corr within each image and take their unweighted mean over the images of each subset. P is zero for an image without decodable predictions, and Corr excludes responses that define no fraction. The summary DGC score is the unweighted mean of SA-1B and COCO GR. Perturbation results report score changes within each subset and then average the two changes equally.

\subsection{General Visual Question Answering}
\label{sec:suppl_eval_vqa}

\begin{table*}[t]
\centering
\small
\setlength{\tabcolsep}{6pt}
\renewcommand{\arraystretch}{1.12}
\caption{\textbf{General VQA evaluation.}
Question counts refer to the evaluated sets.}
\label{tab:vqa_eval_protocol}
\begin{tabular}{@{}llrl@{}}
\toprule
Benchmark & Evaluation split & Questions & Metric \\
\midrule
DocVQA~\cite{mathew2021docvqa}
& Validation & 5,349 & ANLS \\
MMBench~\cite{liu2024mmbench}
& English development (v1.0) & 1,164 & CircularEval accuracy \\
MME~\cite{fu2023mme}
& Perception and cognition & 2,374 & Category scores \\
MMMU~\cite{yue2024mmmu}
& Validation & 900 & Accuracy \\
RealWorldQA~\cite{xai2024realworldqa}
& Test & 765 & Accuracy \\
SEED-Bench~\cite{li2024seedbench}
& Image subset & 14,232 & Accuracy \\
\bottomrule
\end{tabular}
\end{table*}

\paragraph{Evaluation data and generation.}
The six benchmarks cover complementary abilities. DocVQA~\cite{mathew2021docvqa} tests reading and reasoning over text in document images. MMBench~\cite{liu2024mmbench} and SEED-Bench~\cite{li2024seedbench} test a broad range of perception and reasoning skills through multiple-choice questions. MME~\cite{fu2023mme} tests perception and cognition with paired yes/no questions. MMMU~\cite{yue2024mmmu} tests college-level subject knowledge over charts, diagrams, and other expert images. RealWorldQA~\cite{xai2024realworldqa} tests spatial understanding of real-world scenes, including images captured from vehicles.
Table~\ref{tab:vqa_eval_protocol} summarizes the six evaluation sets. DocVQA~\cite{mathew2021docvqa} contains 5,349 validation questions over 1,286 document images, with multiple questions associated with each document. MMBench~\cite{liu2024mmbench} contains 1,164 original questions in our English development set; rotating their answer choices produces 4,329 evaluation entries, which are grouped by original question for CircularEval.
MME~\cite{fu2023mme} contains 2,374 yes/no questions organized into 1,187 pairs, with two questions about each image. These cover ten perception and four cognition categories. MMMU~\cite{yue2024mmmu} evaluation uses all 900 validation questions across 30 subjects in six disciplines, including both single-image and multi-image questions.
RealWorldQA~\cite{xai2024realworldqa} contains 765 image--question examples. Our SEED-Bench~\cite{li2024seedbench} evaluation contains 14,232 image-based multiple-choice questions covering nine evaluation dimensions.
We use the dataset-specific prompts and scoring procedures in VLMEvalKit~\cite{duan2024vlmevalkit}. For SAMTok-v2 and its corresponding backbones, we use greedy decoding with thinking disabled and a maximum of 2,048 generated tokens per question.

\paragraph{Answer extraction.}
We first extract multiple-choice and yes/no answers with VLMEvalKit~\cite{duan2024vlmevalkit}, matching option letters, option text, or yes/no responses. Unresolved answers use GPT-4o-mini~\cite{gpt4omini_2024} for model-assisted matching. We retain each benchmark's native scoring procedure for free-form answers.

\paragraph{Dataset-specific scoring.}
DocVQA~\cite{mathew2021docvqa} uses average normalized Levenshtein similarity (ANLS), taking the best match among the accepted reference answers for each question.
MMBench~\cite{liu2024mmbench} uses CircularEval: a question counts as correct when the model answers all evaluated permutations of its answer choices correctly.
MMMU~\cite{yue2024mmmu}, RealWorldQA~\cite{xai2024realworldqa}, and the image subset of SEED-Bench~\cite{li2024seedbench} use their dataset-specific accuracy evaluators.
For MME~\cite{fu2023mme}, each category combines question accuracy and paired-question accuracy, where the latter requires both questions about an image to be answered correctly. We sum the category scores into perception and cognition totals, with maxima of 2,000 and 800, respectively.

\paragraph{Six-benchmark average.}
We express the five non-MME benchmark scores on a 0--100 scale and rescale the MME perception-plus-cognition total $S_{\mathrm{MME}}$, whose maximum is 2,800, to the same scale. The reported VQA average gives each benchmark equal weight:
\begin{equation}
\begin{aligned}
\mathrm{VQA\ Ave.}
&= \frac{1}{6}\bigg(S_{\mathrm{DocVQA}}
+ S_{\mathrm{MMBench}}
+ S_{\mathrm{MMMU}} \\
&\qquad + S_{\mathrm{RealWorldQA}}
+ S_{\mathrm{SEED}}
+ \frac{100S_{\mathrm{MME}}}{2800}\bigg).
\end{aligned}
\end{equation}

\subsection{Compared Methods}
\label{sec:suppl_eval_baselines}

We evaluate the released checkpoints of the compared methods: \texttt{Sa2VA-4B} and \texttt{Sa2VA-8B} for Sa2VA~\cite{yuan2025sa2va}, \texttt{InternVL2\_5-HiMTok-8B} for HiMTok~\cite{himtok_2025}, \texttt{STAMP-2B-uni} for STAMP~\cite{liu2026STAMP}, and \texttt{Qwen3.5-4B} and \texttt{Qwen3.5-9B} for Qwen3.5~\cite{qwen35_2026}. Each method runs with its released inference code and prompt templates, and its outputs are scored with the protocols in Appendices~\ref{sec:suppl_eval_segmentation}--\ref{sec:suppl_eval_vqa}.
SAMTok~\cite{samtok} releases three 4B variants that differ in training data. The original model (o, \texttt{Qwen3-VL-4B-SAMTok}) is trained on mask generation, mask understanding, and general VQA data. The understanding variant (u, \texttt{Qwen3-VL-4B-SAMTok-dam}) is trained only on mask understanding data, and the understanding and generation variant (u+g, \texttt{Qwen3-VL-4B-SAMTok-co}) is trained on mask generation and mask understanding data without general VQA. The 8B model (\texttt{Qwen3-VL-8B-SAMTok}) uses the same data as the original 4B model.
HiMTok~\cite{himtok_2025} and STAMP~\cite{liu2026STAMP} do not produce masks within captions, and Qwen3.5~\cite{qwen35_2026} has no mask output, so the corresponding entries in Table~\ref{tab:delivered_models} are left blank.

\section{Additional Experimental Results}
\label{sec:suppl_results}
\subsection{Object Tokenizer}
\label{sec:suppl_results_tokenizer}

\begin{table*}[t]
\centering
\small
\setlength{\tabcolsep}{4pt}
\renewcommand{\arraystretch}{1.05}
\caption{\textbf{Mask reconstruction by prompt, dataset, and object size.} P, B, and M denote point, box, and mask inputs. Scores are percentages. Each row group uses the same 5,000 evaluation masks, and each checkpoint is fixed across prompt settings.}
\label{tab:tok_prompt_breakdown}
\begin{tabular}{@{}ll*{6}{c}*{6}{c}@{}}
\toprule
& & \multicolumn{6}{c}{IoU} & \multicolumn{6}{c}{Boundary-F} \\
\cmidrule(lr){3-8}
\cmidrule(l){9-14}
Method & Group & P & B & M & P+B & P+M & B+M & P & B & M & P+B & P+M & B+M \\
\midrule
\multirow{9}{*}{SAMTok-v2}
& COCO       & 70.9 & 74.3 & 77.5 & 75.6 & 77.9 & 78.2 & 81.3 & 86.5 & 88.6 & 87.4 & 89.6 & 89.9 \\
& LVIS       & 67.8 & 71.1 & 73.0 & 72.6 & 74.1 & 74.0 & 87.0 & 92.9 & 91.3 & 94.0 & 95.4 & 95.9 \\
& ADE20K     & 50.9 & 60.7 & 69.0 & 64.0 & 68.8 & 68.9 & 57.1 & 69.2 & 76.2 & 71.5 & 76.0 & 76.3 \\
& EntitySeg  & 67.1 & 74.4 & 77.7 & 76.2 & 78.4 & 78.5 & 79.4 & 88.6 & 89.2 & 90.2 & 92.3 & 93.0 \\
& Cityscapes & 56.2 & 57.9 & 57.1 & 59.4 & 60.0 & 59.6 & 95.0 & 97.5 & 88.3 & 98.1 & 97.6 & 98.1 \\
\cmidrule(l){2-14}
& Small      & 44.4 & 47.9 & 45.5 & 48.5 & 49.2 & 49.5 & 86.7 & 93.7 & 79.8 & 94.0 & 93.6 & 94.8 \\
& Medium     & 62.3 & 65.8 & 69.7 & 67.7 & 69.7 & 69.5 & 83.6 & 89.1 & 91.1 & 90.2 & 91.1 & 91.6 \\
& Large      & 71.8 & 78.5 & 84.1 & 81.0 & 84.2 & 84.2 & 74.7 & 82.5 & 88.0 & 84.4 & 88.0 & 88.1 \\
\cmidrule(l){2-14}
& Overall    & 62.6 & 67.7 & 70.9 & 69.6 & 71.9 & 71.8 & 79.9 & 86.9 & 86.7 & 88.2 & 90.2 & 90.6 \\
\midrule
\multirow{9}{*}{SAMTok~\cite{samtok}}
& COCO       & 7.2 & 14.4 & 28.2 & 18.1 & 50.1 & 77.7 & 11.9 & 20.1 & 33.9 & 23.7 & 57.5 & 89.0 \\
& LVIS       & 6.5 & 13.0 & 25.0 & 16.3 & 49.0 & 72.6 & 10.3 & 17.5 & 32.0 & 20.8 & 60.1 & 91.6 \\
& ADE20K     & 6.2 & 15.3 & 24.4 & 17.7 & 42.5 & 73.3 & 11.8 & 22.8 & 27.8 & 25.9 & 46.5 & 79.3 \\
& EntitySeg  & 5.7 & 15.5 & 26.2 & 18.0 & 41.4 & 78.0 & 10.5 & 23.9 & 29.6 & 25.9 & 48.4 & 90.4 \\
& Cityscapes & 2.2 & 3.3  & 9.6  & 4.0  & 20.0 & 54.3 & 5.3  & 6.3  & 22.4 & 7.6  & 35.9 & 87.5 \\
\cmidrule(l){2-14}
& Small      & 0.9 & 1.3  & 10.1 & 2.2  & 22.5 & 45.1 & 3.5  & 5.3  & 19.1 & 7.8  & 38.7 & 83.0 \\
& Medium     & 3.9 & 6.1  & 21.1 & 8.4  & 46.4 & 69.8 & 8.6  & 13.3 & 32.7 & 16.4 & 61.2 & 90.7 \\
& Large      & 8.8 & 20.9 & 29.8 & 24.3 & 46.8 & 85.0 & 13.9 & 26.9 & 32.4 & 29.5 & 49.4 & 88.3 \\
\cmidrule(l){2-14}
& Overall    & 5.6 & 12.3 & 22.7 & 14.8 & 40.6 & 71.2 & 10.0 & 18.1 & 29.1 & 20.8 & 49.7 & 87.6 \\
\bottomrule
\end{tabular}
\end{table*}

\begin{table*}[t]
\centering
\small
\setlength{\tabcolsep}{7pt}
\renewcommand{\arraystretch}{1.05}
\caption{\textbf{Matched box and mask comparison by dataset and object size.} Both tokenizers use the same masks. The better score in each pair is shown in bold. Scores are percentages.}
\label{tab:tok_matched_breakdown}
\begin{tabular}{@{}ll*{3}{c}*{3}{c}@{}}
\toprule
& & \multicolumn{3}{c}{IoU} & \multicolumn{3}{c}{Boundary-F} \\
\cmidrule(lr){3-5}
\cmidrule(l){6-8}
Dataset & Method & Small & Medium & Large & Small & Medium & Large \\
\midrule
\multirow{2}{*}{COCO}
& SAMTok~\cite{samtok} & 57.0 & \textbf{78.5} & \textbf{87.6} & 93.3 & 93.6 & \textbf{84.5} \\
& SAMTok-v2 & \textbf{60.0} & 78.4 & 87.2 & \textbf{98.4} & \textbf{94.2} & 83.5 \\
\midrule
\multirow{2}{*}{LVIS}
& SAMTok~\cite{samtok} & 41.1 & 72.6 & 88.5 & 84.2 & 96.1 & 93.0 \\
& SAMTok-v2 & \textbf{45.8} & \textbf{73.3} & 88.5 & \textbf{98.0} & \textbf{97.6} & \textbf{94.0} \\
\midrule
\multirow{2}{*}{ADE20K}
& SAMTok~\cite{samtok} & \textbf{59.2} & \textbf{69.9} & \textbf{82.1} & \textbf{84.4} & \textbf{78.8} & \textbf{77.1} \\
& SAMTok-v2 & 56.6 & 63.8 & 77.6 & 82.9 & 74.7 & 73.8 \\
\midrule
\multirow{2}{*}{EntitySeg}
& SAMTok~\cite{samtok} & 49.9 & \textbf{79.1} & \textbf{91.5} & 89.1 & 91.5 & 90.5 \\
& SAMTok-v2 & \textbf{53.0} & 78.7 & 91.1 & \textbf{96.4} & \textbf{93.3} & \textbf{91.1} \\
\midrule
\multirow{2}{*}{Cityscapes}
& SAMTok~\cite{samtok} & 18.1 & 48.7 & 75.1 & 63.9 & 93.7 & 96.2 \\
& SAMTok-v2 & \textbf{31.9} & \textbf{53.4} & \textbf{76.5} & \textbf{98.3} & \textbf{98.2} & \textbf{97.9} \\
\midrule
\multirow{2}{*}{Overall}
& SAMTok~\cite{samtok} & 45.1 & \textbf{69.8} & \textbf{85.0} & 83.0 & 90.7 & \textbf{88.3} \\
& SAMTok-v2 & \textbf{49.5} & 69.5 & 84.2 & \textbf{94.8} & \textbf{91.6} & 88.1 \\
\bottomrule
\end{tabular}
\end{table*}

\begin{table*}[t]
\centering
\small
\setlength{\tabcolsep}{6pt}
\renewcommand{\arraystretch}{1.05}
\caption{\textbf{Tokenizer configurations by object size and dataset.} All results use mask inputs and report IoU in percent. The default configuration is shown in bold.}
\label{tab:tok_config_breakdown}
\begin{tabular}{@{}ccc*{3}{c}*{5}{c}c@{}}
\toprule
\multicolumn{3}{c}{Configuration} & \multicolumn{3}{c}{Object size} & \multicolumn{5}{c}{Dataset} & \\
\cmidrule(lr){1-3}
\cmidrule(lr){4-6}
\cmidrule(lr){7-11}
$T$ & $D$ & $K$ & Small & Medium & Large & COCO & LVIS & ADE20K & EntitySeg & Cityscapes & Overall \\
\midrule
2 & 2 & 256  & 43.1 & 67.4 & 83.0 & 75.9 & 71.9 & 66.4 & 76.3 & 55.1 & 69.1 \\
2 & 2 & 512  & 44.3 & 68.0 & 83.4 & 76.5 & 72.0 & 67.7 & 76.8 & 56.0 & 69.8 \\
2 & 2 & 1024 & 45.4 & 69.0 & 83.9 & 77.4 & 72.9 & 68.3 & 77.4 & 56.8 & 70.5 \\
\textbf{2} & \textbf{2} & \textbf{2048} & 45.5 & 69.7 & 84.1 & 77.5 & 73.0 & 69.0 & 77.7 & 57.1 & 70.9 \\
2 & 2 & 4096 & 45.6 & 69.4 & 84.5 & 77.9 & 73.1 & 69.4 & 77.7 & 57.0 & 71.0 \\
4 & 2 & 512  & 43.7 & 67.8 & 83.3 & 76.6 & 72.0 & 67.1 & 76.8 & 55.3 & 69.5 \\
8 & 2 & 512  & 44.3 & 68.1 & 83.5 & 76.7 & 72.1 & 67.3 & 77.1 & 56.0 & 69.8 \\
2 & 4 & 2048 & 47.9 & 72.3 & 86.0 & 79.1 & 74.0 & 74.7 & 79.2 & 58.3 & 73.1 \\
\bottomrule
\end{tabular}
\end{table*}

\paragraph{Prompt types.}
Table~\ref{tab:tok_prompt_breakdown} reports all six prompt settings across datasets and object sizes. Sparse prompts vary most across region types. On COCO~\cite{lin2014coco}, replacing the mask with a point reduces IoU from 77.5 to 70.9. On the semantic regions of ADE20K~\cite{zhou2017ade20k}, the same change reduces IoU from 69.0 to 50.9, whereas a box reaches 60.7. On Cityscapes~\cite{cordts2016cityscapes}, point and mask inputs obtain 56.2 and 57.1, respectively.
A point alone specifies the target region only coarsely, which explains these gaps; it is also the cheapest prompt a user can provide, and SAMTok-v2 still reaches 62.6 overall IoU from points alone.
Spatial cues contribute most on small objects. Adding a box to a mask raises small-object IoU from 45.5 to 49.5 and Boundary-F from 79.8 to 94.8, while large-object IoU changes from 84.1 to 84.2. Mask inputs alone therefore provide most of the information for large regions, but combined prompts improve the reconstruction of small regions.

\paragraph{Comparison with SAMTok.}
SAMTok~\cite{samtok} takes a mask together with its bounding box as its default input, so it is effectively a mask-input tokenizer. In our evaluation it preserves fidelity only under this box--mask setting: its overall IoU falls to 22.7 with mask inputs alone, to 5.6 with point inputs, and to 14.8 with point--box inputs. SAMTok-v2 instead accepts every prompt type and retains at least 50.9 IoU on every dataset under every setting.
Table~\ref{tab:tok_matched_breakdown} separates the matched box--mask comparison. SAMTok-v2 improves IoU on small objects from 45.1 to 49.5 and Boundary-F from 83.0 to 94.8. The tokenizer is trained only on SA-1B~\cite{kirillov2023segment}, and the largest gain appears on the zero-shot street scenes of Cityscapes~\cite{cordts2016cityscapes}, where small-object IoU increases from 18.1 to 31.9.
On medium and large objects, the two tokenizers remain within one IoU point overall. The exception is ADE20K~\cite{zhou2017ade20k}, where SAMTok~\cite{samtok} leads at every size and its overall IoU of 73.3 exceeds our 68.9. Accepting every prompt type through a single two-token representation therefore involves a trade-off on large semantic regions.

\paragraph{Configuration effects.}
Table~\ref{tab:tok_config_breakdown} extends the configuration ablation. Increasing $K$ from 256 to 2048 raises IoU by 2.4 points on small objects and 1.1 points on large objects. A further increase to 4096 changes each size group by at most 0.4 points.
Increasing $D$ from 2 to 4 improves all size groups, by 1.9--2.6 points. Its effect is uneven across datasets: ADE20K~\cite{zhou2017ade20k} gains 5.7 points, whereas the other four datasets gain 1.0--1.6 points. Increasing $T$ from 2 to 8 at $K=512$ changes each size group by at most 0.6 points.
The reconstruction gain of $D=4$ does not transfer to the MLLM. We train two otherwise identical 4B models through mid-training and multi-task fine-tuning, differing only in the tokenizer depth. The $D=4$ model improves no downstream task: dense grounded captioning recall drops by about two points on both evaluation subsets, matched-mask IoU and the VQA average are unchanged, and segmentation results stay within about one point on average. Each object also costs six tokens instead of four, and under the 512-token generation limit, 93--94\% of dense caption responses no longer terminate within the budget, compared with 2--4\% for $D=2$. We therefore retain $D=2$.

\subsection{Mid-training}
\label{sec:suppl_results_midtraining}

Tables~\ref{tab:mid_dgc} and~\ref{tab:mid_vqa} report the numerical results for Figure~\ref{fig:mid_training_scaling}, together with comparisons of learning rates and VQA data shares.

\begin{table*}[t]
\centering
\small
\setlength{\tabcolsep}{4.5pt}
\renewcommand{\arraystretch}{1.}
\definecolor{reportmuted}{HTML}{82786D}
\newcolumntype{G}{>{\color{reportmuted}}c}
\caption{\textbf{Dense grounded captioning after mid-training.} Metrics follow Appendix~\ref{sec:suppl_eval_dgc}, and SA-1B is evaluated at the 2,048-token training budget.}
\label{tab:mid_dgc}
\begin{tabular}{@{}lrc*{4}{G}c*{4}{G}@{}}
\toprule
& & \multicolumn{5}{c}{SA-1B} & \multicolumn{5}{c}{COCO} \\
\cmidrule(lr){3-7} \cmidrule(l){8-12}
Setting & Scale & GR $\uparrow$ & P & mIoU & Cov & Corr & GR $\uparrow$ & P & mIoU & Cov & Corr \\
\midrule
\multicolumn{12}{@{}l}{\textit{Data scale}} \\
5\% data   & 4B & 53.0 & 77.5 & 84.4 & 57.8 & 76.9 & 59.1 & 62.5 & 85.2 & 61.7 & 70.0 \\
20\% data  & 4B & 59.7 & 80.5 & 84.9 & 63.5 & 77.0 & 63.0 & 64.8 & 86.6 & 63.3 & 68.9 \\
40\% data  & 4B & 63.5 & 80.9 & 85.0 & 66.4 & 76.3 & 64.7 & 65.5 & 87.1 & 64.8 & 68.4 \\
100\% data & 4B & 64.0 & 81.7 & 85.2 & 66.1 & 77.3 & 66.6 & 67.2 & 87.0 & 66.1 & 69.6 \\
\midrule
\multicolumn{12}{@{}l}{\textit{Model scale}} \\
\multirow{6}{*}{SAMTok-v2}
& 0.8B    & 56.1 & 77.8 & 84.4 & 60.2 & 74.4 & 56.8 & 59.5 & 85.1 & 59.6 & 65.2 \\
& 2B      & 62.1 & 79.7 & 84.6 & 64.1 & 75.9 & 59.2 & 63.5 & 85.9 & 63.4 & 68.7 \\
& 4B      & 64.0 & 81.7 & 85.2 & 66.1 & 77.3 & 66.6 & 67.2 & 87.0 & 66.1 & 69.6 \\
& 9B      & 64.2 & 82.9 & 85.1 & 66.0 & 77.5 & 65.4 & 68.1 & 87.5 & 64.7 & 69.4 \\
& 27B     & 64.9 & 83.8 & 85.7 & 66.2 & 77.2 & 67.1 & 67.5 & 87.1 & 66.2 & 68.5 \\
& 35B-A3B$^{\dagger}$ & 65.3 & 83.2 & 85.6 & 66.9 & 77.6 & 67.6 & 67.9 & 86.8 & 66.3 & 70.4 \\
\midrule
\multicolumn{12}{@{}l}{\textit{Learning rate $5{\times}10^{-5}$}} \\
\multirow{4}{*}{SAMTok-v2}
& 0.8B & 62.5 & 81.2 & 85.5 & 63.9 & 75.2 & 61.2 & 63.9 & 86.0 & 63.3 & 66.2 \\
& 2B   & 64.0 & 82.3 & 85.2 & 66.3 & 77.6 & 62.9 & 65.4 & 86.3 & 66.1 & 69.2 \\
& 4B   & 65.4 & 83.2 & 85.7 & 66.5 & 77.3 & 67.9 & 68.0 & 87.0 & 66.3 & 69.9 \\
& 9B   & 66.1 & 84.0 & 85.4 & 67.8 & 77.9 & 67.7 & 68.9 & 87.7 & 65.5 & 70.1 \\
\bottomrule
\end{tabular}
\par\vspace{2pt}
{\footnotesize $^{\dagger}$ESFT with a learning rate of $5{\times}10^{-5}$.}
\end{table*}

\begin{table*}[t]
\centering
\small
\setlength{\tabcolsep}{6pt}
\renewcommand{\arraystretch}{1.}
\caption{\textbf{General VQA after mid-training.} Ave.\ is the 6-benchmark mean, with MME (max 2800) rescaled to 100.}
\label{tab:mid_vqa}
\begin{tabular}{@{}lr*{7}{c}@{}}
\toprule
Setting & Scale & DocVQA & MMBench & MME & MMMU & RWQA & SEED & Ave. \\
\midrule
Qwen3.5~\cite{qwen35_2026} & 0.8B & 89.1 & 63.4 & 1847 & 36.3 & 62.0 & 70.8 & 64.6 \\
Qwen3.5~\cite{qwen35_2026} & 2B & 93.2 & 80.3 & 2073 & 49.6 & 72.0 & 75.8 & 74.2 \\
Qwen3.5~\cite{qwen35_2026} & 4B & 95.1 & 85.1 & 2198 & 64.0 & 77.6 & 77.2 & 79.6 \\
Qwen3.5~\cite{qwen35_2026} & 9B & 94.9 & 87.5 & 2306 & 65.7 & 77.0 & 77.5 & 80.8 \\
Qwen3.8~\cite{qwen38_2026} & 27B & 87.1 & 87.5 & 2271 & 70.7 & 79.3 & 78.2 & 80.6 \\
Qwen3.5~\cite{qwen35_2026} & 35B-A3B & 95.6 & 86.5 & 2425 & 69.6 & 78.7 & 78.6 & 82.6 \\
\midrule
\multicolumn{9}{@{}l}{\textit{Data scale}} \\
5\% data   & 4B & 94.0 & 81.8 & 2294 & 61.4 & 66.3 & 75.3 & 76.8 \\
20\% data  & 4B & 93.7 & 82.5 & 2297 & 61.8 & 69.2 & 75.7 & 77.5 \\
40\% data  & 4B & 93.4 & 82.7 & 2264 & 59.1 & 68.0 & 75.8 & 76.6 \\
100\% data & 4B & 94.0 & 82.6 & 2245 & 60.2 & 68.4 & 75.3 & 76.8 \\
\midrule
\multicolumn{9}{@{}l}{\textit{Model scale}} \\
\multirow{6}{*}{SAMTok-v2}
& 0.8B & 88.0 & 63.4 & 1726 & 35.6 & 57.9 & 70.7 & 62.9 \\
& 2B & 92.6 & 76.2 & 2283 & 46.6 & 65.0 & 74.6 & 72.8 \\
& 4B & 94.0 & 82.6 & 2245 & 60.2 & 68.4 & 75.3 & 76.8 \\
& 9B & 95.4 & 83.9 & 2404 & 64.3 & 70.7 & 75.7 & 79.3 \\
& 27B & 94.6 & 83.4 & 2311 & 66.9 & 70.7 & 76.0 & 79.0 \\
& 35B-A3B$^{\dagger}$ & 95.4 & 84.4 & 2389 & 68.7 & 69.8 & 76.0 & 79.9 \\
\midrule
\multicolumn{9}{@{}l}{\textit{Learning rate $5{\times}10^{-5}$}} \\
\multirow{4}{*}{SAMTok-v2}
& 0.8B & 87.3 & 63.3 & 1898 & 30.7 & 60.4 & 70.4 & 63.3 \\
& 2B & 91.5 & 74.2 & 2161 & 39.6 & 66.4 & 73.7 & 70.4 \\
& 4B & 91.5 & 77.4 & 2260 & 46.7 & 68.0 & 74.4 & 73.1 \\
& 9B & 94.6 & 81.4 & 2339 & 52.3 & 69.2 & 75.1 & 76.0 \\
\midrule
\multicolumn{9}{@{}l}{\textit{15\% VQA data}} \\
\multirow{3}{*}{SAMTok-v2}
& 4B & 93.9 & 83.2 & 2325 & 62.0 & 71.5 & 75.7 & 78.2 \\
& 9B & 94.2 & 85.1 & 2423 & 66.2 & 70.8 & 76.2 & 79.8 \\
& 27B & 92.9 & 83.6 & 2350 & 69.8 & 72.7 & 75.8 & 79.8 \\
\bottomrule
\end{tabular}
\par\vspace{2pt}
{\footnotesize $^{\dagger}$ESFT with a learning rate of $5{\times}10^{-5}$.}
\end{table*}

\begin{table*}[t]
\centering
\small
\setlength{\tabcolsep}{5pt}
\renewcommand{\arraystretch}{1.05}
\caption{\textbf{SA-1B DGC at native resolution and at the training budget.} Native denotes the original SA-1B resolution (about 3,300 visual tokens per image); 2048 denotes images resized to the 2,048-token training budget. GR is grounded recall, Objs is the number of predicted masks per image, and scores are percentages.}
\label{tab:mid_resolution}
\begin{tabular}{@{}ll*{5}{c}@{}}
\toprule
& & & & \multicolumn{3}{c}{Object recall} \\
\cmidrule(l){5-7}
Scale & Input & GR & Objs & Small & Medium & Large \\
\midrule
\multirow{2}{*}{0.8B} & Native & 57.4 & 36.7 & 4.9 & 15.3 & 41.8 \\
                      & 2048   & 56.1 & 37.3 & 4.1 & 14.8 & 41.4 \\
\midrule
\multirow{2}{*}{2B}   & Native & 63.4 & 31.0 & 5.5 & 19.0 & 44.5 \\
                      & 2048   & 62.1 & 31.9 & 5.6 & 18.5 & 44.7 \\
\midrule
\multirow{2}{*}{4B}  & Native & 64.6 & 30.2 & 6.6 & 20.7 & 46.5 \\
                     & 2048   & 64.0 & 30.5 & 7.2 & 20.9 & 46.7 \\
\midrule
\multirow{2}{*}{9B}  & Native & 44.5 & 35.5 & 1.2 & 4.7  & 35.0 \\
                     & 2048   & 64.2 & 29.7 & 6.5 & 19.7 & 46.6 \\
\midrule
\multirow{2}{*}{27B} & Native & 34.6 & 45.3 & 1.1 & 3.1  & 26.5 \\
                     & 2048   & 64.9 & 29.6 & 6.5 & 20.8 & 47.2 \\
\midrule
\multirow{2}{*}{35B-A3B} & Native & 52.9 & 34.8 & 2.1 & 8.6 & 41.8 \\
                         & 2048   & 65.3 & 29.0 & 6.2 & 20.9 & 47.6 \\
\bottomrule
\end{tabular}
\end{table*}

\begin{table*}[t]
\centering
\small
\setlength{\tabcolsep}{5pt}
\renewcommand{\arraystretch}{1.05}
\caption{\textbf{DGC during mid-training.} Tokens denotes the number of processed tokens in billions, which accounts for the doubled batch size of the 35B-A3B model. GR, P, and Cov denote grounded recall, grounding precision, and phrase coverage. SA-1B is evaluated at the 2,048-token training budget. Scores are percentages.}
\label{tab:mid_trajectory}
\begin{tabular}{@{}lr*{3}{c}*{3}{c}@{}}
\toprule
& & \multicolumn{3}{c}{SA-1B} & \multicolumn{3}{c}{COCO} \\
\cmidrule(lr){3-5}
\cmidrule(l){6-8}
Scale & Tokens & GR & P & Cov & GR & P & Cov \\
\midrule
\multirow{4}{*}{4B}
& 7.9 & 61.4 & 80.5 & 63.2 & 63.1 & 66.4 & 63.0 \\
& 15.7 & 63.6 & 80.8 & 65.2 & 64.5 & 66.4 & 65.5 \\
& 23.6 & 65.2 & 81.9 & 66.5 & 65.8 & 66.7 & 65.8 \\
& 28.9 & 64.0 & 81.7 & 66.1 & 66.6 & 67.2 & 66.1 \\
\midrule
\multirow{3}{*}{9B}
& 7.9 & 60.0 & 81.5 & 62.6 & 61.0 & 67.5 & 61.7 \\
& 15.7 & 62.9 & 81.3 & 65.9 & 66.1 & 68.0 & 64.6 \\
& 28.9 & 64.2 & 82.9 & 66.0 & 65.4 & 68.1 & 64.7 \\
\midrule
\multirow{3}{*}{27B}
& 7.9 & 61.8 & 81.8 & 63.8 & 64.5 & 66.8 & 62.9 \\
& 15.7 & 64.9 & 82.5 & 66.1 & 66.1 & 67.1 & 64.5 \\
& 30.0 & 64.9 & 83.8 & 66.2 & 67.1 & 67.5 & 66.2 \\
\midrule
\multirow{4}{*}{35B-A3B}
& 7.9 & 63.2 & 81.3 & 65.0 & 66.5 & 67.5 & 64.3 \\
& 15.7 & 62.3 & 82.7 & 65.9 & 65.8 & 68.2 & 65.5 \\
& 23.6 & 65.5 & 82.5 & 67.5 & 67.6 & 67.5 & 65.5 \\
& 30.0 & 65.3 & 83.2 & 66.9 & 67.6 & 67.9 & 66.3 \\
\bottomrule
\end{tabular}
\end{table*}

\begin{table*}[t]
\centering
\small
\setlength{\tabcolsep}{5pt}
\renewcommand{\arraystretch}{1.05}
\caption{\textbf{Mid-training configurations.} SA-1B is evaluated at the 2,048-token training budget. Scores are percentages. The default configuration of each group is shown in bold.}
\label{tab:mid_configurations}
\begin{tabular}{@{}llc*{2}{c}*{2}{c}@{}}
\toprule
& & & \multicolumn{2}{c}{SA-1B} & \multicolumn{2}{c}{COCO} \\
\cmidrule(lr){4-5}
\cmidrule(l){6-7}
Base & Training & LR & GR & P & GR & P \\
\midrule
\multirow{4}{*}{Qwen3.5-4B}
& LoRA, rank 256  & $2{\times}10^{-5}$ & 61.3 & 82.5 & 63.3 & 66.7 \\
& LoRA, rank 512  & $2{\times}10^{-5}$ & 61.0 & 81.2 & 62.6 & 66.1 \\
& LoRA, rank 1024 & $2{\times}10^{-5}$ & 63.0 & 81.9 & 64.8 & 65.6 \\
& \textbf{Fine-tuning} & $1{\times}10^{-5}$ & 64.0 & 81.7 & 66.6 & 67.2 \\
\midrule
Qwen3-VL-4B & LoRA, rank 256 & $2{\times}10^{-5}$ & 55.1 & 80.3 & 57.7 & 63.2 \\
\midrule
\multirow{3}{*}{Qwen3.5-35B-A3B}
& LoRA, rank 256 & $5{\times}10^{-5}$ & 59.8 & 80.8 & 63.7 & 67.3 \\
& ESFT, 1,179 experts & $5{\times}10^{-5}$ & 65.9 & 82.9 & 67.1 & 68.4 \\
& \textbf{ESFT, 468 experts} & $5{\times}10^{-5}$ & 65.3 & 83.2 & 67.6 & 67.9 \\
\bottomrule
\end{tabular}
\end{table*}

\begin{table}[t]
\centering
\small
\setlength{\tabcolsep}{5pt}
\renewcommand{\arraystretch}{1.05}
\caption{\textbf{Stability of mid-training.} All runs use a learning rate of $1{\times}10^{-5}$. SA-1B is evaluated at the 2,048-token training budget. VQA is the six-benchmark average. Scores are percentages.}
\label{tab:mid_stability}
\begin{tabular}{@{}lr*{2}{c}*{2}{c}c@{}}
\toprule
& & \multicolumn{2}{c}{SA-1B} & \multicolumn{2}{c}{COCO} & \\
\cmidrule(lr){3-4}
\cmidrule(lr){5-6}
Setting & Scale & GR & P & GR & P & VQA \\
\midrule
Default seed & 4B & 64.0 & 81.7 & 66.6 & 67.2 & 76.8 \\
Alternative seed & 4B & 63.5 & 82.0 & 66.2 & 67.3 & 76.9 \\
\bottomrule
\end{tabular}
\end{table}

\paragraph{Data and model scale.}
Across the data-scale rows, grounded recall rises together with coverage and grounding precision, while matched-mask IoU and caption correctness stay nearly constant, so additional data mainly adds correctly grounded objects rather than better masks or text. Across model scales, grounding precision on SA-1B rises monotonically with dense model size (77.8 to 83.8), while grounded recall is nearly flat beyond 4B. The VQA average stays within 0.9 points across data scales (Table~\ref{tab:mid_vqa}).

\paragraph{Evaluation resolution.}
Training caps each image at 2,048 visual tokens, whereas SA-1B images at native resolution produce about 3,300. Table~\ref{tab:mid_resolution} evaluates the same checkpoints at both input sizes. Object recall counts a reference object as recalled when any predicted mask reaches IoU 0.5, without phrase matching; the IoU is computed on the common 384-pixel grid used only for scoring (Appendix~\ref{sec:suppl_eval_dgc}), and objects are grouped by their pixel area in the original image into small (${<}32^2$), medium ($32^2$--$96^2$), and large (${>}96^2$).
At native resolution, the 9B, 27B, and 35B-A3B models lose 19.7, 30.3, and 12.4 points of grounded recall, the 9B and 27B models predict far more masks (35.5 and 45.3 per image, compared with 30.2 at 4B), and their recall falls most for small and medium objects. These three models share the larger 27-layer vision encoder with hidden dimension 1,152. The 0.8B, 2B, and 4B models use smaller encoders with 12, 24, and 24 layers and show no such degradation: the 4B model changes by at most 0.6 points, and the 0.8B and 2B models score slightly higher at native resolution. At the training budget, the recall of the 9B and 27B models is within 1.2 points of the 4B model in every size group.
COCO images, at about 270 visual tokens, fall within the budget and are unaffected. We therefore evaluate all models at the training budget.

\paragraph{Training trajectories.}
Table~\ref{tab:mid_trajectory} shows that grounded recall is largely established early. After 7.9B tokens, about one quarter of the roughly 30B-token training budget, SA-1B GR reaches 61.4, 60.0, 61.8, and 63.2 at 4B, 9B, 27B, and 35B-A3B, compared with final values of 64.0, 64.2, 64.9, and 65.3. The final checkpoints exceed the 7.9B checkpoints at every scale, while precision stays within 80.5--83.8. On COCO, GR increases from 63.1 to 66.6 at 4B, 61.0 to 65.4 at 9B, 64.5 to 67.1 at 27B, and 66.5 to 67.6 at 35B-A3B.

\paragraph{Training configurations.}
Table~\ref{tab:mid_configurations} compares training configurations at 4B and 35B-A3B. Increasing the LoRA rank from 256 to 1024 raises SA-1B GR from 61.3 to 63.0, and full fine-tuning performs best, reaching 64.0 on SA-1B and 66.6 on COCO.
At rank 256, Qwen3.5~\cite{qwen35_2026} exceeds Qwen3-VL~\cite{qwen3_vl_2025} by 6.2 points on SA-1B and 5.6 points on COCO.
At 35B-A3B, ESFT~\cite{wang2024esft} exceeds LoRA by at least 5.5 points of GR on SA-1B, and the two expert selections stay within 0.6 points of each other on both domains. The default selects the 468 routed experts (of 10,240) whose routing concentrates on grounded captioning, carrying 12.7\% of the DGC routing but 5.3\% of the VQA routing; it updates far fewer experts than the 1,179-expert selection and shortens training by about 12\%. Their six-benchmark VQA averages are 80.6 for LoRA, 80.2 for 1,179 experts, and 79.9 for 468 experts.

\paragraph{Learning rate and VQA share.}
A learning rate of $5{\times}10^{-5}$ improves grounded recall over the default $1{\times}10^{-5}$ at every dense scale (Tables~\ref{tab:mid_dgc} and~\ref{tab:mid_vqa}), but it erodes general ability: from 2B upward the six-benchmark VQA average falls by 2.4--3.7 points, with MMMU~\cite{yue2024mmmu} losing up to 13.5 points. Only the 0.8B model improves on both sides. Fine-tuning the backbone on grounded data therefore requires a learning rate chosen for the balance between grounding and general ability, and we keep $1{\times}10^{-5}$ for the main runs.
Raising the VQA share of the mixture from approximately 8\% to 15\% recovers 0.5--1.4 points of the VQA average at 4B and above while keeping the DGC sources unchanged.

\paragraph{Stability.}
Table~\ref{tab:mid_stability} repeats the 4B configuration with a different seed. GR changes by 0.5 points on SA-1B and 0.4 points on COCO, and the VQA average by 0.1 points. Individual VQA benchmarks vary more: MMMU~\cite{yue2024mmmu} is 60.2 and 58.4 under the two seeds, and MME~\cite{fu2023mme} is 2245 and 2357. Repeating every configuration is beyond our training budget, so this repeat serves as the estimate of run-to-run variation for the mid-training experiments.

\subsection{Post-training Across Model Sizes}
\label{sec:suppl_posttraining}

\begin{table*}[t]
\centering
\small
\setlength{\tabcolsep}{7pt}
\renewcommand{\arraystretch}{1.12}
\caption{\textbf{Post-training results across dense model sizes.} Scores follow the protocol in Appendix~\ref{sec:suppl_eval_segmentation}--\ref{sec:suppl_eval_vqa}. Table~\ref{tab:suppl_mopd_vqa} breaks down the VQA average.}
\label{tab:suppl_mopd_scales}
\begin{tabular}{@{}llrrrrrrr@{}}
\toprule
\multirow{2}{*}{Scale} &
\multirow{2}{*}{Stage} &
RES & Re-RES & GRES & MRRS & REGC & DGC & VQA \\
& & gIoU & gIoU & gIoU & gIoU & Ave. & GR & Ave. \\
\midrule
\multirow{2}{*}{0.8B}
& Joint SFT & 74.8 & 81.9 & 72.0 & 78.3 & 56.2 & 59.5 & 65.3 \\
& + MOPD & 75.2 & 82.2 & 74.4 & 78.2 & 59.2 & 59.7 & 63.9 \\
\midrule
\multirow{2}{*}{2B}
& Joint SFT & 76.8 & 83.9 & 70.2 & 80.1 & 59.7 & 62.8 & 72.8 \\
& + MOPD & 77.1 & 83.9 & 79.3 & 80.4 & 60.8 & 62.2 & 73.0 \\
\midrule
\multirow{3}{*}{4B}
& Joint SFT & 78.2 & 85.2 & 73.8 & 80.8 & 64.8 & 65.2 & 77.9 \\
& + Cold-start SFT & 78.7 & 85.6 & 79.4 & 81.9 & 64.8 & 62.5 & 78.8 \\
& + MOPD & 78.4 & 85.0 & 79.5 & 81.7 & 68.6 & 65.5 & 79.1 \\
\midrule
\multirow{2}{*}{9B}
& Joint SFT & 78.7 & 85.7 & 74.5 & 81.8 & 64.5 & 66.1 & 80.4 \\
& + MOPD & 79.2 & 85.8 & 80.5 & 82.3 & 64.9 & 64.8 & 80.7 \\
\midrule
\multirow{2}{*}{27B}
& Joint SFT & 79.3 & 86.1 & 77.1 & 83.0 & 61.6 & 66.8 & 79.8 \\
& + MOPD & 79.7 & 86.2 & 81.6 & 83.1 & 68.3 & 65.6 & 80.4 \\
\bottomrule
\end{tabular}
\end{table*}

\begin{table*}[t]
\centering
\small
\setlength{\tabcolsep}{6pt}
\renewcommand{\arraystretch}{1.05}
\caption{\textbf{VQA benchmarks before and after post-training.} Ave.\ is the six-benchmark mean defined in Appendix~\ref{sec:suppl_eval_vqa}.}
\label{tab:suppl_mopd_vqa}
\begin{tabular}{@{}llrrrrrrr@{}}
\toprule
Scale & Stage & DocVQA & MMBench & MME & MMMU & RWQA & SEED & Ave. \\
\midrule
\multirow{2}{*}{0.8B}
& Joint SFT & 88.8 & 67.3 & 1830 & 37.0 & 61.3 & 71.9 & 65.3 \\
& + MOPD & 88.4 & 67.4 & 1714 & 30.9 & 64.4 & 70.9 & 63.9 \\
\midrule
\multirow{2}{*}{2B}
& Joint SFT & 92.7 & 76.9 & 2191 & 47.1 & 67.3 & 74.4 & 72.8 \\
& + MOPD & 92.9 & 79.3 & 2017 & 44.6 & 73.2 & 75.9 & 73.0 \\
\midrule
\multirow{3}{*}{4B}
& Joint SFT & 93.8 & 83.4 & 2353 & 60.2 & 70.1 & 75.8 & 77.9 \\
& + Cold-start SFT & 94.1 & 84.2 & 2354 & 60.7 & 72.8 & 77.3 & 78.8 \\
& + MOPD & 94.4 & 85.1 & 2386 & 57.0 & 75.3 & 77.6 & 79.1 \\
\midrule
\multirow{2}{*}{9B}
& Joint SFT & 95.6 & 84.5 & 2444 & 65.3 & 72.8 & 76.8 & 80.4 \\
& + MOPD & 95.6 & 86.8 & 2425 & 61.3 & 75.4 & 78.3 & 80.7 \\
\midrule
\multirow{2}{*}{27B}
& Joint SFT & 94.5 & 84.5 & 2369 & 67.2 & 71.4 & 76.9 & 79.8 \\
& + MOPD & 96.1 & 86.7 & 2308 & 63.0 & 76.0 & 78.5 & 80.4 \\
\bottomrule
\end{tabular}
\end{table*}

Table~\ref{tab:suppl_mopd_scales} compares Joint SFT and the final MOPD checkpoint at all five dense model sizes. GRES improves by 2.4--9.1 points, with the largest gain at 2B (70.2 to 79.3). REGC gains range from 0.4 to 6.7 points. RES improves by 0.2--0.5 points, Re-RES changes by at most 0.3 points, and DGC grounded recall changes by $-1.3$ to $+0.3$ points.

The six-benchmark VQA average improves by 0.2--1.2 points from 2B upward and falls by 1.4 points at 0.8B. Within the average, MOPD lowers MMMU~\cite{yue2024mmmu} and raises RealWorldQA~\cite{xai2024realworldqa} at every scale (Table~\ref{tab:suppl_mopd_vqa}). Compared with their Qwen3.5~\cite{qwen35_2026} backbones, the final 4B and 9B checkpoints score 0.5 and 0.1 points lower on the VQA average and 2.3 and 1.6 points lower on RealWorldQA, respectively.

\paragraph{Target accuracy of the RES Expert.}
Expert-SFT reaches a T-acc of at least 99.9\% at every scale. After RL, T-acc is 99.6\% at 4B and at least 98.2\% across the five scales.

\begin{table}[t]
\centering
\footnotesize
\setlength{\tabcolsep}{1.5pt}
\renewcommand{\arraystretch}{1.1}
\caption{\textbf{MOPD prompt mixture ablation at 4B.} Both mixtures train for one epoch on 100K prompts from the same Cold-start SFT checkpoint.}
\label{tab:suppl_mopd_mixture}
\begin{tabular*}{\columnwidth}{@{\extracolsep{\fill}}lrrrrrrr@{}}
\toprule
Mixture & RES & Re-RES & GRES & MRRS & REGC & DGC & VQA \\
\midrule
Cold-start & \textbf{78.7} & \textbf{85.6} & 79.4 & \textbf{81.9} & 64.8 & 62.5 & 78.8 \\
Uniform-task & 78.5 & 85.4 & \textbf{80.9} & 81.5 & 65.7 & 64.6 & 79.0 \\
\textbf{Region-focused} & 78.4 & 85.0 & 79.5 & 81.7 & \textbf{68.6} & \textbf{65.5} & \textbf{79.1} \\
\bottomrule
\end{tabular*}
\end{table}

\paragraph{MOPD prompt mixture.}
Because MOPD normalizes each expert route by its supervised response-token count and combines the four routes with equal weights, long-response tasks (DGC and VQA) receive full route weight without requiring a large share of rollout prompts. Starting from the same Cold-start SFT checkpoint, Table~\ref{tab:suppl_mopd_mixture} compares a uniform-task mixture that assigns roughly equal prompt counts across tasks (15K RES, 20K GRES, 15K MRRS, 15K REGC, 15K DGC, and 20K VQA) against our default region-focused mixture (15K RES, 24K GRES, 30K MRRS, 16K REGC, 9K DGC, and 6K VQA).
Reducing VQA prompts from 20K to 6K and DGC prompts from 15K to 9K in the region-focused mixture does not degrade either task: the VQA average holds at 79.1 (vs.\ 79.0) and DGC grounded recall increases from 64.6 to 65.5, consistent with route-level token normalization preventing low-share routes from being starved.
The freed prompts go mainly to multi-round segmentation and GRES. REGC nonetheless improves by 2.9 points at a nearly unchanged REGC prompt count (68.6 vs.\ 65.7, with positive question accuracy rising from 48.7 to 51.3 and negative question accuracy from 82.6 to 86.0 on DLC-Bench~\cite{dam_2025}), MRRS edges up (81.7 vs.\ 81.5), and GRES (79.5 vs.\ 80.9) and Re-RES (85.0 vs.\ 85.4) trade off slightly.

\subsection{Benchmark Validation}
\label{sec:suppl_benchmark_validation}

\paragraph{Re-Refer human audit.}
One annotator reviews 300 samples drawn by stratified sampling from the three validation splits. Each sample shows the image, the expression, and the mask highlighted on the image. The sample is labeled correct, expression error (the expression does not identify the masked object or matches several objects), or mask error (the mask misses or includes a substantial region). Samples appear in random order, and the annotator does not see the construction decisions or the evaluation protocol. Samples are drawn under two protocols: the original expression with the original mask, and the Re-RES expression with the COCONut~\cite{coconut_2024} mask. Table~\ref{tab:rerefer_human} lists the error rates by subset. Rewriting reduces the error rate of flagged expressions from 71.6\% to 15.2\%, rejected expressions are erroneous more often than retained ones (41.3\% vs.\ 13.8\%), and the Opus 5.5~\cite{opus55_2026} review reproduces both contrasts at lower absolute rates. The $p$-value reported in Section~\ref{sec:exp_bench_effectiveness} for the error reduction among flagged expressions comes from a two-sided Fisher's exact test on the human labels (48 of 67 versus 7 of 46 erroneous, $p=3.1\times10^{-9}$). Retained expressions are identical under both protocols, and their error rates do not differ significantly (13.8\% and 15.8\%; Fisher's exact test, $p=0.82$).

\begin{table}[t]
\centering
\small
\setlength{\tabcolsep}{4pt}
\caption{\textbf{Blinded audit of Re-Refer.} Error rates (\%); human and Opus 5.5 rate the same 300 samples. Original: original expression and mask. Re-RES: Re-RES expression and COCONut~\cite{coconut_2024} mask. Human rates include Wilson 95\% intervals. Opus 5.5 rates exclude the 8 samples Opus rated unsure.}
\label{tab:rerefer_human}
\begin{tabular}{@{}llccc@{}}
\toprule
Subset & Protocol & $n$ & Human & Opus 5.5 \\
\midrule
Rewritten & Original & 67 & 71.6 (59.9--81.0) & 52.4 \\
Rewritten & Re-RES   & 46 & 15.2 (7.6--28.2)  & 2.2 \\
Rejected  & Original & 46 & 41.3 (28.3--55.7) & 37.2 \\
Retained  & Original & 65 & 13.8 (7.5--24.3)  & 0.0 \\
Retained  & Re-RES   & 76 & 15.8 (9.3--25.6)  & 1.3 \\
\bottomrule
\end{tabular}
\end{table}

\paragraph{Reference mask audit.}
In the human audit, mask errors occur in 2.8\% of samples with original masks and 2.5\% with COCONut~\cite{coconut_2024} masks, so both mask sources identify the target object.
Mask quality differs at the boundary. The same annotator conducts a blinded review of 150 masks in two strata: 75 random samples and 75 samples where the SAM2.1~\cite{ravi2024sam2} alternative mask and the original mask disagree (IoU$<$0.8). Among the 66 random samples with all three mask sources available, 77.3\% of COCONut masks, 59.1\% of original masks, and 65.2\% of SAM2.1 masks receive a good rating. Among the 48 disagreement samples with all three sources available, 75\% of COCONut masks and 33\% of original masks receive a good rating. No rated COCONut mask has a major error in either stratum.

\paragraph{DGC perturbations.}
We perturb fixed outputs from the 4B Joint SFT checkpoint and average the score changes across the two 300-image subsets. Table~\ref{tab:dgc_effectiveness}(a) compares DGC-Bench with the GCG metrics from GLaMM~\cite{rasheed2024glamm}. Deleting groundings costs 18.0 points of DGC grounded recall but only 2.2 points of GCG AP$_{50}$. Shuffling masks reduces DGC grounded recall by 47.3 points and GCG grounding recall by 9.5 points, while GCG AP$_{50}$ stays unchanged. Adding valid objects raises DGC grounded recall by 7.6 points but lowers GCG AP$_{50}$ by 3.0 points: the sparse GCG references leave many real objects unannotated, and since every predicted mask carries score 1.0 under this protocol, correct but unannotated additions count as unmatched false positives. Appending false statements reduces caption correctness by 18.5 points while leaving grounded recall unchanged.

\paragraph{Agreement with blinded review.}
Claude Opus 5.5~\cite{opus55_2026} reviews four outputs on each of 40 images, with equal numbers of images from SA-1B and COCO and model identities hidden. The outputs come from SAMTok-v2 at 4B and 27B, SAMTok~\cite{samtok} at 4B, and Sa2VA~\cite{yuan2025sa2va} at 4B. Each output is rendered as the original image beside the predicted masks drawn as colored contours with numeric tags, together with the caption and its phrase-to-tag mapping. The four outputs of an image appear consecutively in shuffled order, and the reviewer applies one consistent standard within each group, following the rubric below.
Table~\ref{tab:dgc_effectiveness}(b) reports Spearman correlations over all 160 outputs and mean Kendall correlations computed within each image. Grounded recall, the primary metric, correlates with overall annotation quality at 0.66 and 0.89. The review guards against inflating grounded recall through indiscriminate enumeration: outputs that add objects without regard to quality would raise recall but lower judged quality, which these correlations would expose.

\begin{promptbox}{Blinded DGC review rubric (Claude Opus 5.5)}
You are an expert evaluator of dense grounded image captions (a detailed caption whose noun phrases are each linked to segmentation masks).

Each item: a PNG with the original image (left) and the predicted masks (right; each grounding drawn as a coloured contour with its numeric tag near the object), plus caption_with_tags where each grounded phrase is followed by [k], and groundings (tag, phrase, colour, drawn=false means the mask was empty/not drawable). Items come in groups of 4: four different systems describing the SAME image, in random order. Judge each item on its own merits against the image, but use one consistent standard across the group.

For each item, evaluate:
1. Each grounding tag k: "correct" (phrase describes what is visible and the mask covers that thing reasonably well), "bad_mask" (right thing but mask clearly misses much of it or spills a lot onto other things), "wrong_target" (mask is on a different object/region than the phrase names), or "unsupported" (the phrase names something not actually in the image, or the mask is empty).
2. caption_claims: your estimate of the number of distinct factual claims in the caption (objects, attributes, counts, relations, actions), and caption_false: how many of them are false or not supported by the image.
3. missed_salient: list (short names) of clearly visible, salient objects/regions in the image that the caption does not mention at all (things a careful annotator describing the image densely would include). Be consistent across the 4 items of a group.
4. Scores (integers): coverage 1-5 (how completely the caption+groundings cover the image's salient content), correctness 1-5 (factual accuracy of the caption), grounding 1-5 (quality of phrase-to-mask links overall), overall 1-10 (how useful this dense grounded caption is as an annotation of the image).

Output one JSON line per item:
{"item_id": "...", "tags": {"1": "correct", "2": "bad_mask", ...}, "caption_claims": int, "caption_false": int, "missed_salient": ["..."], "coverage": int, "correctness": int, "grounding": int, "overall": int, "note": "<=25 words"}
Include every tag listed in the item's groundings.
\end{promptbox}

\FloatBarrier
\section{Related Work}
\label{sec:related_work}

\paragraph{Region understanding and spatial prompts.}
Early sequence models such as Pix2Seq~\cite{chen2022pix2seq} formulated bounding boxes as discrete coordinate tokens, and many region-aware MLLMs adopt this interface in natural language. Shikra~\cite{chen2023shikra}, MiniGPT-v2~\cite{chen2023minigptv2}, and CogVLM~\cite{wang2024cogvlm} read and write box coordinates as text, and Kosmos-2~\cite{peng2023kosmos} links text spans to discrete location tokens. Qwen-VL~\cite{qwen_vl_2023}, Qwen2-VL~\cite{qwen2_vl_2024}, Qwen2.5-VL~\cite{bai2025qwen2}, and Qwen3-VL~\cite{qwen3_vl_2025} represent boxes, and in newer versions also points, as textual coordinates. Ferret~\cite{you2023ferret} combines discrete coordinates with continuous features sampled from a free-form region, and Ferret-v2~\cite{zhang2024ferretv2} extends this design to any-resolution multi-granularity grounding. Molmo~\cite{molmo_2024} answers with points written as coordinates, and PointArena~\cite{pointarena_2025} evaluates such language-guided pointing. Coordinates work in both directions, but a point or a box does not specify which pixels belong to an object.
A second family feeds the region to the language model as visual features. GPT4RoI~\cite{zhang2023gpt4roi} interleaves RoI features of user-drawn boxes with the instruction, and Osprey~\cite{osprey_2023} extracts mask-aware visual features for pixel-level understanding. Describe Anything~\cite{dam_2025} combines focal prompting with a localized visual backbone to keep both region details and scene context. GAR~\cite{gar_2026} adds mask prompts to the patch embeddings of the whole image and replays RoI-aligned features from the global feature map, which supports questions over several regions at once. VGR~\cite{wang2026vgr} feeds the features of regions selected during reasoning back into the reasoning chain. ViP-LLaVA~\cite{cai2023vip} instead draws arbitrary visual prompts, such as boxes, arrows, and scribbles, directly onto the image. Perceive Anything~\cite{lin2025perceive} turns SAM2 features into language model tokens and returns region-level text together with the mask of a visual prompt.
In these models the language model consumes region features but does not produce them, so the region a model reads and the mask it generates use different representations. SAMTok~\cite{samtok} provides one representation for both directions through two discrete tokens per mask, but its encoder requires a mask prompt.
Building on the promptable encoders of SAM~\cite{kirillov2023segment} and SAM2~\cite{ravi2024sam2}, SAMTok-v2 maps points, boxes, masks, and their combinations through one encoder and one residual quantizer into the same two-code vocabulary (Section~\ref{sec:encoding}). A click, a box, and a mask therefore enter the MLLM in the same format, and the same codes decode to a mask when the MLLM generates them.

\paragraph{Mask generation with segmentation decoders.}
LISA~\cite{lai2024lisa} decodes the hidden state of a special segmentation token into a mask, and LISA++~\cite{lisa_plusplus_2024} extends this design to instance segmentation and segmentation within dialogue. GSVA~\cite{gsva_2024} uses several segmentation tokens for several targets and a rejection token for absent ones. GLaMM~\cite{rasheed2024glamm} interleaves generated text with masks for grounded conversation generation. PixelLM~\cite{pixellm_2023} replaces the SAM decoder with a learnable segmentation codebook and a lightweight pixel decoder, and u-LLaVA~\cite{u_llava_2023} trains task-specific projectors and decoders through joint instruction tuning.
Other designs share more of the perception stack with the mask head. OMG-LLaVA~\cite{omg_llava_2024} uses a frozen OMG-Seg model as both its visual encoder and its mask decoder. PSALM~\cite{psalm_2024} pairs the language model with a Mask2Former-style decoder that proposes and classifies masks, and GROUNDHOG~\cite{groundhog_2024} grounds phrases to class-agnostic entity mask proposals. Sa2VA~\cite{yuan2025sa2va} connects an MLLM to SAM2 for dense grounded understanding of images and videos.
Recent work refines this coupling. AnchorSeg~\cite{anchorseg_2026} replaces the single segmentation token with ordered query banks of reasoning tokens and a location anchor, and Qwen3-VL-Seg~\cite{qwen3vlseg_2026} converts the MLLM's predicted box into a mask with a lightweight box-guided decoder.
These methods extend text-conditioned segmenters built without an MLLM. MDETR~\cite{mdetr_2021} modulates an end-to-end detector with text, CLIPSeg~\cite{clipseg_2022} segments from text or image prompts on top of CLIP, and PhraseCut~\cite{phrasecut_2020} introduced phrase-based segmentation in the wild. Recent examples include InstAlign~\cite{instalign_2025}, which aligns expression-conditioned instance queries with phrases for generalized referring segmentation; DeRIS~\cite{deris_2025}, which decouples perception from cognition; SegVLM~\cite{segvlm_2025}, which enhances visual features with deformable convolutions and squeeze-and-excitation blocks; and RLFSeg~\cite{rlfseg_2026}, which maps image latents to mask latents with rectified flow.
In the MLLM-based methods above, masks come from a decoder or proposal selector that reads the language model's hidden states and is trained with segmentation supervision.

\paragraph{Discrete mask representations.}
Discrete autoencoders such as VQ-VAE~\cite{oord2017neural} represent continuous signals with short code sequences, and residual quantization in SoundStream~\cite{zeghidour2021soundstream} and RQ-VAE~\cite{lee2022autoregressive} shortens these sequences further for autoregressive modeling.
Several MLLMs write masks as symbols. VistaLLM~\cite{vistallm_2023} samples contour points with gradient-aware adaptive sampling and quantizes them into coordinate tokens. Text4Seg~\cite{text4seg_2024} assigns a text label to each patch of a $16\times16$ grid and compresses each row with run-length encoding. HiMTok~\cite{himtok_2025} learns up to 32 hierarchical mask tokens that a lightweight de-tokenizer decodes without the image. STAMP~\cite{liu2026STAMP} predicts a binary label for every image patch in one non-autoregressive pass after a segmentation token, and STAMPlus~\cite{stamplus_2026} extends this design to structured target lists and a shared multi-class mask space.
SAMTok~\cite{samtok} compresses a mask into two residual codes that an image-conditioned decoder built on SAM2 reconstructs. Following SAMTok~\cite{samtok}, MedUP~\cite{medup_2026} applies a two-code residual mask tokenizer to medical images, using it both for region-grounded understanding and for text-guided segmentation.
SAMTok-v2 keeps this two-code budget and aims to scale up this two-code paradigm across prompt types, dense supervision, and model sizes, because representing regions as discrete vocabulary tokens is native to autoregressive LLMs. Mask reconstruction is learned when training the tokenizer, which is then frozen, so MLLM training predicts text and object codes by next-token prediction without a segmentation loss. The image-conditioned tokenizer decoder recovers output masks at inference.

\paragraph{Dense grounded data.}
Region-language supervision began with manual annotation. Flickr30k Entities~\cite{plummer2015flickr30k} links caption phrases to boxes, and PhraseCut~\cite{phrasecut_2020} pairs phrases with region masks. ReferItGame~\cite{referitgame_2014}, RefCOCO and RefCOCO+~\cite{yu2016refexp}, and RefCOCOg~\cite{mao2016refcocog} provide expressions that each refer to one object, and gRefCOCO~\cite{liu2023gres} adds expressions with several targets or none. Each sample in these datasets links language to one or a few regions.
GranD~\cite{rasheed2024glamm} automates large-scale annotation for grounded conversation generation, and DenseWorld-1M~\cite{li2025denseworld} combines open-world perception, detailed object captioning, and dense caption merging. PANORAMA~\cite{panorama_2026} addresses panoptic grounded captioning by selecting masks from a phrase-conditioned proposal pool and introduces the human-annotated PanoCaps benchmark.
DenseWorld-v2 extends the DenseWorld-1M pipeline to all 11.2M SA-1B~\cite{kirillov2023segment} images, using SAM3~\cite{sam3_2026} for instance segmentation and GAR-1B~\cite{gar_2026} for object descriptions. A recaptioner distilled from a proprietary teacher writes each dense caption together with its phrase-to-object associations, supports phrases that refer to several instances, and distinguishes whole objects from their parts (Section~\ref{sec:data}). We convert these associations into interleaved text and object token sequences for mid-training, with general VQA replay. PANORAMA grounds phrases by selecting masks, whereas our data trains the MLLM to generate masks through the same token interface it reads.

\paragraph{Evaluation of grounded understanding and generation.}
Referring segmentation is commonly evaluated on RefCOCO~\cite{yu2016refexp}, RefCOCO+~\cite{yu2016refexp}, RefCOCOg~\cite{mao2016refcocog}, and gRefCOCO~\cite{liu2023gres}, whose expressions and masks are taken as ground truth. COCONut~\cite{coconut_2024} relabels COCO images with higher-quality masks. Re-Refer checks each expression against the image and target mask, minimally rewrites incorrect or ambiguous ones when two verification models approve the edit, and pairs the result with COCONut masks to form Re-RES (Section~\ref{sec:benchmarks}). We report Re-RES alongside the official protocol.
GLaMM~\cite{rasheed2024glamm} evaluates grounded conversation generation with caption metrics together with mask AP$_{50}$, mIoU, and recall, and PANORAMA~\cite{panorama_2026} jointly assesses captioning and panoptic grounding. DGC-Bench measures phrase-to-mask grounding separately from caption coverage and factual correctness, and it retains the full annotated object pool so that valid predictions beyond the reference caption can receive grounding credit (Section~\ref{sec:benchmarks} and Appendix~\ref{sec:suppl_eval_dgc}). Under controlled perturbations, shuffling masks leaves GCG AP$_{50}$ unchanged while grounded recall drops by 47.3 points (Section~\ref{sec:exp_bench_effectiveness}).
SegLLM~\cite{segllm_2024} feeds earlier masks back into the conversation for multi-round reasoning segmentation, and MIRAS~\cite{cai2025pixel} studies segmentation when user intent changes across turns. We adopt the SegLLM setting for MRRS, evaluate region captioning on DLC-Bench~\cite{dam_2025}, and report general VQA to measure how much of the backbone's ability is retained.

\paragraph{Reinforcement learning for perception.}
GRPO~\cite{grpo_2024} estimates advantages from groups of sampled responses without a value model, and Dr.~GRPO~\cite{liu2025understanding} removes the length and standard-deviation normalization terms that bias its updates.
Seg-Zero~\cite{segzero_2025} trains a reasoning model with GRPO, without chain-of-thought annotations, to output a box and points for a frozen SAM2. VisionReasoner~\cite{visionreasoner_2025} uses unified rewards with Hungarian matching for detection, segmentation, and counting. PixelThink~\cite{pixelthink_2025} scales the reasoning length to task difficulty and model uncertainty, and Dr.~Seg~\cite{drseg_2026} adapts GRPO to perception with a look-to-confirm step and a distribution-ranked reward. TreeVGR~\cite{wang2026traceable} supervises the intermediate boxes in a reasoning chain with an IoU reward. SegAgent~\cite{segagent_2025} takes a different route and imitates annotator click trajectories with an interactive segmenter. SAMTok~\cite{samtok} applies GRPO to mask generation with textual answer-matching rewards on the object codes.
CycleGRPO~\cite{zhang2026actor} lets one MLLM describe a region and then localize its own description, rewarding the overlap between the recovered and target regions without reference captions. Generalized CycleGRPO~\cite{zhang2026generalized} extends this principle to temporal and spatio-temporal regions. PixVL~\cite{xiao2026pixvl} adds confuser-aware semantic verification and cross-view checks to a mask-text cycle, since re-segmentation IoU alone does not reflect whether a description identifies the target.
Our RES Expert optimizes RES, GRES, and MRRS with Dr.~GRPO, using decoded-mask IoU for examples with targets and correct rejection for no-target GRES, and our REGC Expert uses CycleGRPO on full images and region crops (Section~\ref{sec:train_expert}). Both rewards are computed on masks decoded from the generated object codes.

\paragraph{Capability integration through on-policy distillation.}
MOPD~\cite{mopd_2026} trains domain experts with reinforcement learning from a shared checkpoint and distills them into one student on the student's own rollouts. Each prompt is routed to the teacher of its domain, and the per-token difference between teacher and student log probabilities serves as a reverse-KL policy-gradient signal.
Open-MOPD~\cite{gao2026open} attributes the remaining capability gap to the token-level optimization budget being misallocated across domains with different response lengths, and balances token shares across domains. TrustMOPD~\cite{sun2026distill} replaces example-level routing with token-level teacher weights derived from how far each teacher moved during its reinforcement learning. UP-MOPD~\cite{zhu2026up} projects each update so that it does not increase any domain's loss to first order, and a Fisher-geometric analysis~\cite{kaiyuan2026fisher} shows that, for specialists sharing one initialization, the MOPD objective matches Fisher merging to second order. These studies use text domains such as mathematics, code, and instruction following. Vision-OPD~\cite{visionopd_2026} applies on-policy self-distillation within one MLLM, transferring the perception of a crop-conditioned teacher to the full-image policy.
Following MOPD~\cite{mopd_2026}, SAMTok-v2 applies multi-teacher on-policy distillation to four routes whose outputs differ in form: object code sequences for segmentation, region descriptions, dense captions with interleaved object codes, and free-form VQA answers. Cold-start SFT on approximately 80K expert-generated responses initializes the student. Following the token-share balancing approach of Open-MOPD~\cite{gao2026open}, we normalize each route's loss by its number of supervised response tokens and weight the four routes equally, so that short segmentation outputs and long textual responses contribute equally (Section~\ref{sec:train_mopd}).

\paragraph{Distinction from the first version.}
SAMTok~\cite{samtok} established compact mask tokenization with approximately 5M mixed-task MLLM examples for supervised fine-tuning, followed by reinforcement learning for mask generation. Its evaluation already covered region understanding, mask generation, and multi-round interaction.
SAMTok-v2 preserves its two-code representation length while extending four parts of the pipeline: \textit{the interface} accepts point, box, and mask prompts; \textit{the data and training stages} add full-corpus dense grounded annotation and dedicated mid-training; \textit{post-training} develops task experts and integrates their capabilities through supervised initialization and on-policy distillation; and \textit{evaluation} adds repaired referring expressions and broader dense grounding coverage alongside existing tasks. Together, these extensions target flexible region interaction, dense supervision at scale, and balanced capability integration.

\section{Visualization Results}
\label{sec:supp_visualization}

\begin{figure*}[t]
\centering
\includegraphics[width=\linewidth]{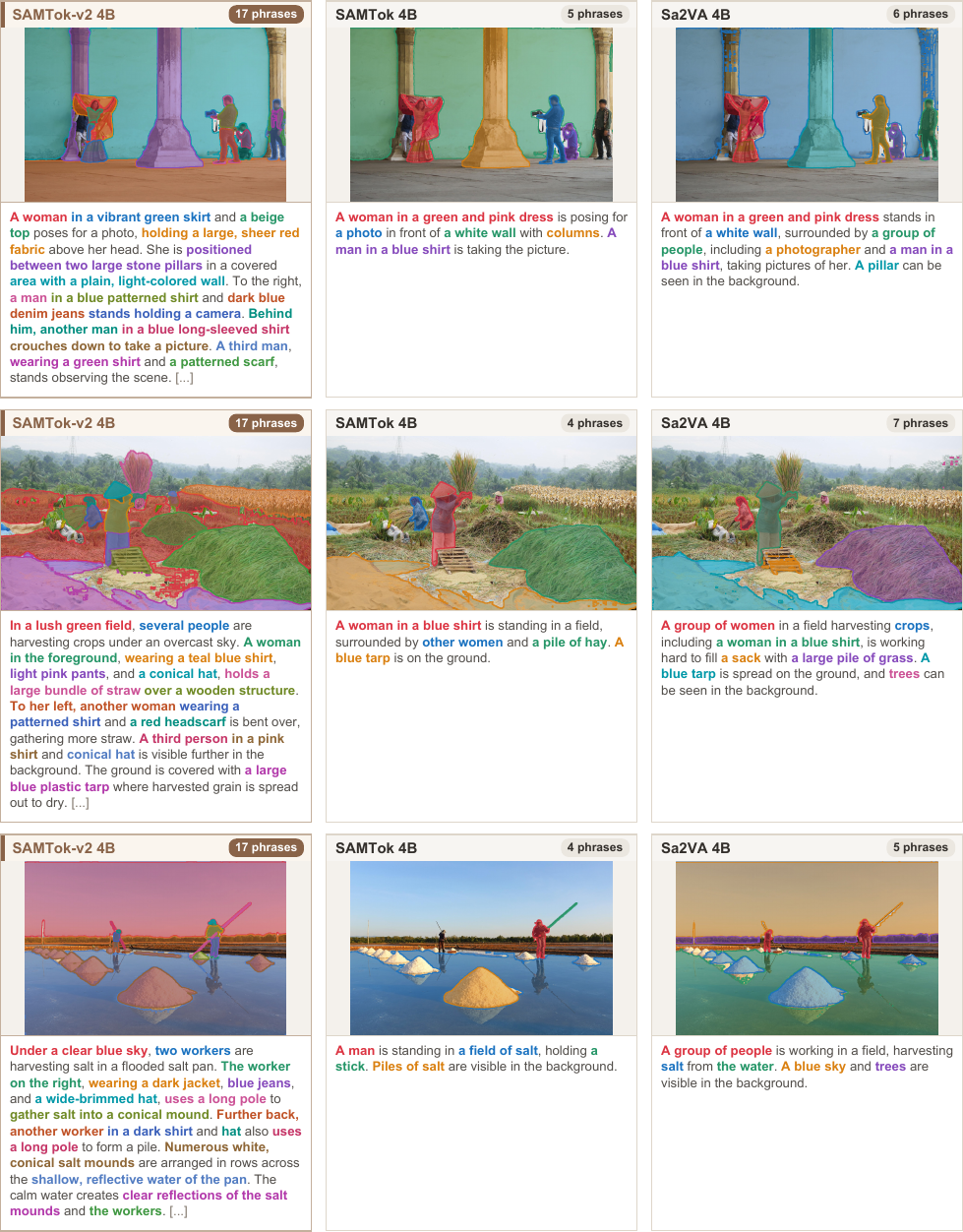}
\caption{\textbf{Dense grounded captioning on SA-1B images from DGC-Bench.} Columns show SAMTok-v2 4B, SAMTok 4B, and Sa2VA 4B; header badges report the total number of grounded phrases predicted for each image. All predicted masks are rendered on each image, and each displayed phrase shares the color of its mask. Long captions are truncated at a sentence boundary with [\ldots].}
\label{fig:supp_dgc_examples}
\end{figure*}

\begin{figure*}[t]
\centering
\includegraphics[width=\linewidth]{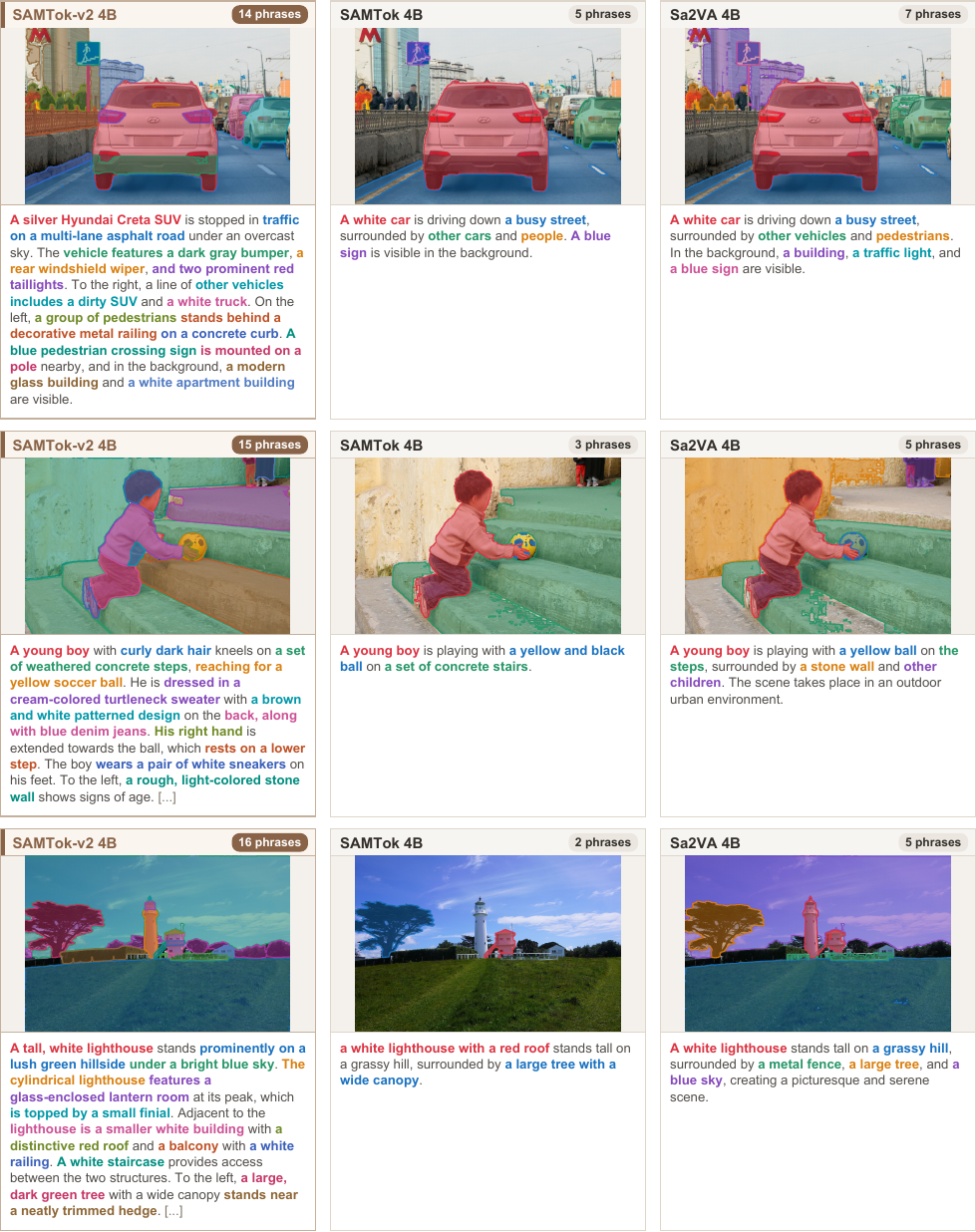}
\caption{\textbf{Dense grounded captioning on further SA-1B images from DGC-Bench.}}
\label{fig:supp_dgc_examples_cont}
\end{figure*}

\paragraph{Dense grounded captioning.}
Extending Figure~\ref{fig:main_dgc_oneline}, Figures~\ref{fig:supp_dgc_examples} and~\ref{fig:supp_dgc_examples_cont} compare the 4B models on six additional SA-1B images from DGC-Bench. All three models use the same 2,048-token input images, every predicted mask is rendered on each image, and each displayed phrase is drawn in the color of its mask. Over the 300 SA-1B images, SAMTok-v2 produces 12.7 grounded phrases per image on average, compared with 4.6 for SAMTok~\cite{samtok} and 5.6 for Sa2VA~\cite{yuan2025sa2va}.
The examples show where the additional phrases come from: SAMTok-v2 grounds people together with their clothing and accessories and names smaller objects such as fog lights, taillights, and sneakers, while the baselines mostly ground whole people and large background regions.

\begin{figure*}[t]
\centering
\includegraphics[width=\linewidth]{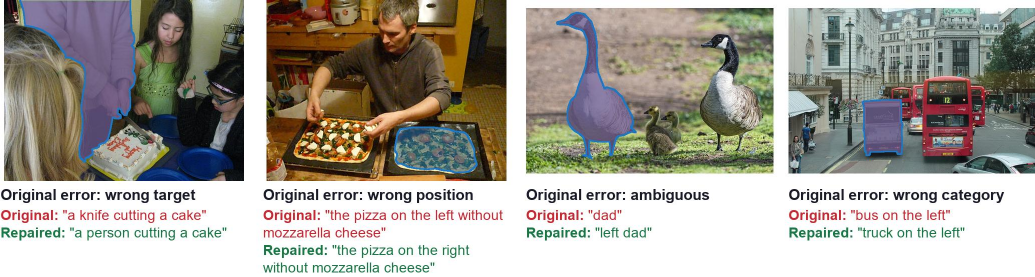}
\caption{\textbf{Re-Refer repairs.} Each panel shows the original RefCOCO expression, the repaired expression, and the COCONut target mask.}
\label{fig:supp_rerefer}
\end{figure*}

\paragraph{Re-Refer repairs.}
Figure~\ref{fig:supp_rerefer} shows one accepted repair for each type of expression error. The mask is the COCONut~\cite{coconut_2024} target. The original expressions name a different object, the wrong one of two similar objects, an object that appears twice, or the wrong category; each repair changes as few words as possible.

\begin{figure*}[t]
\centering
\includegraphics[width=\linewidth]{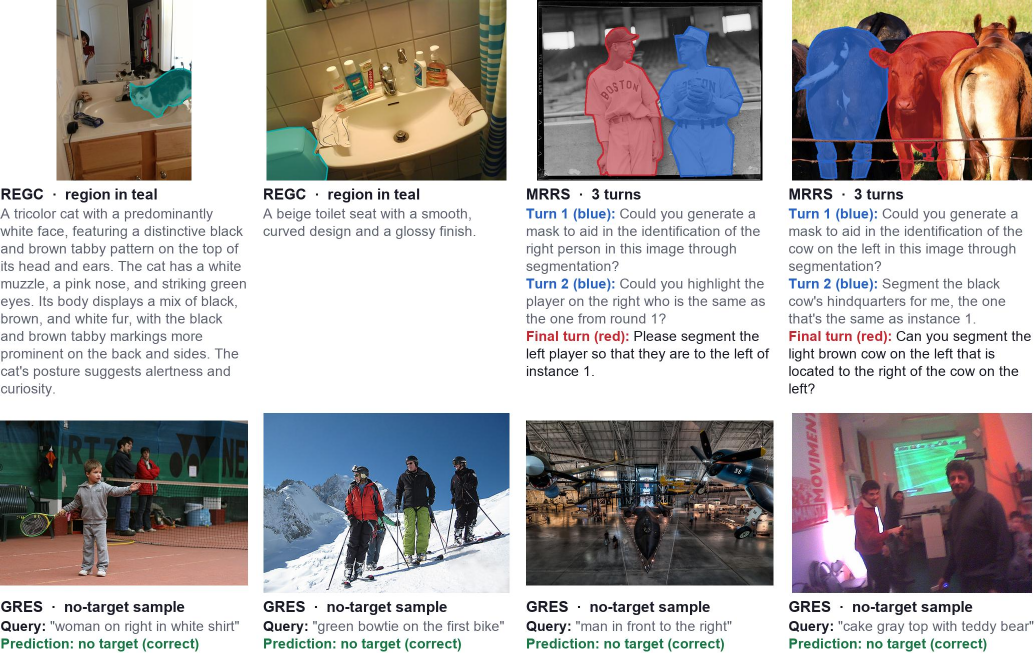}
\caption{\textbf{Region captioning, MRRS, and GRES no-target examples.} Top: two region captions (region outlined in teal) and two MRRS conversations, where blue masks answer earlier turns and the red mask answers the final turn. Bottom: GRES queries whose referent is absent; the model answers that there is no target.}
\label{fig:supp_regc_mrrs_gres}
\end{figure*}

\paragraph{Region captioning, multi-round segmentation, and no-target queries.}
Figure~\ref{fig:supp_regc_mrrs_gres} shows region captions on DLC-Bench~\cite{dam_2025}, two MRRS conversations, and four GRES queries whose referent is absent from the image. In the MRRS examples, the final query refers back to the object from an earlier turn, and the model segments the new target relative to it. These examples come from the 4B model before MOPD.

\begin{figure*}[t]
\centering
\includegraphics[width=\linewidth]{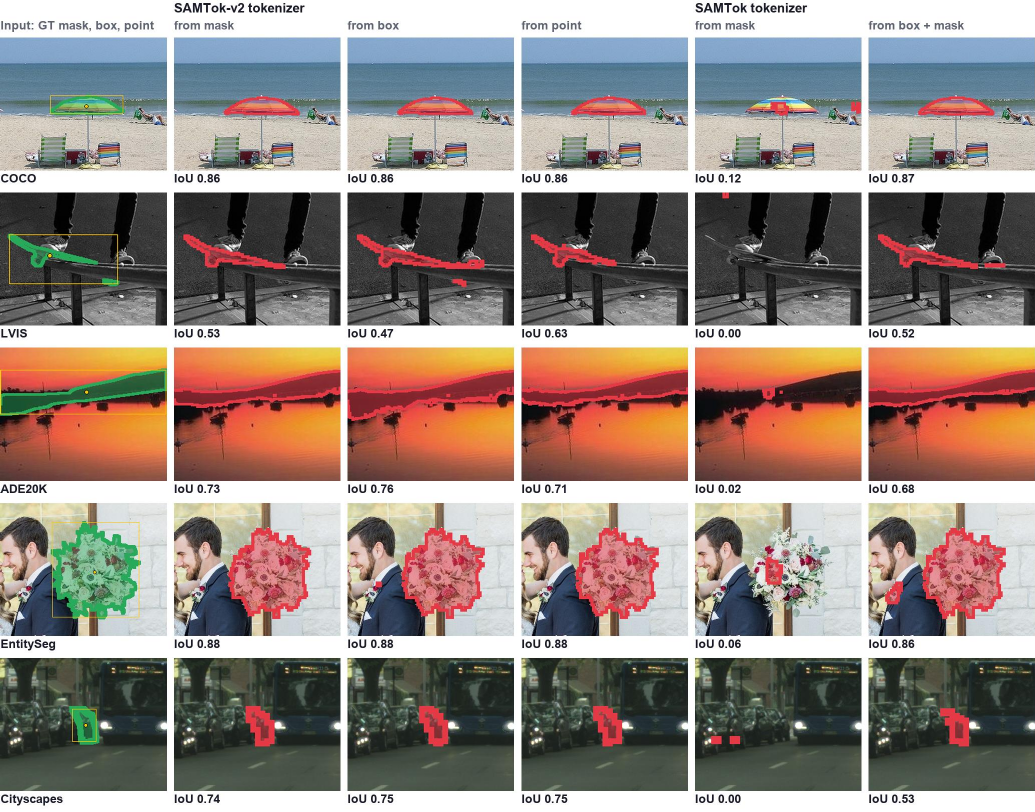}
\caption{\textbf{Tokenizer reconstruction.} One object from each dataset of the tokenizer benchmark. Left: the ground-truth mask (green) with its tight box and centroid point (yellow). Other columns: the mask decoded from two object tokens (red) for each tokenizer and input, with its IoU against the ground truth. Panels are cropped around the object.}
\label{fig:supp_tokenizer}
\end{figure*}

\paragraph{Tokenizer reconstruction.}
Figure~\ref{fig:supp_tokenizer} shows reconstructions of one object from each dataset of the tokenizer benchmark (Table~\ref{tab:tokenizer_eval_data}). Each object is encoded into two object tokens and decoded back to a mask, and the IoU against the ground-truth mask is given under each panel. SAMTok-v2 gives masks of similar quality from mask, box, and point input. SAMTok mostly fails from mask input alone and recovers the object when the box is given together with the mask, as in Table~\ref{tab:tok_reconstruction}.

\begin{figure*}[t]
\centering
\includegraphics[width=\linewidth]{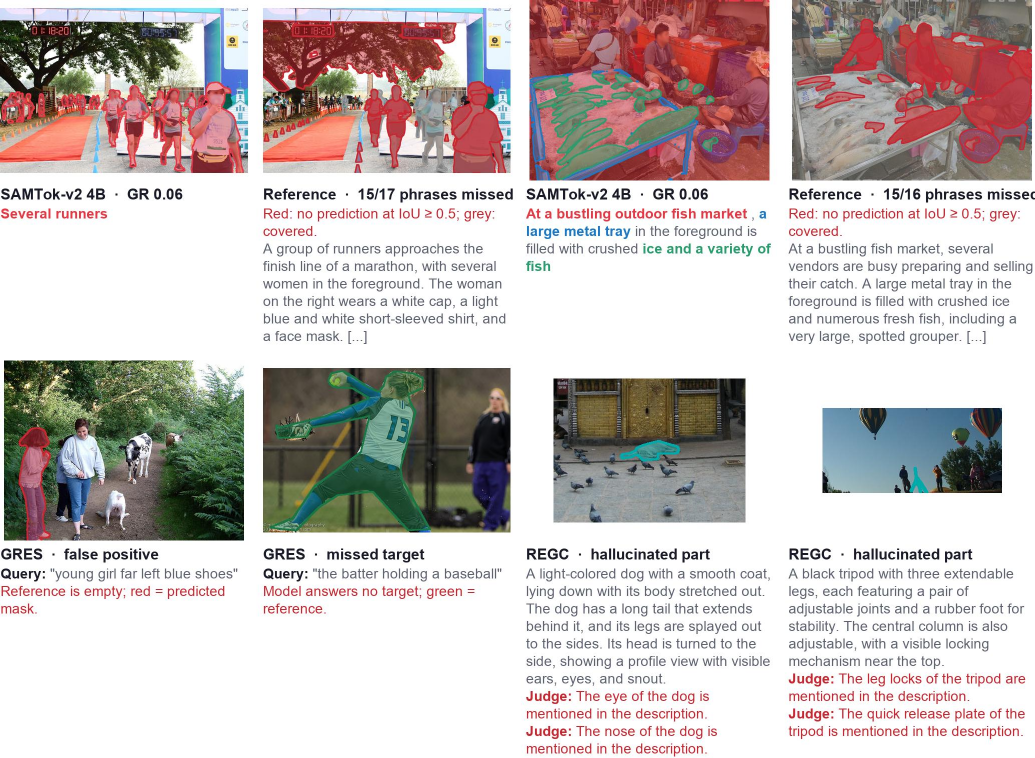}
\caption{\textbf{Failure cases.} Top: two DGC outputs that collapse to a few phrases, each next to its reference, where red marks reference phrases without a prediction at IoU $\geq$ 0.5. Bottom: a GRES false positive, a GRES missed target, and two region captions with parts that the DLC-Bench judge marks as hallucinated.}
\label{fig:supp_failures}
\end{figure*}

\paragraph{Failure cases.}
Figure~\ref{fig:supp_failures} shows typical errors. On some crowded scenes, the DGC output collapses to one or a few phrases, so most reference objects are left unmatched and grounded recall drops to 0.06. In GRES, the model can segment a similar person when the query does not match anyone, and it can answer that there is no target when the expression fits the person only loosely, as for ``the batter holding a baseball.'' In region captioning, the model sometimes adds parts that are not visible in the region, such as the eyes and nose of a dog or the leg locks of a tripod. The DGC and REGC examples come from the final 4B model, and the GRES examples come from the 4B model before MOPD.

\FloatBarrier
\section{Limitations}
\label{sec:suppl_limitations}

This section summarizes the limitations that our experiments expose.

\paragraph{Large semantic regions.}
The flexible-prompt tokenizer trails SAMTok~\cite{samtok} on large semantic regions. Under the matched box--mask setting, SAMTok~\cite{samtok} reaches 73.3 IoU on ADE20K~\cite{zhou2017ade20k}, compared with our 68.9, and it leads at every object size on that dataset (Table~\ref{tab:tok_matched_breakdown}). Mapping every prompt type through one encoder and one two-code quantizer therefore costs reconstruction accuracy on large stuff-like regions.

\paragraph{Native-resolution inputs.}
Dense grounded captioning degrades at native resolution for the models that share the larger 27-layer vision encoder. Evaluated on SA-1B~\cite{kirillov2023segment} images at native resolution instead of the 2,048-token training budget, the 9B, 27B, and 35B-A3B models lose 19.7, 30.3, and 12.4 points of grounded recall, with the largest losses on small and medium objects (Table~\ref{tab:mid_resolution}). All reported DGC scores therefore downscale inputs to the training budget.

\paragraph{Capability integration.}
Integration has a capacity floor and an uneven cost. The 0.8B student loses 1.4 points of the six-benchmark VQA average after MOPD, while every larger student gains (Table~\ref{tab:suppl_mopd_scales}). Within the average, MOPD lowers MMMU~\cite{yue2024mmmu} by 2.5--6.1 points at every scale while raising RealWorldQA~\cite{xai2024realworldqa} (Table~\ref{tab:suppl_mopd_vqa}), so the integrated model trades college-level subject knowledge for region capabilities.

\paragraph{MoE post-training.}
Post-training beyond supervised fine-tuning does not cover the 35B-A3B model: we have not found an efficient MoE training recipe for reinforcement learning or MOPD (Appendix~\ref{sec:suppl_experts}), so the post-trained family in Table~\ref{tab:delivered_models} spans the dense models only.

\end{document}